\documentclass[lettersize,journal]{IEEEtran}
\usepackage{amsmath,amsfonts}
\usepackage{algorithmic}
\usepackage{algorithm}
\usepackage{array}
\usepackage{textcomp}
\usepackage{stfloats}
\usepackage{url}
\usepackage{verbatim}
\usepackage{graphicx}
\usepackage{cite}
\usepackage{tikz}
\usepackage{amsmath}

\usepackage{filecontents}
\usepackage{subfigure}
\usepackage{amsthm}
\usepackage{mathrsfs}
\usepackage{float}
\usepackage[vlined,ruled,linesnumbered,algo2e]{algorithm2e}
\usepackage{xcolor}
\usepackage{multicol}
\usepackage{multirow}
\usepackage{diagbox}
\usepackage{bbm}
\usepackage{makecell}
\usepackage{enumitem}
\usepackage{booktabs}
\usepackage{hyperref}
\usepackage{amsfonts}
\usepackage{newtxmath}

\begin{document}

\title{Trusting What Agents Do, Not What They Score: Behavior-based Audit in Offline RL}

\author{Dayong Ye, Tianqing Zhu$^*$, Ruiding Huang, Qi He, Congcong Zhu, Chi Liu, and Hui Sun
\thanks{$^*$Tianqing Zhu is the corresponding author.}
}



\maketitle

\begin{abstract}
Offline reinforcement learning (offline RL) enables agents to learn effective decision-making policies from pre-collected RL datasets without interacting with the environment. As these datasets are costly to create and valuable in practice, auditing whether a suspect model was trained using a protected dataset has become an important problem. Existing auditing approaches primarily rely on reward score–based signals. However, we show that such auditing methods can be easily circumvented without significantly degrading the learned policy performance. In this work, we present the first systematic study of adversarial attacks against offline RL dataset auditing and introduce a strategic attack that modifies only a small fraction of high-reward transition tuples while preserving dataset utility. To conquer this attack, we propose a novel behavior-based auditing method that compares trajectory-level behavioral embeddings rather than reward distributions. Our method captures long-term state–action dependencies that are robust to the proposed attack and serve as reliable signatures of dataset usage. We evaluate both the proposed attack and our auditing method across four widely used offline RL benchmarks and seven offline RL algorithms, including modern generative model–based methods. 
The results show that our attack can severely compromise existing reward score-based auditing methods, while our behavior-based auditor remains robust and achieves consistently high verification accuracy. 
\end{abstract}


\section{Introduction}
\IEEEPARstart{D}{eep} reinforcement learning (DRL) has been widely applied to complex real-world tasks, such as intrusion detection \cite{Jamshidi25} and robotic control \cite{Tang25AAAI}. Traditional DRL relies on agents continually interacting with an environment during training, forming an online learning paradigm. However, such online interaction can be costly or unsafe in many real-world domains. For example, allowing a partially trained autonomous vehicle to operate on public roads introduces substantial safety risks \cite{Chen25TITS}. To mitigate these risks, the offline learning paradigm has been proposed, which is known as offline reinforcement learning (offline RL) \cite{Prudencio23}. In contrast to DRL, offline RL enables agents to be trained solely on pre-collected datasets, without interacting with the environment during training.

To support the rapid development of offline RL, many high-quality datasets have been created and released by third parties, such as DeepMind \cite{Gulcehre20NeurIPS} and the Berkeley Artificial Intelligence Research (BAIR) lab \cite{Fu20}. These datasets are often distributed under strict open-source licenses, such as the GNU General Public License \cite{Beattie16}, to protect the intellectual property of their creators. In some cases, dataset releases are further protected through accompanying patent grants, as seen in StarData \cite{Lin17StarData}. Given the substantial value of these datasets, they face significant risks of misuse, including insider threats and intellectual property violations (e.g., unauthorized data extraction by former employees \cite{CNNBusiness}). This raises an important research question: how can a dataset owner verify whether a suspect model was trained using their proprietary dataset? This problem, referred to as offline RL dataset auditing, is an emerging research area that captures a privacy concern in settings where policies are trained from trajectory datasets.

Current dataset auditing research primarily focuses on supervised machine learning \cite{Du25SP}, where several techniques have been proposed, including watermarking \cite{Guo25USENIX}, membership inference \cite{Chen25NDSS}, and dataset inference \cite{Dziedzic22NeurIPS}. Watermarking-based auditing embeds imperceptible but identifiable watermarks into a dataset before release. 
Membership inference aims to determine whether a specific data sample was included in a model's training set by analyzing differences in the model’s output behavior. Dataset inference assesses whether an entire dataset, or a portion of it, was used during training, through distribution-level comparisons of model responses to victim and non-victim datasets.
However, these auditing techniques are not applicable to offline RL datasets. Unlike supervised learning, where samples are typically independent and identically distributed, offline RL datasets consist of temporally correlated trajectories generated by an underlying behavior policy. This sequential structure makes watermark embedding difficult, as any artificial perturbation risks impairing policy learning. Membership inference is also ineffective as offline RL models do not output per-sample predictions (e.g., class probabilities). Dataset inference methods fail to capture the state–action temporal relationships that define RL trajectories.

The pioneering work in offline RL auditing \cite{Du24NDSS} demonstrates that it is able to audit model–dataset relationships by analyzing reward-based signals extracted from the model’s outputs. Specifically, the audit examines whether the cumulative reward distribution produced by the suspect model resembles that of a model trained on the victim dataset. While this approach represents an important first step, it suffers from a fundamental limitation: reward statistics can be easily manipulated without altering the underlying dataset distribution. An adversary can strategically modify the dataset so that the learned model preserves only the manipulated reward patterns while still benefiting from the proprietary data, thereby allowing the suspect model to evade reward score–based auditing.

\textbf{In this work}, we formalize this vulnerability and introduce an attack that strategically modifies the victim dataset. We show that models trained on such modified datasets can evade reward score–based auditing with high success rates while still achieving strong task performance. To address this weakness, we further propose a novel behavior-based auditing method that verifies dataset usage by examining an agent’s behavioral patterns. However, designing both the attack strategy and the behavior-based auditing method requires overcoming two challenges. First, constructing an effective dataset manipulation strategy is non-trivial. The attacker must perturb the dataset sufficiently to circumvent reward score–based auditing, yet preserve enough structural integrity for the modified dataset to remain useful. 
Second, developing a behavior-based auditing method that can reliably detect suspect models, even in the presence of such strategic manipulations, poses its own challenge. Offline RL datasets exhibit strong temporal dependencies. An auditor must therefore extract behaviorally meaningful representations that remain stable under benign variability but sensitive to adversarial alterations. 

To address the first challenge, our attack strategy selects a small subset of tuples with the highest rewards and flips their corresponding actions, where the flipped actions typically lead to lower rewards. This modification explicitly disrupts the dataset’s behavioral structure while implicitly altering its reward distribution. As reward score–based auditing relies on comparing cumulative reward statistics produced by the suspect model with those from a model trained on the original dataset, altering the reward distribution causes the auditor to conclude that the suspect model was not trained on the victim dataset. At the same time, only a small fraction of tuples is modified, so the overall dataset utility remains largely preserved, thereby overcoming the first challenge. 
To overcome the second challenge, our behavior-based auditing method learns a trajectory-level embedding extractor from the victim dataset that captures long-term temporal dependencies between states and actions. By applying this extractor to trajectories generated by the suspect model and comparing them with embeddings from the original dataset, we derive a behavioral similarity metric that reveals whether the suspect model has internalized the behavioral patterns encoded in the victim data. As this method focuses on temporal dynamics rather than reward statistics, it remains robust even when an adversary manipulates the reward distribution in the dataset, thereby addressing the second challenge.


In summary, this paper makes \textbf{three contributions}.
\begin{itemize}[leftmargin=*]
    \item We take a significant step toward understanding the vulnerabilities of current offline RL dataset auditing methods, initiating the study of attacks in offline RL auditing.
    \item We introduce the first attack strategy targeting offline RL dataset auditing and, to counter this threat, we propose a novel behavior-based auditing method that successfully verifies dataset usage even in the presence of such attacks.
    \item We perform comprehensive evaluations of both the proposed attack and the behavior-based auditor. While prior work evaluates auditing on only four conventional offline RL algorithms, our study audits seven algorithms, including recent approaches that incorporate generative models.
\end{itemize}

\section{Related Work}
\noindent\textbf{Auditing in ML.} Dataset auditing in conventional ML has been widely studied and is categorized into two primary approaches: intrusive and non-intrusive methods \cite{Du25SP}, depending on whether they require modification of the dataset before release. Intrusive auditing \cite{Tang23,Jang24ECCV,Zhang25WWW} embeds covert and identifiable watermarks directly into the dataset. If a model trained on the dataset later reproduces the watermark during evaluation, it serves as proof that the dataset was used. Non-intrusive auditing \cite{Dziedzic22NeurIPS,Chen23USENIX,Dong23NDSS,Huang24CCS} instead relies on the dataset's inherent statistical properties as a fingerprint, such as label imbalance patterns. Suspect models are then probed to see if they exhibit behaviors consistent with having been trained on a dataset with those unique properties.

While both approaches are effective in supervised learning, they cannot be directly applied to offline RL as the underlying datasets differ fundamentally. In supervised learning, datasets typically consist of independent and identically distributed samples. 
By contrast, offline RL datasets are composed of trajectories that capture sequential interactions between the agent and the environment. These trajectories contain interdependent states, actions, and rewards. Their distribution is defined not by static marginals but by the behavior distribution induced by the policy that generated the data.

\vspace{1mm}
\noindent\textbf{Auditing in Offline RL.} Despite its importance, auditing in offline RL has received limited attention. A pioneering effort by Du et al. \cite{Du24NDSS} introduced a reward score-based auditing approach that evaluates a suspect model by measuring the cumulative rewards obtained from its output state–action pairs. However, such score-based auditing is inherently vulnerable to dataset manipulation: an adversary can modify the dataset in ways that alter reward statistics while concealing misuse. 

Other research directions in the broader RL security literature, such as membership inference \cite{Gomrokchi23} and environment reconstruction attacks \cite{Pan19}, suggest potential avenues for auditing but prove unsuitable in the offline RL setting. Membership inference against RL aims to determine whether given trajectories were part of a model's training data, but its effectiveness is limited by low accuracy. Environment reconstruction attacks, on the other hand, attempt to recover the agent's training environment from observed actions, but they are environment-targeted rather than dataset-targeted, making them ill-suited for dataset auditing.


\section{Preliminaries}
\noindent\textbf{Offline Reinforcement Learning.}
Offline RL aims to train an agent to learn an optimal or near-optimal policy using a pre-collected dataset $D$, without interacting with the learning environment. Formally, consider a learning environment defined as a Markov decision process $\mathcal{M}=(\mathcal{S}, \mathcal{A}, \mathcal{T}, \mathcal{R})$, where $\mathcal{S}$ and $\mathcal{A}$ represent the state and action spaces, respectively. The transition function $\mathcal{T}: \mathcal{S}\times \mathcal{A}\rightarrow \mathcal{S}$ specifies the next state given a current state and action pair. The reward function $\mathcal{R}: \mathcal{S}\times \mathcal{A}\rightarrow \mathbb{R}$ assigns a scalar reward to the agent for taking a particular action in a given state.
Within this environment $\mathcal{M}$, a pre-collected dataset $D$ consists of transitions represented as tuples: $D=\{(s_t,a_t,r_t,s_{t+1})^T_{t=0}\}$, where $s_t\in \mathcal{S}$, $a_t\in \mathcal{A}$, $r_t\in \mathbb{R}$, and $T$ denotes the total number of transitions collected. Using this dataset $D$, the offline RL agent learns a policy model $\pi_{\theta}(a|s)$, representing the probability of selecting action $a$ in state $s$, by maximizing the objective $J(\pi)$:
\begin{equation}\nonumber
    J(\pi)=\mathbb{E}_{s_t\sim d_{\beta}(s,a),a_t\sim\pi_{\theta}(a|s)}[\sum^H_{t=0}\gamma^t r_t],
\end{equation}
where $d_{\beta}$ is the distribution of states and actions in dataset $D$, $\gamma$ is the discount factor that scales future rewards, and $H$ is the terminal timestep of a trajectory.

\vspace{1mm}
\noindent\textbf{Threat Model.} Suppose a data owner collects an offline RL dataset $D$ from their private environment $\mathcal{M}$. 
An adversary illegally obtains this dataset (e.g., through theft or unauthorized access) and subsequently trains a model $F$ using this stolen dataset. The adversary then deploys this model on a Model-as-a-Service platform, profiting from the unauthorized use of the provider’s data. The original data owner, suspecting unauthorized usage of their dataset, decides to conduct an audit to verify if the model was indeed trained using their dataset without permission.
A real-world example of such a scenario occurred when Tesla accused a former employee of stealing proprietary autopilot data and subsequently providing it to a competing company \cite{CNNBusiness}. 

\textbf{Adversary's Aim and Knowledge:} The adversary aims to train an RL model $F$ using the dataset $D$ while evading detection by the data owner's auditing mechanism. To achieve this, the adversary modifies the dataset $D$ to create a new dataset $\tilde{D}$. This capability to modify $D$ is realistic, as the adversary acquired unauthorized access, granting them unrestricted control over the data. In particular, the adversary seeks to balance attack strength against dataset utility, maximizing the likelihood of evading auditing while avoiding excessive perturbation that would significantly degrade the utility of the dataset. The adversary lacks access to the data owner's private environment $\mathcal{M}$, where the dataset $D$ was pre-collected, and thus cannot acquire additional data to augment $\tilde{D}$.

\textbf{Data Owner's Aim and Knowledge:} The data owner aims to verify whether a given suspect model $F$ was trained using their dataset $D$. The owner has complete knowledge of the original dataset $D$ and possesses full access to their private environment $\mathcal{M}$. Moreover, the data owner can query the suspect RL model $F$ by feeding states directly from the original dataset $D$ and observing the corresponding output actions generated by $F$. This scenario is practically feasible, especially when the adversary's model is provided as a publicly accessible service that accepts input queries and returns output responses. For example, a company offering an autonomous driving Model-as-a-Service platform might allow external users to input driving scenarios, such as traffic conditions, and receive corresponding driving decisions from the model \cite{NURO}. However, the data owner is unaware of the specific algorithm the adversary applied to transform $D$ into $\tilde{D}$, nor do they have access to inspect the modified dataset $\tilde{D}$. The owner also has no knowledge of how the adversary trained $F$ and has no white-box access to $F$. 

\vspace{1mm}
\noindent\textbf{Problem Statement.} For the data owner conducting the auditing process, given the pre-collected dataset $D$ and the suspect model $F$, the goal is to design an auditing mechanism that leverages both $D$ and $F$ to determine whether $F$ was trained on $D$. Formally,
\begin{equation}\nonumber
\mathrm{Audit}(D, F) \rightarrow \{0, 1\},
\end{equation}
where $1$ indicates that the model $F$ was trained using $D$, and $0$ otherwise.
For an adversary seeking to evade detection, the objective is to transform the original dataset $D$ into a perturbed dataset $\tilde{D}$ via an attack procedure: $\mathrm{Attack}(D)\rightarrow\tilde{D}$. The adversary then trains the suspect model $F$ on $\tilde{D}$ with the goal that the auditor fails to recognize the misuse: $\mathrm{Audit}(D, F)=0$.

\section{Methodology}
The methodology comprises two parts. First, we develop an attack strategy targeting existing score-based auditing methods. 
Second, we introduce a novel behavior-based auditing method that remains effective even when the attack is applied. 

\subsection{The Attack Strategy}

\begin{figure}[ht]
\centering
	\includegraphics[scale=0.37]{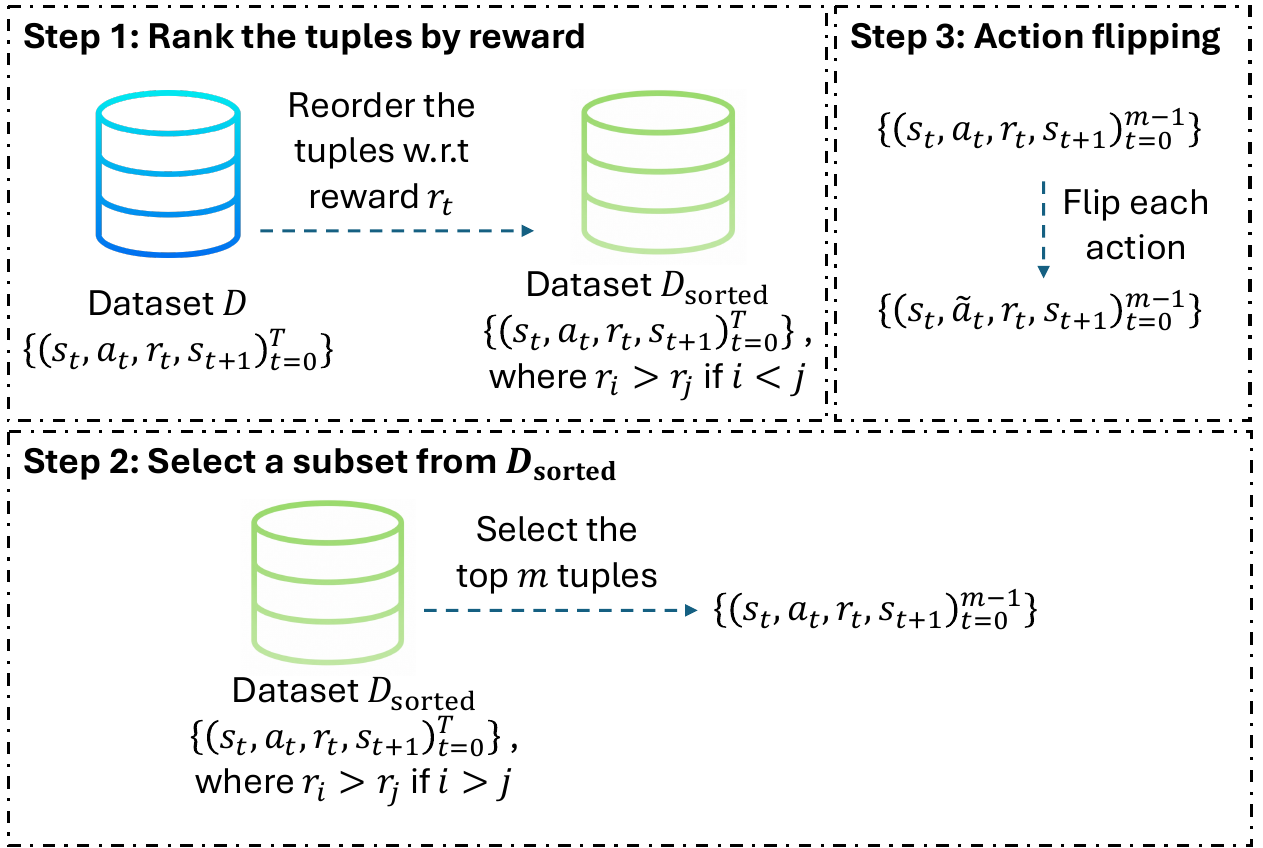}
	\caption{Overview of the attack strategy. (1) Rank all tuples in the dataset $D$ in descending order according to their rewards. (2) Select the top $m$ tuples from the sorted dataset $D_{\rm sorted}$. (3) Flip the actions in these tuples, i.e., $a_t \rightarrow\tilde{a}_t$.}
    \vspace{-0mm}
	\label{fig:AttackOverview}
\end{figure}

Our proposed attack strategy is based on an action-flipping mechanism. The intuition is to modify a subset of actions in the dataset in such a way that the reward distribution is altered, while the true semantics of the data are preserved. We will demonstrate that even this simple attack strategy can circumvent existing auditing methods. The strategy consists of three steps, as shown in Figure \ref{fig:AttackOverview}. 

\vspace{-1mm}

\noindent\textbf{Step 1: Ranking by Reward.} Given $D=\{(s_t,a_t,r_t,s_{t+1})^T_{t=0}\}$, we sort the tuples in descending order with regard to their reward $r_t$. This yields a reordered dataset $D_{\mathrm{sorted}}$. 

\vspace{1mm}
\noindent\textbf{Step 2: Selecting a Subset.} For a chosen ratio $k \in (0,1)$, we select the top $m=k\cdot T$ tuples from $D_{\mathrm{sorted}}$. These correspond to the highest-rewarding trajectories in the dataset, which typically dominate the audit signal in score-based approaches.

\vspace{1mm}
\noindent\textbf{Step 3: Action Flipping.} For each selected tuple $(s_t, a_t, r_t, s'_t)$, the action $a_t$ is flipped to an adversarially chosen opposite action $\tilde{a}_t$, i.e., $\tilde{a}_t=\mathrm{Opp}(a_t)$, where $\mathrm{Opp}(\cdot)$ maps each action to its semantic opposite (e.g., ``left'' $\mapsto$ ``right''). 
More generally, an ``opposite'' action refers to an action within the valid action space that maximally alters the local decision behavior relative to the original action. The resulting modified dataset becomes: 
\begin{equation}\nonumber
    \tilde{D}=\{(s_i,\tilde{a}_i,r_i,s_{i+1})|i< m\}\cup\{(s_j,a_j,r_j,s_{j+1})|j\geq m\}.
\end{equation}

The attack strategy is summarized in Algorithm \ref{alg:attack}.

\begin{algorithm}\small
\caption{The attack strategy}
\label{alg:attack}
\begin{algorithmic}[1]
\REQUIRE{Pre-collected dataset $D$;}
\ENSURE{Modified dataset $\tilde{D}$;}\vspace{1mm}

\textbf{Step 1. Ranking by reward.}
\STATE $D\rightarrow D_{\mathrm{sorted}}$ by sorting the tuples according to their rewards $r_t$;\vspace{1mm}

\textbf{Step 2. Selecting a subset.}
\STATE Select the top $m=k\cdot T$ tuples from $D_{\mathrm{sorted}}$;\vspace{1mm}

\textbf{Step 3. Action flipping.}
\FOR{each selected tuple $(s_t, a_t, r_t, s'_t)$}
\IF{$a_t$ is discrete}
\STATE $\tilde{a}_t\leftarrow\mathrm{Opp}(a_t)$; 
\ELSIF{$a_t$ is continuous}
\STATE $\tilde{a}_t=-a_t$;
\ENDIF
\ENDFOR
\STATE $\tilde{D}\leftarrow \{(s_i,\tilde{a}_i,r_i,s_{i+1}) \mid i\leq m\} \cup \{(s_j,a_j,r_j,s_{j+1}) \mid j>m\}$;
\end{algorithmic}
\end{algorithm}

\vspace{1mm}
\noindent\textbf{Why This Strategy Bypasses Score-Based Auditing.} The score-based auditing relies on a statistic of the form:
\begin{equation}\nonumber
    S(D)=\sum_D|\mathcal{R}(s_t,F^*(s_t))-\mathcal{R}(s_t,F(s_t))|,
\end{equation}
where $F^*$ denotes the reference model trained on the original dataset $D$, and $F$ is the suspect model trained using the modified dataset $\tilde{D}$. Under our attack strategy, the action $a_t$ is changed to $\tilde{a}_t$. Thus, $F^*(s_t)=a_t$ leads to the original reward $r_t$, whereas $F(s_t)=\tilde{a}_t$ produces a reward that is significantly different from $r_t$. As the modified tuples are strategically chosen from those with the highest rewards, replacing $a_t$ with its flipped counterpart $\tilde{a}_t$ causes a substantial drop in reward. As a result, the contribution to $S(D)$ from these tuples becomes very large.
This inflated value of $S(D)$ leads the auditor to conclude that $F$ was not trained using $D$. 

\vspace{1mm}
\noindent\textbf{Why This Strategy Preserves Utility of the Dataset.} Given $D=\{(s_t,a_t,r_t,s_{t+1})^T_{t=0}\}$, consider a broad class of offline RL objectives formulated as empirical risk minimization: 
\begin{equation}\nonumber
    \mathcal{L}_D(\theta)=\frac{1}{T}\sum^T_{t=0}l(s_t,a_t,r_t,s_{t+1};\theta),
\end{equation}
where $\theta$ denotes the model parameters. The loss function $l$ can take different forms depending on the algorithm. For instance, in Q-learning, $l=[r+\gamma V_\psi(s')-Q_\theta(s,a)]^2$, where the critic learns to minimize the squared Bellman error. 

We assume the loss is Lipschitz continuous in the action space, i.e., there exists a constant $L_a>0$, such that for all $\theta$:
\begin{equation}\nonumber
    |l(s,a,r,s';\theta)-l(s,\tilde{a},r,s';\theta)|\leq L_a||a-\tilde{a}||.
\end{equation}
This assumption is natural in the context of offline RL because most RL benchmarks (e.g., Atari with discrete actions, MuJoCo with continuous actions) operate on compact action sets, i.e., finite sets or bounded intervals. In such domains, neural function approximators used for $Q$ or $\pi$ are Lipschitz continuous in their inputs \cite{Anil19ICML}. Lipschitz continuity in offline RL implies that small action perturbations should not cause arbitrarily large changes in the learned policy loss. It serves as a plausibility argument for bounded utility degradation under constrained action flipping, rather than a universal guarantee. 

Formally, consider the original dataset $D$ and its modified version $\tilde{D}$, where at most $k \cdot T$ tuples are subjected to action flipping and the action change magnitude is bounded by $||a-\tilde{a}||\leq \Delta$. By the Lipschitz assumption, the difference in empirical risks satisfies: 
\begin{equation}\nonumber
    |\mathcal{L}_D(\theta)-\mathcal{L}_{\tilde{D}}(\theta)|\leq\frac{k\cdot T}{T}L_a\Delta=k L_a\Delta.
\end{equation}
Thus, when the flip fraction $k$ is small and the perturbation size $\Delta$ is modest, the empirical risk difference is tightly controlled. Thus, the learned parameters and the resulting performance remain close, ensuring that the utility of the dataset is preserved up to $O(k\Delta)$ despite adversarial modification.

\subsection{Behavior-based Auditing}
\begin{figure}[ht]
\centering
	\includegraphics[scale=0.34]{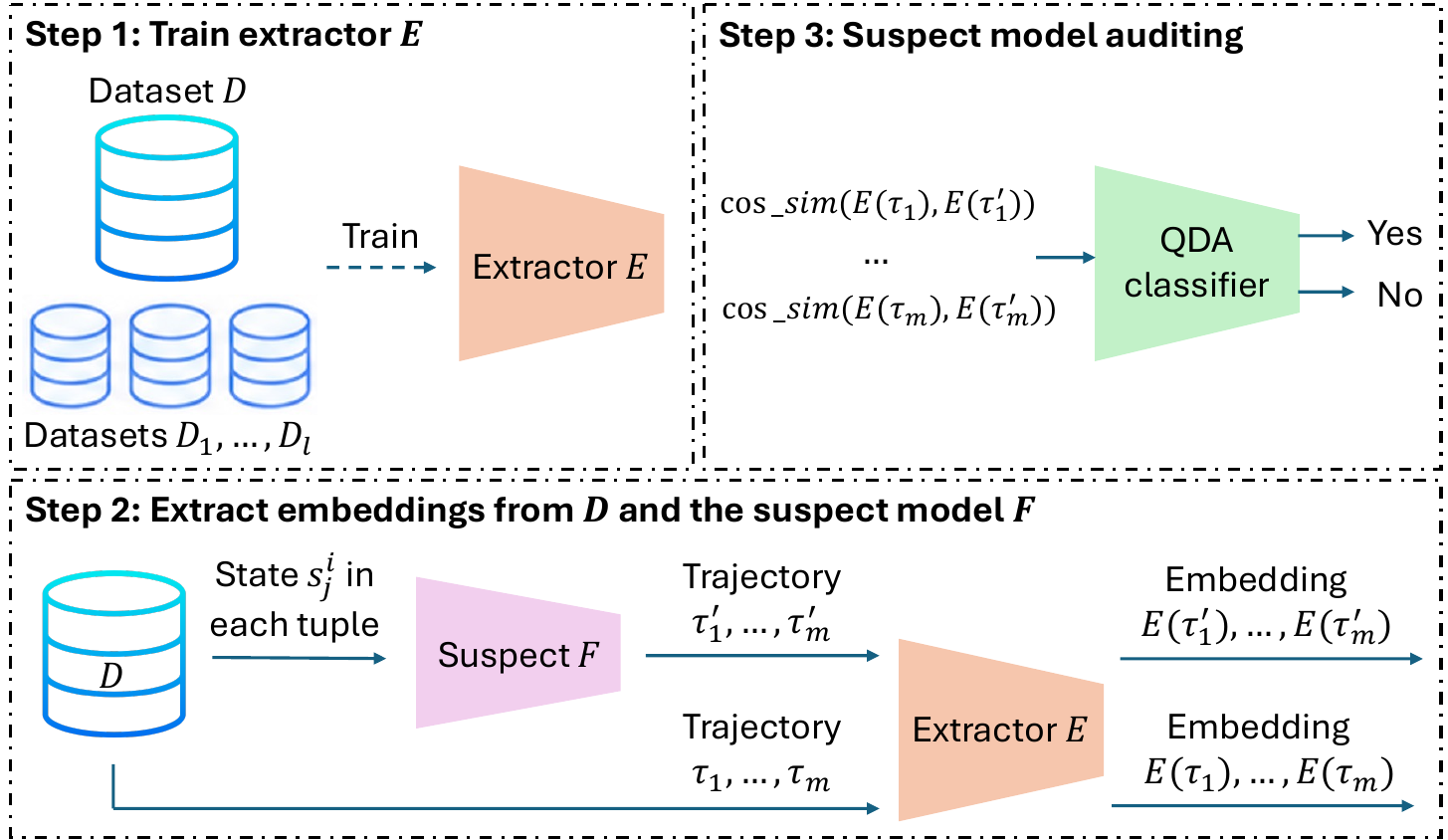}
	\caption{Overview of the auditing strategy. (1) Train an embedding extractor $E$ using the victim dataset $D$ and additional data $D_1,...,D_l$ collected from the same learning environment. (2) Use $E$ to extract trajectory embeddings from both $D$ and the trajectories generated by the suspect model $F$. (3) Train a QDA-based classifier to determine the auditing outcome.}
    \vspace{-2mm}
	\label{fig:AuditOverview}
\end{figure}

The auditing procedure consists of three steps shown in Figure \ref{fig:AuditOverview}. 

\vspace{-1mm}

\noindent\textbf{Step 1: Training a Trajectory Embedding Extractor $E$.} 
The embedding extractor consists of a transformer-based encoder and an MLP-based converter. The encoder is used to extract features from trajectory action sequences, while the converter is used to transform a selected sample into its positive counterpart. The encoder and the converter are trained jointly, and only the encoder is retained after training.

The training of the extractor is a self-supervised representation learning process. Its objective is to ensure that trajectories with similar behavioral patterns produce features that are as similar as possible, while trajectories with different behavioral patterns produce features that are as dissimilar as possible. Specifically, in addition to the victim dataset $D$, we collect an additional set of $l$ datasets, denoted by $D_1,\ldots,D_l$, from the same learning environment. Trajectories from both $D$ and $D_1,\ldots,D_l$ are then used to train the extractor, thereby increasing data diversity. 
The training loss is based on InfoNCE (Information Noise-Contrastive Estimation) \cite{Oord19}. The idea is as follows: given a set of samples $k_1,...,k_n$, we select one sample $k$, transform it into a positive sample $k^+$, and treat the remaining $n-1$ samples as negative samples. The reason for using only one positive sample is to construct an unambiguous anchor-positive pair. Since the positive sample is directly generated from the selected sample, its semantic correspondence is the most reliable, while the remaining samples in the batch naturally serve as negatives. The objective is to maximize the similarity between $k$ and $k^+$, while minimizing the similarity between $k$ and the negative samples. Formally, the loss is defined as
\begin{equation}\label{eq:extractor}
    \mathcal{L}_E=-\mathrm{log}\frac{\mathrm{exp}(sim(k,k^+)/t)}{\mathrm{exp}(sim(k,k^+)/t)+\sum^{n-1}_{i=1}\mathrm{exp}(sim(k,k^-)/t)},
\end{equation}
where $sim(\cdot,\cdot)$ measures the similarity between two samples, such as cosine similarity, and $t$ is the temperature parameter that controls the sharpness of the similarity distribution.

During training, the encoder takes trajectories as input and outputs trajectory embeddings, denoted by $z$. Suppose a batch contains $n$ embeddings, $z_1,\ldots,z_n$. For each embedding $z_i$, we feed it into the converter to obtain a transformed embedding $z'_i$, which is treated as the positive sample of $z_i$. The remaining $n-1$ embeddings in the batch are treated as negative samples. The loss is then computed over these samples, and the encoder and converter are updated jointly. This procedure is repeated for each embedding in the batch to increase the diversity of anchor-positive pairs.


\noindent\textbf{Explanation of Step 1.} We now justify why the extractor $E$ trained by Eq.~\eqref{eq:extractor} can capture behavior-level information from the victim dataset $D$. Let $\tau$ be a trajectory and $E(\tau)=z$ be its embedding. We assume that each trajectory is associated with an underlying behavioral factor $b(\tau)$, which characterizes its long-term state-action dependency. The goal of the extractor is to learn a representation such that trajectories with similar behavioral factors are close in the embedding space, while trajectories with different behavioral factors are separated.

The InfoNCE loss in Eq.~\eqref{eq:extractor} optimizes this objective by contrasting an anchor sample with its positive counterpart and negative samples. For an anchor trajectory $\tau$, its positive counterpart $\tau^+$ is generated from the same sample and preserves the same behavioral factor. In contrast, negative samples $\tau^-_i$ are drawn from other trajectories in the batch and are likely to contain different behavioral factors. Minimizing the InfoNCE loss increases $sim(E(\tau),E(\tau^+))$ while decreasing $sim(E(\tau),E(\tau^-_i))$. Thus, the learned representation satisfies the following separation property:
\[
\mathbb{E}\left[sim(E(\tau),E(\tau^+))\right]
>
\mathbb{E}\left[sim(E(\tau),E(\tau^-))\right].
\]

If we define the embedding distance as $d_E(\tau_i,\tau_j)=1-sim(E(\tau_i),E(\tau_j))$, the above inequality implies
\[
\mathbb{E}\left[d_E(\tau,\tau^+)\right]
<
\mathbb{E}\left[d_E(\tau,\tau^-)\right].
\]
Thus, the extractor learns an embedding space in which behaviorally consistent trajectories are clustered together, whereas trajectories with different behavioral patterns are pushed apart.
This property directly supports our auditing objective. 

\vspace{1mm}
\noindent\textbf{Step 2: Trajectory Embedding Extraction from $D$ and the Suspect Model $F$.} In this step, we first extract trajectory embeddings from the pre-collected dataset $D$, and then from the trajectories generated by the suspect model $F$.

For the dataset $D$, we directly apply the extractor $E$ to each trajectory, producing a collection of embedding vectors $E(\tau_1), ..., E(\tau_m)$. To generate trajectories from $F$, we reuse the trajectories in $D$ but remove their original actions. Specifically, for each state $s^i_j$ in a trajectory $\tau_i$, we query $F$ to obtain the corresponding output action $F(s^i_j)$, thereby constructing a new trajectory $\tau'_i=\{(s^i_j,F(s^i_j),r^{i'}_j,s^{i'}_{j+1})\}^{n_i}_{j=1}$. These generated trajectories are then passed through the extractor $E$, resulting in embeddings $E(\tau'_1), ..., E(\tau'_m)$.

\noindent\textbf{Explanation of Step 2.} Both $D$ and $F$ are evaluated on an identical set of states, which ensures that any differences in the resulting embeddings are attributable to the action distributions learned by $F$. This alignment can isolate the role of actions in capturing behavioral patterns. Moreover, as $E$ is trained to maximize predictive information about the temporal dynamics of $(s,a)$ pairs, the embeddings $E(\tau_i)$ and $E(\tau'_i)$ reflect long-term dependencies across trajectories. Thus, if $F$ has indeed been trained on $D$, its outputs will preserve the behavioral structure embedded in $D$, yielding embeddings that remain highly similar to those from the original dataset. Conversely, if $F$ was not trained on $D$, discrepancies in the action choices will propagate through the temporal prediction mechanism of $E$, leading to different trajectory embeddings.


\vspace{1mm}
\noindent\textbf{Step 3: Suspect Model Auditing.} To audit the suspect model $F$, we train a Quadratic Discriminant Analysis (QDA)-based binary classifier that takes embedding similarities as input and outputs an auditing decision. Specifically, for each embedding $E(\tau_i)$, we compute its cosine similarity with the corresponding embedding vector $E(\tau'_i)$, i.e., $\mathrm{cos\_sim}(E(\tau_i), E(\tau'_i))$. We then input the resulting set of $m$ embedding similarities into the classifier, which outputs an auditing decision on whether the generated trajectories are produced by a model trained on the victim dataset. The detailed training procedure of the QDA-based classifier is provided in Appendix \ref{appe:QDA}.


\noindent\textbf{Explanation of Step 3.} Cosine similarity is used here to measure the alignment between embedding vectors. If $E$ is trained to preserve behavioral patterns, then $\mathrm{cos\_sim}(E(\tau_i), E(\tau'_i))$ serves as a proxy for the similarity of the underlying trajectories. Formally, suppose $E$ is $L$-Lipschitz with respect to a trajectory metric $\mathrm{dist}(\cdot,\cdot)$, such as the $\ell_2$ distance that quantifies discrepancies in state-transition and action-selection patterns. This assumption is common, since $E$ is implemented as a neural network with Lipschitz-continuous activations and bounded weight norms, which together ensure a bounded Lipschitz constant. For any two trajectories $\tau, \tau'$ we have:
\begin{equation}\label{eq:EmbedDiff}
    ||E(\tau)-E(\tau')||\leq L\cdot\mathrm{dist}(\tau,\tau').
\end{equation}
Furthermore, the relationship between cosine similarity and Euclidean distance gives:
\begin{equation}\label{eq:cosine}
\begin{aligned}
    1-\mathrm{cos\_sim}(E(\tau),E(\tau'))&\leq\frac{1}{2}\frac{||E(\tau)-E(\tau')||^2}{||E(\tau)||\cdot||E(\tau')||}\\
    &\leq\frac{1}{2}\frac{(L\cdot\mathrm{dist}(\tau,\tau'))^2}{||E(\tau)||\cdot||E(\tau')||}\\
    &=\frac{1}{2}(L\cdot\mathrm{dist}(\tau,\tau'))^2,
\end{aligned}
\end{equation}
where the first inequality comes from bounding cosine similarity by normalized Euclidean distance, and the last equality uses the common assumption that embeddings are unit-normalized.
Inequality (\ref{eq:cosine}) establishes that trajectories exhibiting similar behavioral patterns are mapped to embeddings with high cosine similarity, provided that the extractor satisfies the assumed Lipschitz continuity. This property supports the stability of the learned representation under small behavioral variations. 

To analyze the overall behavioral alignment between
the victim dataset $D$ and the suspect model $F$, let
$u_i=E(\tau_i)/\|E(\tau_i)\|$ and
$v_i=E(\tau'_i)/\|E(\tau'_i)\|$
denote the normalized embeddings of the original and
corresponding reconstructed trajectories, respectively.
The average cosine similarity is defined as
\[
avg_F=\frac{1}{m}\sum_{i=1}^{m}u_i^\top v_i.
\]
Since both $u_i$ and $v_i$ are unit-normalized,
we obtain
\[
1-avg_F
=\frac{1}{2m}\sum_{i=1}^{m}\|u_i-v_i\|^2.
\]
This identity establishes a direct relationship between
the average cosine similarity and the mean squared
discrepancy between paired trajectory embeddings.
A higher $avg_F$ therefore indicates stronger
behavioral alignment between the suspect model and
the victim trajectories.
Furthermore, let
$\mu_D=\frac{1}{m}\sum_{i=1}^{m}u_i$ and
$\mu_F=\frac{1}{m}\sum_{i=1}^{m}v_i$.
By applying Jensen's inequality to the convex
squared Euclidean norm, we obtain
\[
\begin{aligned}
\|\mu_D-\mu_F\|^2
&=\left\|\frac{1}{m}\sum_{i=1}^{m}
(u_i-v_i)\right\|^2\\
&\leq\frac{1}{m}\sum_{i=1}^{m}
\|u_i-v_i\|^2\\
&=2(1-avg_F).
\end{aligned}
\]
This inequality further indicates that strong
pairwise behavioral alignment also constrains
the discrepancy between the mean embeddings.
However, the converse does not necessarily hold,
as similar mean embeddings do not guarantee
similarity between individual trajectory pairs.

Note that $avg_F$ serves only as a descriptive
statistic of overall behavioral alignment.
Our auditing method does not make decisions by
thresholding this average. Instead, it feeds the
complete vector of trajectory-level cosine
similarities into a QDA-based classifier, which
learns to distinguish member-like and
non-member-like behavioral patterns.
This enables the classifier to exploit the
statistical characteristics of the similarity
features beyond their average value.



\begin{algorithm}\small
\caption{The Behavior-based Auditing Method}
\label{alg:audit}
\begin{algorithmic}[1]
\REQUIRE{Victim dataset $D$, Addition data $D_1,...,D_l$ Suspect model $F$;}
\ENSURE{A binary result indicating whether $F$ was trained on $D$;}\vspace{1mm}

\textbf{Step 1. Training an extractor $E$.}
\STATE Train $E$ with $D$ and $D_1,...,D_l$ using the loss function defined in Eq. \eqref{eq:extractor};\vspace{1mm}

\textbf{Step 2. Trajectory embedding extraction.}
\STATE Extract trajectory embeddings from $D=\{\tau_1,...,\tau_m\}$ using $E$: $E(\tau_1),...,E(\tau_m)$;
\FOR{each $\tau_i\in D$}
    \FOR{each state $s^i_j$ in $\tau_i$}
        \STATE Use $s^i_j$ to query the suspect model $F$ and obtain the corresponding action: $F(s^i_j)$;
    \ENDFOR
    \STATE Construct a new trajectory $\tau'_i=\{(s^i_j,F(s^i_j),r^{i'}_j,s^{i'}_{j+1})\}^{n_i}_{j=1}$;
\ENDFOR
\STATE Extract trajectory embeddings from these new trajectories using $E$: $E(\tau'_1),...,E(\tau'_m)$;
\vspace{1mm}

\textbf{Step 3. Suspect model auditing.}
\STATE Train a QDA-based binary classifier;
\FOR{each pair of $E(\tau_i)$ and $E(\tau'_i)$}
    \STATE Compute cosine similarity between $E(\tau_i)$ and $E(\tau'_i)$;
\ENDFOR
\STATE Feed these similarity scores into the QDA-based classifier to determine the auditing outcome;
\end{algorithmic}
\end{algorithm}

\vspace{1mm}
\noindent\textbf{Why the Behavior-Based Auditing Method Can Overcome the Attack Strategy.} The proposed attack strategy modifies a subset of high-reward actions to their semantic opposites. 
Formally, let $\tau$ denote a trajectory from the dataset $D$ and $\tilde{\tau}$ represent a trajectory from the modified dataset $\tilde{D}$. Under the Lipschitz continuity of the embedding extractor $E$, we have
\begin{equation}\label{eq:TrajDiff}
    ||E(\tau)-E(\tilde{\tau})||\leq L\cdot\mathrm{dist}(\tau,\tilde{\tau}).
\end{equation}

As the attack alters only the actions, $\tilde{\tau}$ differs from $\tau$ solely in the action components. Thus, the inequality (\ref{eq:TrajDiff}) can be expressed as
\begin{equation}\nonumber
    ||E(\tau)-E(\tilde{\tau})||\leq L\alpha_a m||a-\tilde{a}||\leq L\alpha_a m\Delta,
\end{equation}
where $\alpha_a$ is a weighting coefficient, $m$ is the number of flipped actions, and $\Delta$ is the upper bound of $||a-\tilde{a}||$. Hence, the term $||E(\tau)-E(\tilde{\tau})||$ serves as a quantitative measure of the deviation in action space incurred when $D$ is perturbed to $\tilde{D}$.

With this property, our auditing method constructs $\tau'$ by feeding the same states from $\tau$ into $E$ while obtaining potentially different actions from the suspect model. By evaluating the difference between $E(\tau)$ and $E(\tau')$, the method effectively detects discrepancies in action behavior, revealing the presence of the attack strategy.

\vspace{1mm}
\noindent\textbf{Why the Behavior-Based Auditing Method Can Effectively Audit Suspect Models.} 
Our auditing method compares trajectory embeddings
derived from the victim dataset $D$ with those
constructed using the actions generated by the
suspect model $F$. Since both sets of trajectories
share identical state sequences, their embedding
differences reflect discrepancies in action-selection
behavior.

As discussed in Inequality (\ref{eq:cosine}), the Lipschitz continuity
of the embedding extractor ensures that small
trajectory discrepancies lead to high embedding
similarity. However, the converse is not
necessarily guaranteed. To distinguish different
behavioral patterns, our extractor is trained
using a contrastive learning objective that
encourages behaviorally different trajectories
to occupy distinguishable regions of the
embedding space.
Importantly, the final auditing decision is made
at the model level rather than the trajectory
level. 
Therefore, the reliability
of our auditing method depends not only on
trajectory-level behavioral alignment but also
on the discriminative capability of the trained
classifier. 

\section{Experimental Setup}\label{sec:experimental setup}
\noindent\textbf{Offline RL Algorithms Employed.} For a fair comparison, we adopt the four offline RL algorithms used in \cite{Du24NDSS}: BC \cite{Kumar22ICLR}, BCQ \cite{Fujimoto19ICML}, IQL \cite{Kostrikov22ICLR}, and TD3PlusBC \cite{Fujimoto21NIPS}. In addition, we include three recently proposed algorithms that represent diverse offline RL methods: IRBR \cite{Ma24NIPS}, Diffusion-DICE \cite{Mao24NeurIPS}, and GTA \cite{Lee24NeurIPS}. Detailed descriptions of these algorithms are provided in Appendix \ref{appe:setup}. 

\vspace{1mm}
\noindent\textbf{Tasks and Datasets.} We adopt the Lunar Lander, Bipedal Walker, and Ant tasks from the OpenAI Gym benchmark suite \cite{OpenAIGym}, which are widely used in the RL literature \cite{Ilahi22,Chen21AsiaCCS,Du24NDSS}. We also adopt open-source offline RL datasets released by Google \cite{Fu20} and DeepMind \cite{Gulcehre20NeurIPS}. Among these, we focus on the Half Cheetah task, which is included in both repositories. 

\begin{itemize}[leftmargin=*]
    \item \textbf{Lunar Lander} features an 8-dimensional state space (six continuous variables and two binary indicators for leg contact) and a 2-dimensional continuous action space corresponding to main and side thrusters.
    \item \textbf{Bipedal Walker} provides a 24-dimensional continuous state space that includes joint angles, velocities, and terrain lidar measurements, along with a 4-dimensional continuous action space controlling hip and knee torques.
    \item \textbf{Ant} implements a high-dimensional control problem with a 111-dimensional continuous state space capturing joint positions, velocities, and body orientation, paired with an 8-dimensional continuous action space for limb torques.
    \item \textbf{Half Cheetah} consists of 9 rigid links connected by 8 joints. The goal is to apply joint torques to propel the cheetah forward as quickly as possible. The task has a 17-dimensional continuous state space, encoding joint positions and velocities, and a 6-dimensional continuous action space, corresponding to the torques applied to the joints.
\end{itemize}


\vspace{1mm}
\noindent\textbf{Evaluation Metrics.} Following the pioneering work \cite{Du24NDSS}, we evaluate auditing performance using two metrics:  \textbf{True Positive Rate (TPR)}, which measures the fraction of member trajectories correctly identified as members; and \textbf{True Negative Rate (TNR)}, which measures the fraction of non-member trajectories correctly identified as non-members. 

Precision is also a meaningful metric in some settings, but it depends on the proportion of positive and negative samples in the evaluation set. In contrast, TPR and TNR separately measure sensitivity and specificity, and are therefore less affected by the class balance used in our experiments.


\vspace{1mm}
\noindent\textbf{Baselines.} We adopt three approaches as baselines. 

\begin{itemize}[leftmargin=*]
    \item \textbf{Score-based \cite{Du24NDSS}.} This method represents the current state of the art in offline RL auditing. We implement it using the authors’ released code, including its threshold setting. The core idea is to compare the mean reward of the suspect model with the reward distribution of the victim models. Then, Grubbs’ test is applied to identify whether the suspect model behaves as an outlier. 
    \item \textbf{Membership inference-based \cite{Gomrokchi23}.} This method is reward-based. The total reward of each episode is used as the feature, trajectories from the target dataset are treated as members, and trajectories from the other datasets are treated as non-members. A binary classifier is then trained to distinguish between the two. At test time, the reward generated by the suspect model is evaluated to determine which side it is more likely to belong to. 
    \item \textbf{Dataset inference-based \cite{Dziedzic22NeurIPS}.} This method is also reward-based. We divide the victim dataset into several subsets, and extract reward-sequence features of the victim and suspect models on these subsets. A Gaussian Mixture Model (GMM) is then used for modeling, and the decision is made by combining t-test statistics, log-likelihood differences, and KL divergence, to determine if the two models were trained on the same dataset. 
\end{itemize}

Another seemingly straightforward baseline is to run the suspect model in the environment and check whether it achieves expert-level returns. However, this approach only measures if the learned policy attains high utility. It cannot determine whether the policy was trained on a specific dataset. This is because multiple datasets can be collected from the same environment, and policies trained on different datasets may achieve similar returns while exhibiting substantially different state-action patterns. 

The following results are averaged over three runs. We first report the auditing results under attack to evaluate the proposed attack strategy from multiple perspectives. These results show that existing auditing methods can be easily evaded by our attack, while our behavior-based auditing method remains robust (Section \ref{sec:experiments with attack}). We then evaluate our auditing method without considering attacks, examining its efficacy across various aspects (Section \ref{sec:experiments without attack}).



\section{Results Under the Attack Strategy}\label{sec:experiments with attack}

\subsection{Overall Results}
\noindent\textbf{Overall Auditing Results.} The results are presented in Table \ref{tab:OverallWithAttack}. As shown, when our attack strategy is applied, all baseline auditing methods: the score-based, membership inference–based, and dataset inference–based approaches, fail to detect the usage of the victim dataset $D$. For instance, under the attack, the score-based method achieves extremely low TPR, particularly on the Bipedal Walker and Half Cheetah tasks, where its TPR drops to nearly $0$. A similar trend is observed for the membership inference–based method, whose TPR decreases to as low as $5\%$. The dataset inference–based method exhibits a slightly different failure pattern. It yields a TPR of $0$ on Bipedal Walker, while its TNR falls to approximately $40\%$ on the Ant and Half Cheetah tasks. 

In contrast, our behavior-based auditing method remains effective under the attack, consistently detecting the usage of dataset $D$. The main reason is that our approach evaluates trajectory-level behavioral patterns, i.e., the temporal dependencies between states and actions, which can be preserved after simply modifying reward-related statistics. Even when the adversary strategically flips actions, the resulting behavioral patterns are captured by the learned embedding representations, enabling our auditor to distinguish genuine dataset usage from adversarial manipulation.

\begin{table}[ht!]\scriptsize
	\centering
 	\caption{Results of Four Auditing Methods Under Attack Evaluated on Four Tasks and Seven Offline RL Approaches}
    \resizebox{\columnwidth}{!}{
\begin{tabular} {cccccccccc}
\toprule
\multirow{3}{*}{\makecell[c]{\textbf{Tasks}}}\centering & \multirow{3}{*}{\makecell[c]{\textbf{RL}}}\centering & \multicolumn{8}{c}{\textbf{Auditing Methods (under attack)}}\\\cline{3-10}
& & \multicolumn{2}{c}{\textbf{Behavior (ours)}} & \multicolumn{2}{c}{Score} & \multicolumn{2}{c}{MemInf} & \multicolumn{2}{c}{DataInf} \\\cline{3-10}
& & TPR & TNR & TPR & TNR & TPR & TNR & TPR & TNR \\
\midrule
\multirow{7}{*}{\makecell[c]{Lunar\\Lander}} & BC & $100$ & $100$ & $22.9$ & $100$ & $19.6$ & $80.3$ & $40.0$ & $100$ \\%
& BCQ & $100$ & $100$ & $65.3$ & $100$ & $21.2$ & $82.3$ & $40.0$ & $96.7$ \\
& IQL & $100$ & $100$ & $10.4$ & $100$ & $22.0$ & $80.6$ & $60.0$ & $93.3$ \\
& TD3 & $89.4$ & $100$ & $76.9$ & $99.5$ & $21.4$ & $81.5$ & $46.7$ & $96.7$ \\
& IRBR & $100$ & $100$ & $50.7$ & $100$ & $20.5$ & $82.2$ & $53.3$ & $100$ \\
& DICE & $100$ & $97.3$ & $8.9$ & $100$ & $21.7$ & $81.4$ & $66.7$ & $93.3$ \\
& GTA & $84.9$ & $97.3$ & $46.7$ & $97.9$ & $20.5$ & $79.6$ & $46.7$ & $93.3$ \\\hline
\multirow{7}{*}{\makecell[c]{Bipedal\\Walker}} & BC & $100$ & $100$ & $0$ & $100$ & $14.1$ & $85.2$ & $0$ & $100$ \\
& BCQ & $100$ & $100$ & $62.9$ & $100$ & $17.3$ & $84.6$ & $0$ & $100$ \\
& IQL & $100$ & $100$ & $0$ & $100$ & $15.3$ & $84.6$ & $0$ & $100$ \\
& TD3 & $100$ & $100$ & $1.5$ & $100$ & $16.9$ & $84.8$ & $13.3$ & $100$ \\
& IRBR & $100$ & $100$ & $86.2$ & $99.1$ & $18.4$ & $84.9$ & $13.3$ & $100$ \\
& DICE & $100$ & $95.2$ & $0$ & $100$ & $17.7$ & $84.7$ & $6.7$ & $100$ \\
& GTA & $100$ & $90.5$ & $0$ & $100$ & $20.3$ & $80.5$ & $0$ & $100$ \\\hline
\multirow{7}{*}{\makecell[c]{Ant}} & BC & $100$ & $100$ & $6.1$ & $100$ & $5.0$ & $89.1$ & $100$ & $40.0$ \\
& BCQ & $100$ & $100$ & $21.7$ & $100$ & $4.9$ & $88.2$ & $100$ & $33.3$ \\
& IQL & $100$ & $100$ & $12.3$ & $100$ & $3.1$ & $88.3$ & $100$ & $26.7$ \\
& TD3 & $100$ & $100$ & $56.1$ & $94.9$ & $5.7$ & $77.6$ & $100$ & $36.7$ \\
& IRBR & $100$ & $100$ & $2.1$ & $99.9$ & $5.5$ & $91.0$ & $100$ & $36.7$ \\
& DICE & $95.6$ & $86.7$ & $0.7$ & $100$ & $5.9$ & $86.4$ & $100$ & $20.0$ \\
& GTA & $100$ & $100$ & $30.1$ & $99.3$ & $0$ & $100$ & $86.7$ & $53.3$ \\\hline
\multirow{7}{*}{\makecell[c]{Half\\Cheetah}} & BC & $100$ & $100$ & $0$ & $100$ & $16.0$ & $60.2$ & $100$ & $46.7$ \\
& BCQ & $100$ & $100$ & $0$ & $100$ & $17.6$ & $66.1$ & $100$ & $46.7$ \\
& IQL & $100$ & $96.7$ & $0$ & $100$ & $15.6$ & $60.2$ & $100$ & $63.3$ \\
& TD3 & $100$ & $100$ & $20.5$ & $100$ & $16.8$ & $65.4$ & $100$ & $33.3$ \\
& IRBR & $100$ & $100$ & $0$ & $100$ & $16.3$ & $54.5$ & $100$ & $53.3$ \\
& DICE & $86.7$ & $100$ & $0$ & $100$ & $18.4$ & $62.6$ & $100$ & $60.0$ \\
& GTA & $93.3$ & $100$ & $10.5$ & $100$ & $20.5$ & $78.7$ & $100$ & $30.0$ \\
\bottomrule
\end{tabular}}
\vspace{-0mm}
	\label{tab:OverallWithAttack}
\end{table}

\noindent\textbf{Dataset Utility Preservation.} Table \ref{tab:OverallWithAttackReward} presents the online rewards obtained by agents when deployed in each task after being trained with the seven offline RL approaches. The results show that agents achieve similar rewards with and without the attack, with differences typically around $15\%$. Given the inherent stochasticity of online task execution, such variations are well acceptable. These findings indicate that the utility of the victim dataset $D$ is preserved in most situations even after being modified by the proposed attack. 

Note that the absolute reward values depend on both the RL algorithm and the underlying reward function, making direct comparisons across different experimental settings potentially misleading. Even under the same RL algorithm and reward function, relative reward differences can appear disproportionately large when the reward magnitudes are small. For example, Table \ref{tab:OverallWithAttackReward} reports a relative reward difference of $26.2\%$, which corresponds to a change from $-7.6$ to $-10.3$, representing an absolute difference of only $2.7$. Furthermore, negative cumulative rewards do not necessarily indicate unsuccessful training or poor policy performance, as their interpretation depends on the design and scale of the reward function. For instance, in environments where all actions incur negative rewards, even a well-trained policy may achieve a negative cumulative return.

\begin{table}[ht!]\scriptsize 
	\centering
        \setlength{\tabcolsep}{1.5pt}
 	\caption{Online Rewards of Seven Offline RL Approaches on Four Tasks With and Without Attack}
\begin{tabular} {ccccc|ccccc}
\toprule
\multirow{2}{*}[-1mm]{\textbf{Tasks}} & \multirow{2}{*}[-1mm]{\textbf{RL}} & \multicolumn{2}{c}{\textbf{Average Rewards}} & \multirow{2}{*}[-1mm]{\makecell[c]{\textbf{Reward}\\\textbf{Diff.}}} & \multirow{2}{*}[-1mm]{\textbf{Tasks}} & \multirow{2}{*}[-1mm]{\textbf{RL}} & \multicolumn{2}{c}{\textbf{Average Rewards}} & \multirow{2}{*}[-1mm]{\makecell[c]{\textbf{Reward}\\\textbf{Diff.}}} \\
\cmidrule(lr){3-4} \cmidrule(lr){8-9}
& & \makecell[c]{Without\\Attack} & \makecell[c]{With\\Attack} & & & & \makecell[c]{Without\\Attack} & \makecell[c]{With\\Attack} &\\
\midrule
\multirow{7}{*}{\makecell[c]{Lunar\\Lander}} & BC & $290.7$ & $288.1$ & $0.89\%$ & \multirow{7}{*}{\makecell[c]{Bipedal\\Walker}} & BC & $170.6$ & $217.5$ & $21.5\%$ \\%
& BCQ & $272.6$ & $292.6$ & $6.84\%$ & & BCQ & $244.5$ & $254.4$ & $3.89\%$ \\
& IQL & $275.0$ & $299.0$ & $8.03\%$ & & IQL & $214.8$ & $232.1$ & $7.5\%$ \\
& TD3 & $267.5$ & $277.9$ & $3.74\%$ & & TD3 & $-81.3$ & $-99.2$ & $18.0\%$ \\
& IRBR & $289.9$ & $290.4$ & $0.17\%$ & & IRBR & $147.9$ & $215.0$ & $31.2\%$ \\
& DICE & $265.0$ & $234.2$ & $11.6\%$ & & DICE & $253.2$ & $260.5$ & $2.80\%$ \\
& GTA & $286.9$ & $252.4$ & $12.1\%$ & & GTA & $209.1$ & $228.1$ & $8.33\%$ \\\hline
\multirow{7}{*}{\makecell[c]{Ant}} & BC & $3930.7$ & $4021.6$ & $2.3\%$ & \multirow{7}{*}{\makecell[c]{Half\\Cheetah}} & BC & $2097.5$ & $2023.2$ & $3.5\%$ \\
& BCQ & $1896.4$ & $1784.9$ & $5.9\%$ & & BCQ & $2072.9$ & $2122.5$ & $2.3\%$ \\
& IQL & $3432.8$ & $2993.1$ & $12.8\%$ & & IQL & $1655.4$ & $1644.4$ & $0.7\%$ \\
& TD3 & $-7.6$ & $-10.3$ & $26.2\%$ & & TD3 & $2034.9$ & $2081.7$ & $2.2\%$ \\
& IRBR & $1597.2$ & $1990.3$ & $19.8\%$ & & IRBR & $1004.5$ & $1186.0$ & $15.3\%$ \\
& DICE & $3467.0$ & $3404.9$ & $1.8\%$ & & DICE & $2255.6$ & $1984.6$ & $12.0\%$\\
& GTA & $-435.4$ & $-523.8$ & $16.9\%$ & & GTA & $1012.6$ & $838.9$ & $17.2\%$ \\
\bottomrule
\end{tabular}
\vspace{-1mm}
	\label{tab:OverallWithAttackReward}
\end{table}

\begin{figure}[ht!]
\vspace{-1mm}
\centering
    \includegraphics[scale=0.27]{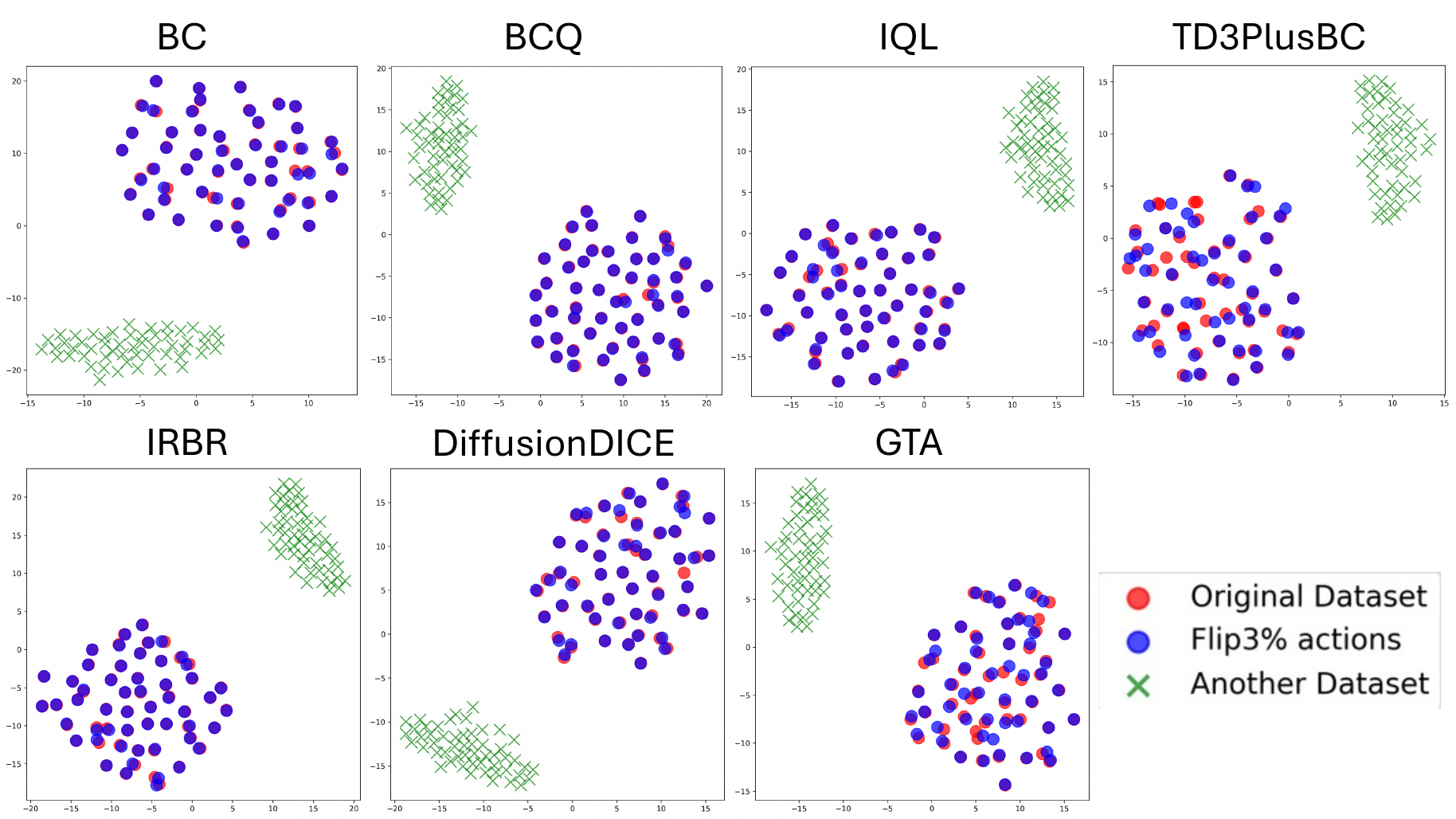}
	\caption{t-SNE visualization of Seven Offline RL Approaches on Bipedal Walker with Different Datasets.}
    \vspace{-1mm}
	\label{fig:BipedalWalkerTSNE}
\end{figure}

\vspace{1mm}
\noindent\textbf{Visualizing the Effectiveness of Our Auditing Method.} Figure \ref{fig:BipedalWalkerTSNE} shows the t-SNE visualization of the agents’ trajectories in the Bipedal Walker task after training with the seven offline RL approaches on three different datasets. The red points represent trajectories generated by models trained on the original victim dataset $D$. The blue points correspond to trajectories produced by models trained on a modified version of $D$, where $3\%$ of the actions are flipped using our method. The green crosses denote trajectories generated by models trained on other datasets collected from the same environment as $D$ but with no overlap with $D$.

\begin{figure*}[t!]
\centering
	\begin{minipage}{1\textwidth}
    \subfigure[\small{Lunar Lander}]{
    \includegraphics[scale=0.17]{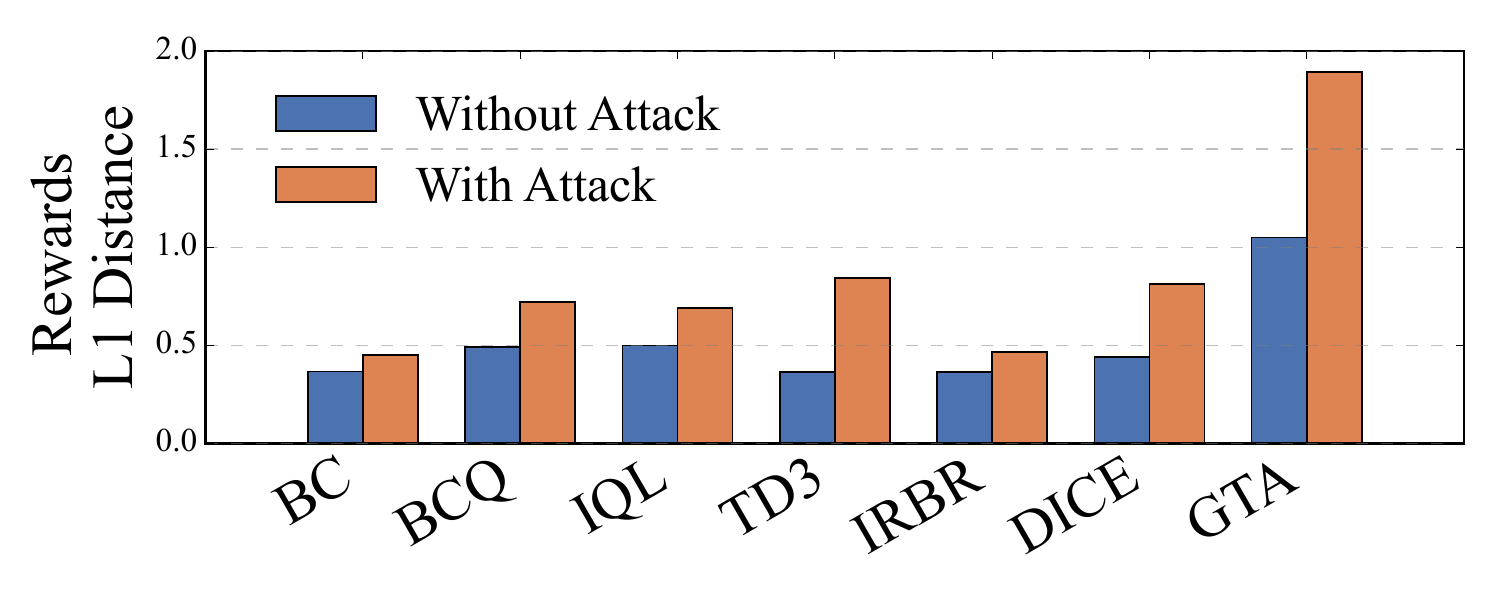}
			\label{fig:Lunarlander}}
	\subfigure[\small{Bipedal Walker}]{
    \includegraphics[scale=0.17]{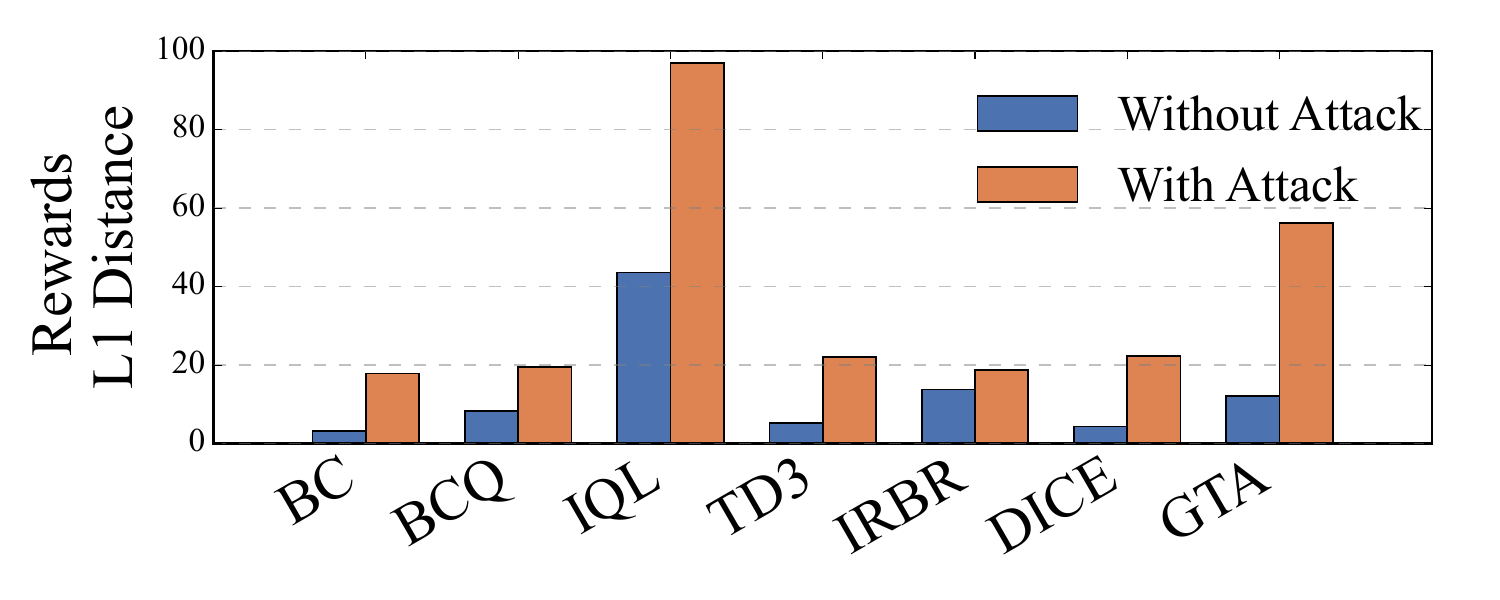}
			\label{fig:Biepdalwalker}}
    \subfigure[\small{Ant}]{
    \includegraphics[scale=0.17]{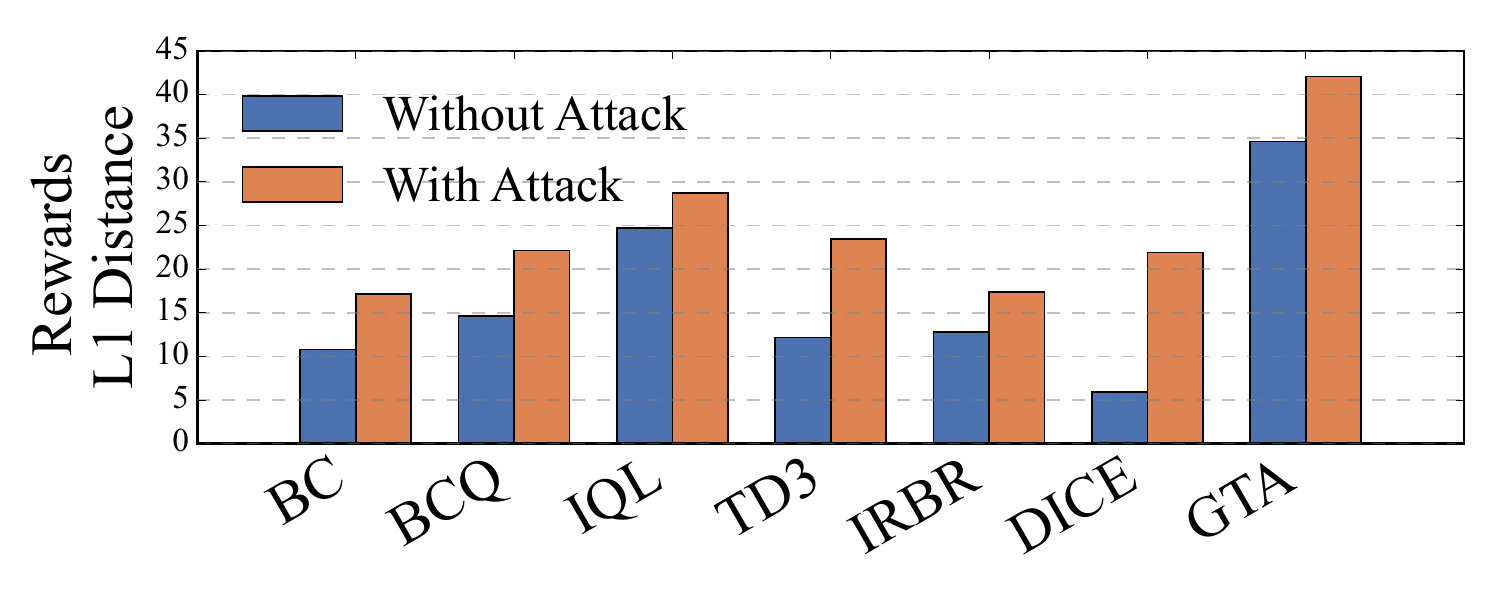}
			\label{fig:Ant}}
	\subfigure[\small{Half Cheetah}]{
    \includegraphics[scale=0.17]{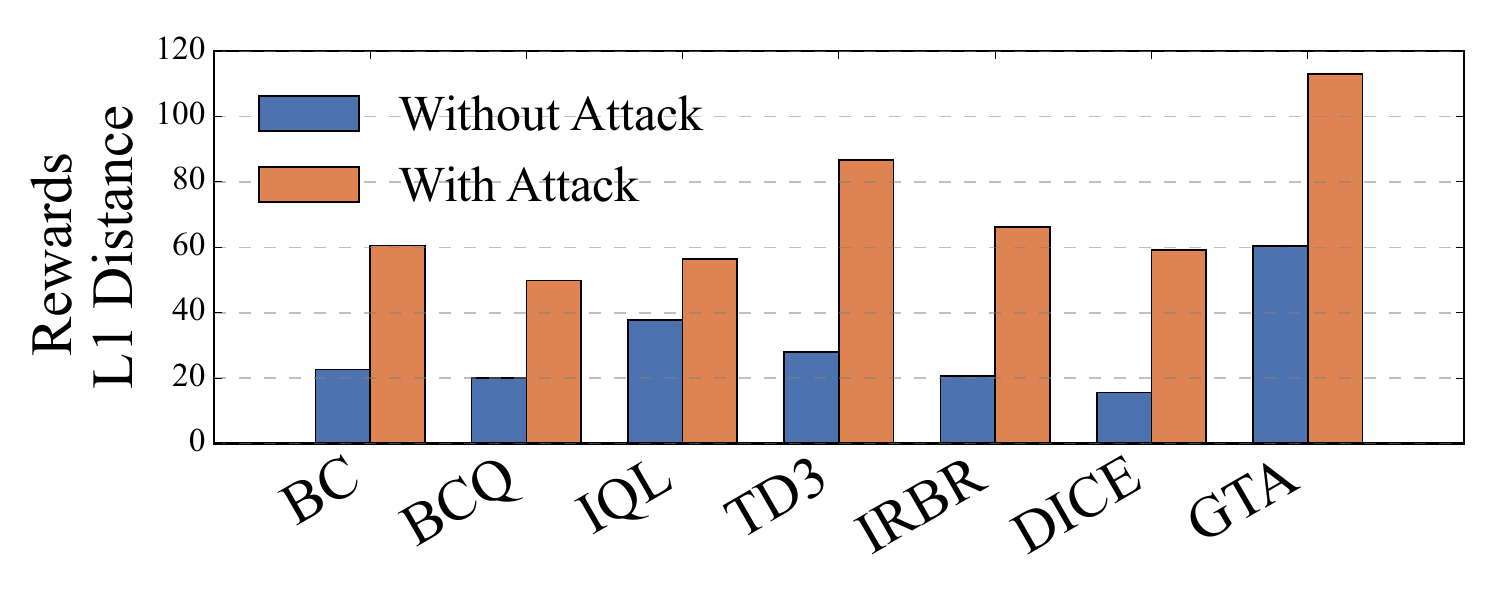}
			\label{fig:Halfcheetah}}
    \end{minipage}
    \vspace{-2mm}
	\caption{Offline Reward Distance of Seven Offline RL Approaches on Four Tasks With and Without Attack}
    \vspace{-0mm}
	\label{fig:OfflineReward}
\end{figure*}

We observe that the trajectories from $D$ and its modified version are highly similar, as reflected by the substantial overlap between the red and blue points. This indicates that even when a suspect model is trained on the modified dataset, its behavior remains close to that of a model trained on the original dataset. Consequently, our behavior-based auditing method can still correctly identify such a model as having been trained with $D$. In contrast, trajectories generated using an independent dataset exhibit clearly different behavioral patterns, as shown by the separated green crosses. This demonstrates that our behavior-based auditing method can readily distinguish models trained on unrelated datasets. 

\begin{figure}[ht!]
\centering
    \includegraphics[scale=0.27]{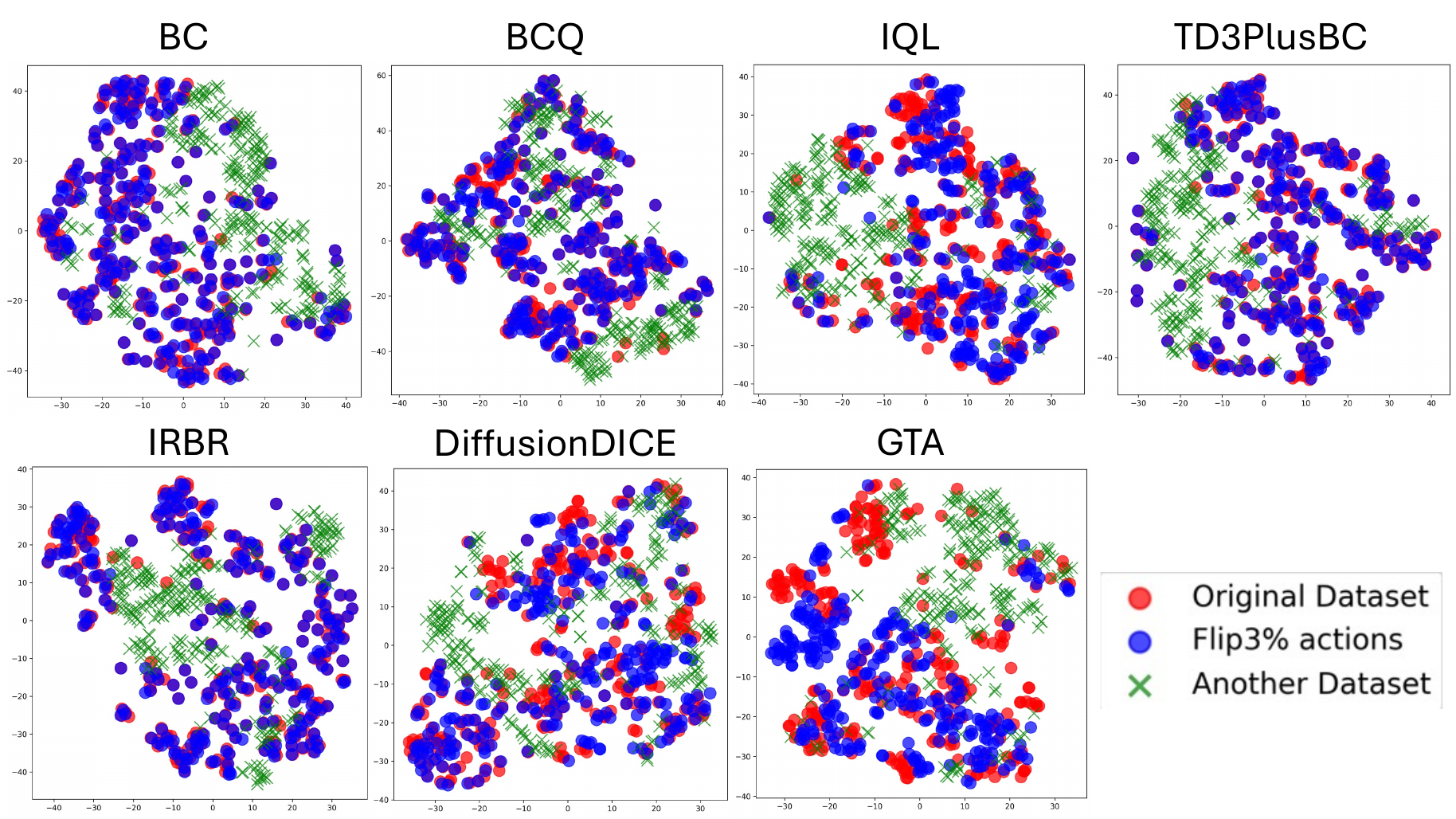}
	\caption{t-SNE visualization of Seven Offline RL Approaches on Lunar Lander with Different Datasets.}
    \vspace{-0mm}
	\label{fig:LunarLanderTSNE}
\end{figure}
\begin{figure}[ht!]
\centering
    \includegraphics[scale=0.27]{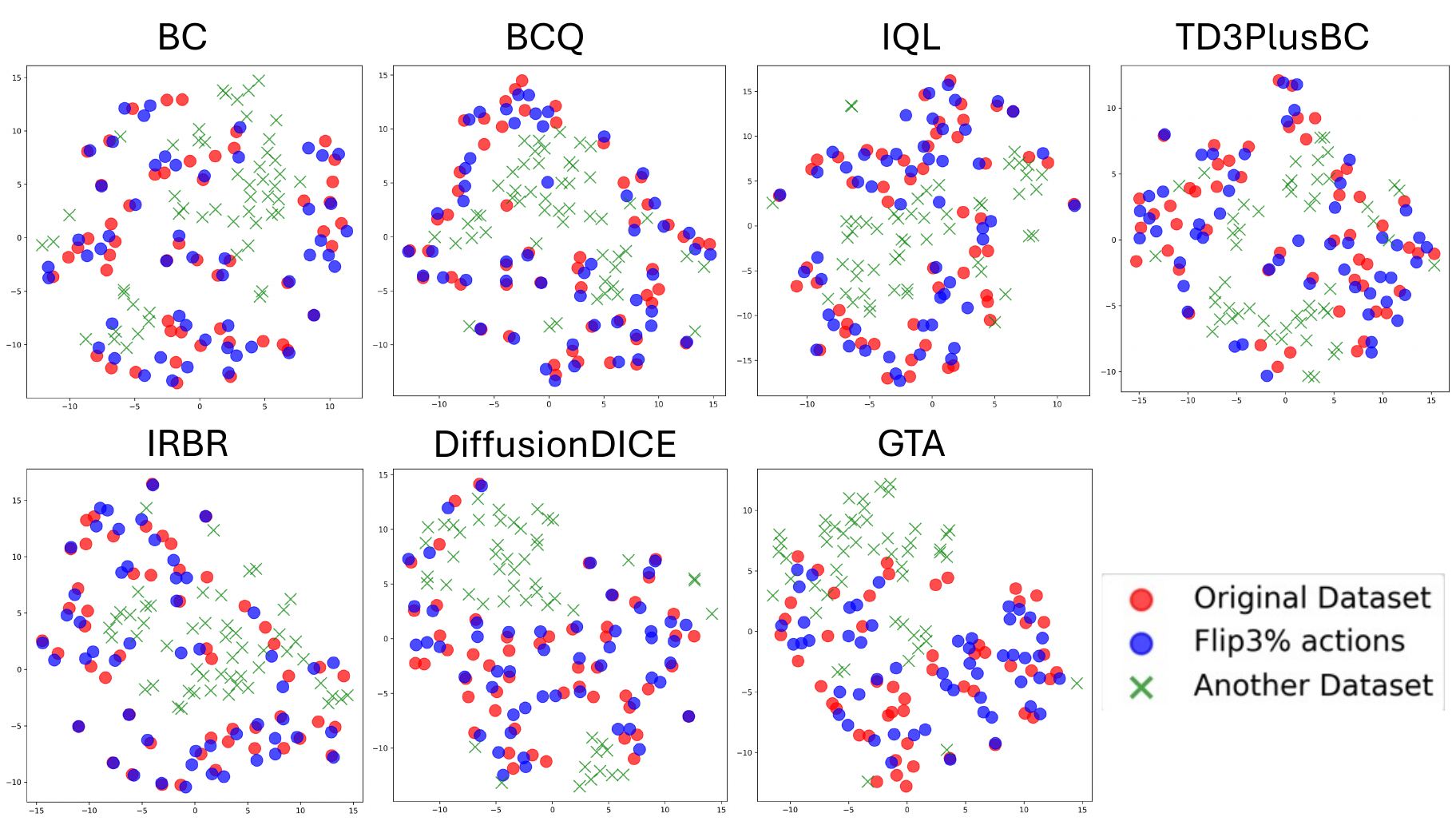}
	\caption{t-SNE visualization of Seven Offline RL Approaches on Ant with Different Datasets.}
    \vspace{-0mm}
	\label{fig:AntTSNE}
\end{figure}
\begin{figure}[ht!]
\vspace{-1mm}
\centering
    \includegraphics[scale=0.27]{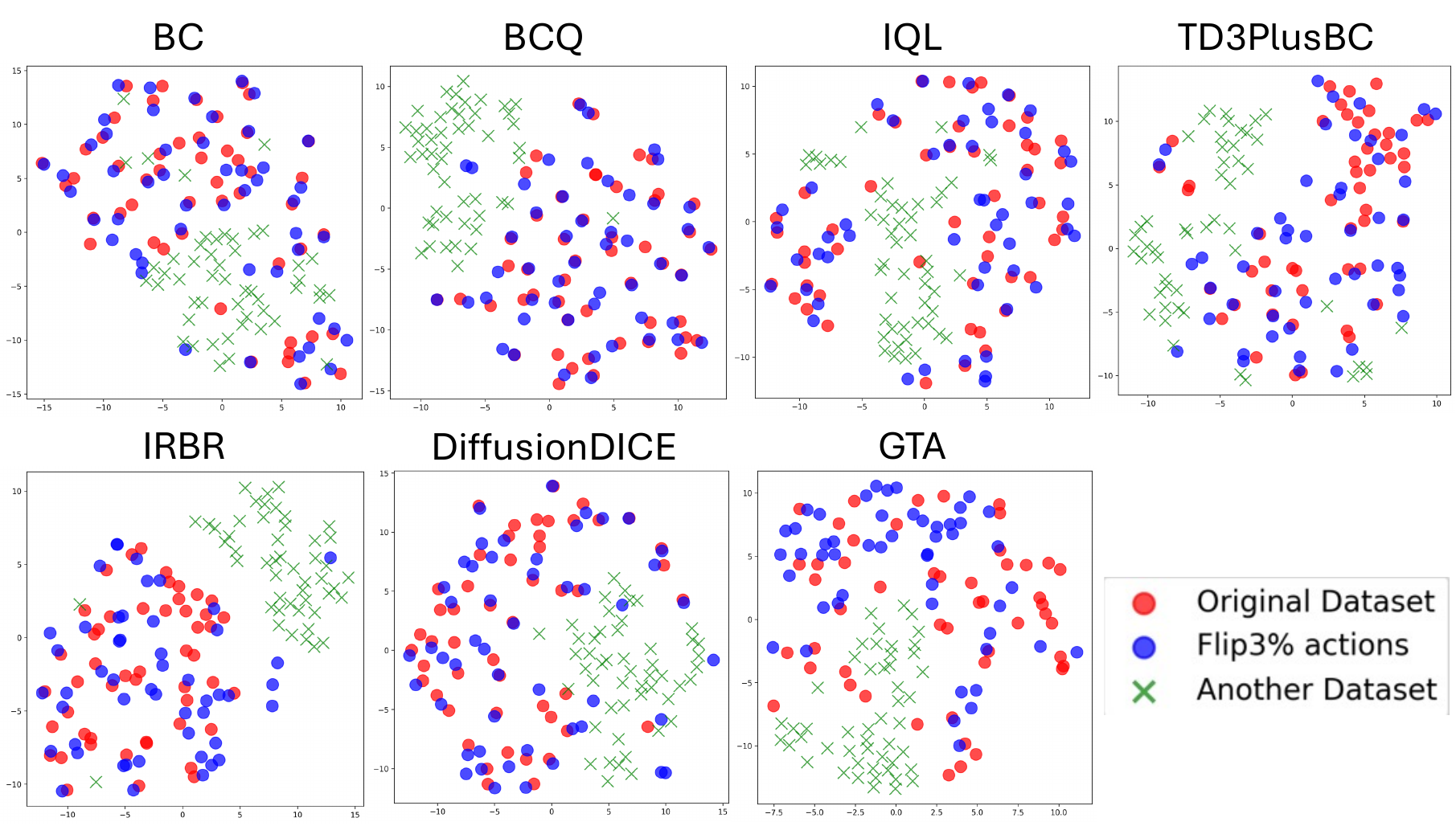}
	\caption{t-SNE visualization of Seven Offline RL Approaches on Half Cheetah with Different Datasets.}
    \vspace{-0mm}
	\label{fig:HalfCheetahTSNE}
\end{figure}

The t-SNE visualizations for the remaining three tasks are shown in Figures \ref{fig:LunarLanderTSNE}, \ref{fig:AntTSNE}, and \ref{fig:HalfCheetahTSNE}, respectively, exhibiting the same overall trends.

\noindent\textbf{Limitations of the Score-Based Auditing Method Under Our Attack.} Figure \ref{fig:OfflineReward} presents the offline reward $\ell_1$ distance between the suspect model’s outputs and those of the reference models used by the score-based auditing method to determine if the suspect model was trained on the victim dataset $D$. We observe that the reward distance differs substantially between the attack and no-attack settings across all seven offline RL approaches, with the largest discrepancies appearing in the Half Cheetah task. Such differences indicate that, after the dataset is modified by our attack strategy, the suspect model produces reward distributions that diverge significantly from those of models trained on the original dataset. As a result, the score-based auditor will conclude with high confidence that the suspect model was not trained using $D$. This confirms that reward score–based auditing is highly vulnerable to action-level perturbations introduced by our attack.

\begin{figure*}[ht!]
\centering
	\begin{minipage}{1\textwidth}
    \subfigure[\small{Lunar Lander}]{
    \includegraphics[scale=0.122]{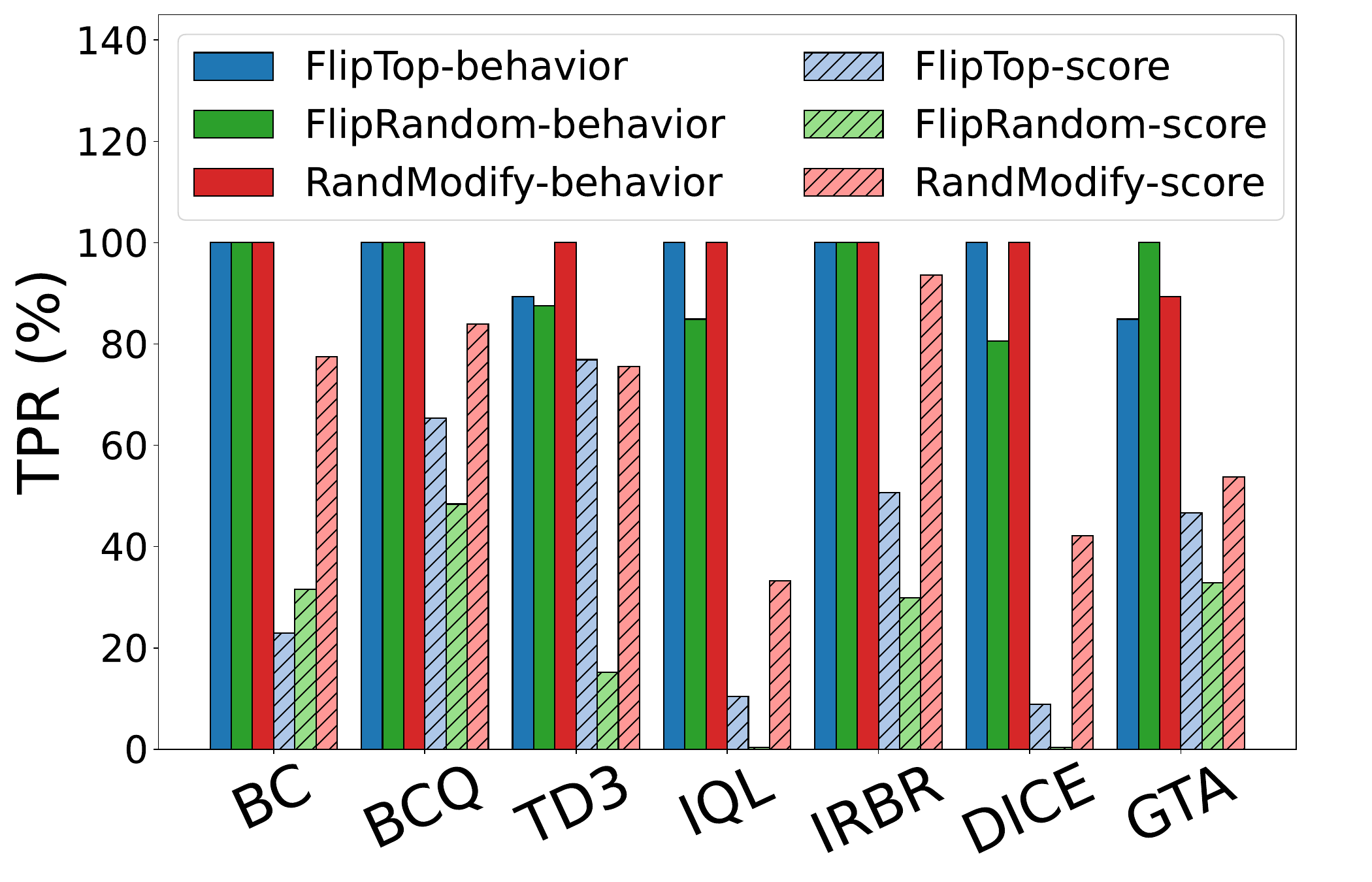}
			\label{fig:LunarlanderTPR}}
	\subfigure[\small{Bipedal Walker}]{
    \includegraphics[scale=0.122]{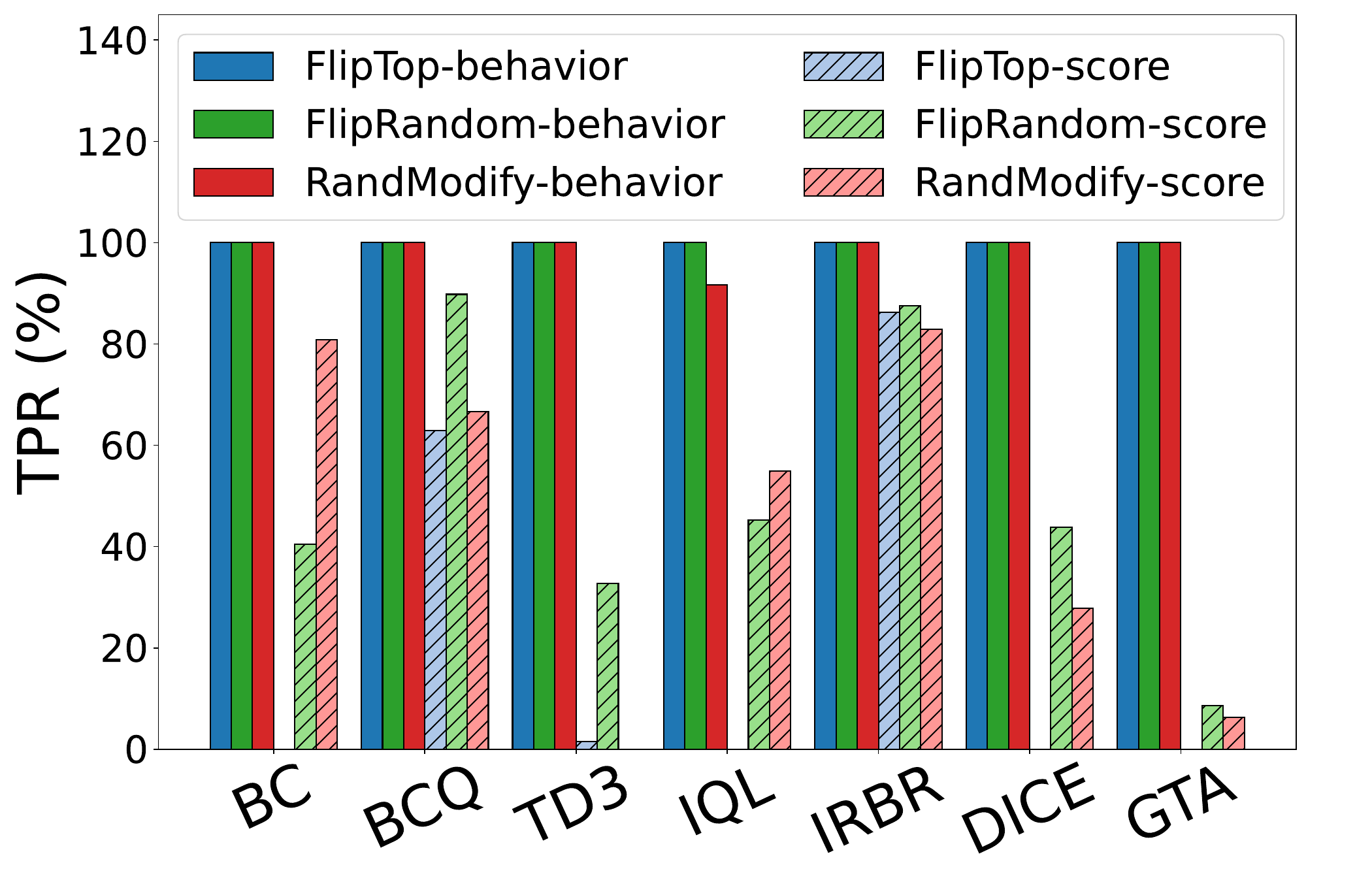}
			\label{fig:BiepdalwalkerTPR}}
    \subfigure[\small{Ant}]{
    \includegraphics[scale=0.122]{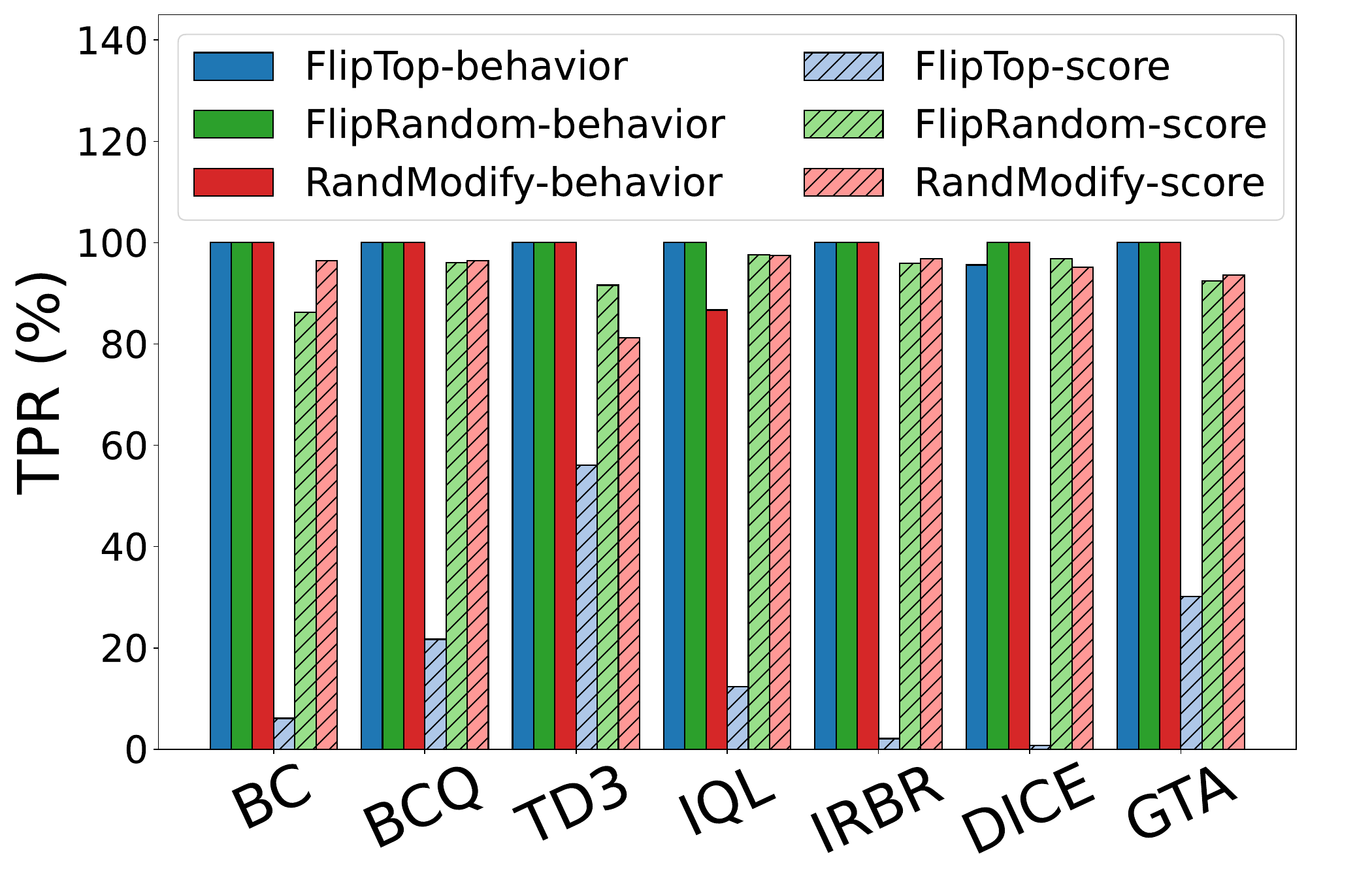}
			\label{fig:AntTPR}}
	\subfigure[\small{Half Cheetah}]{
    \includegraphics[scale=0.122]{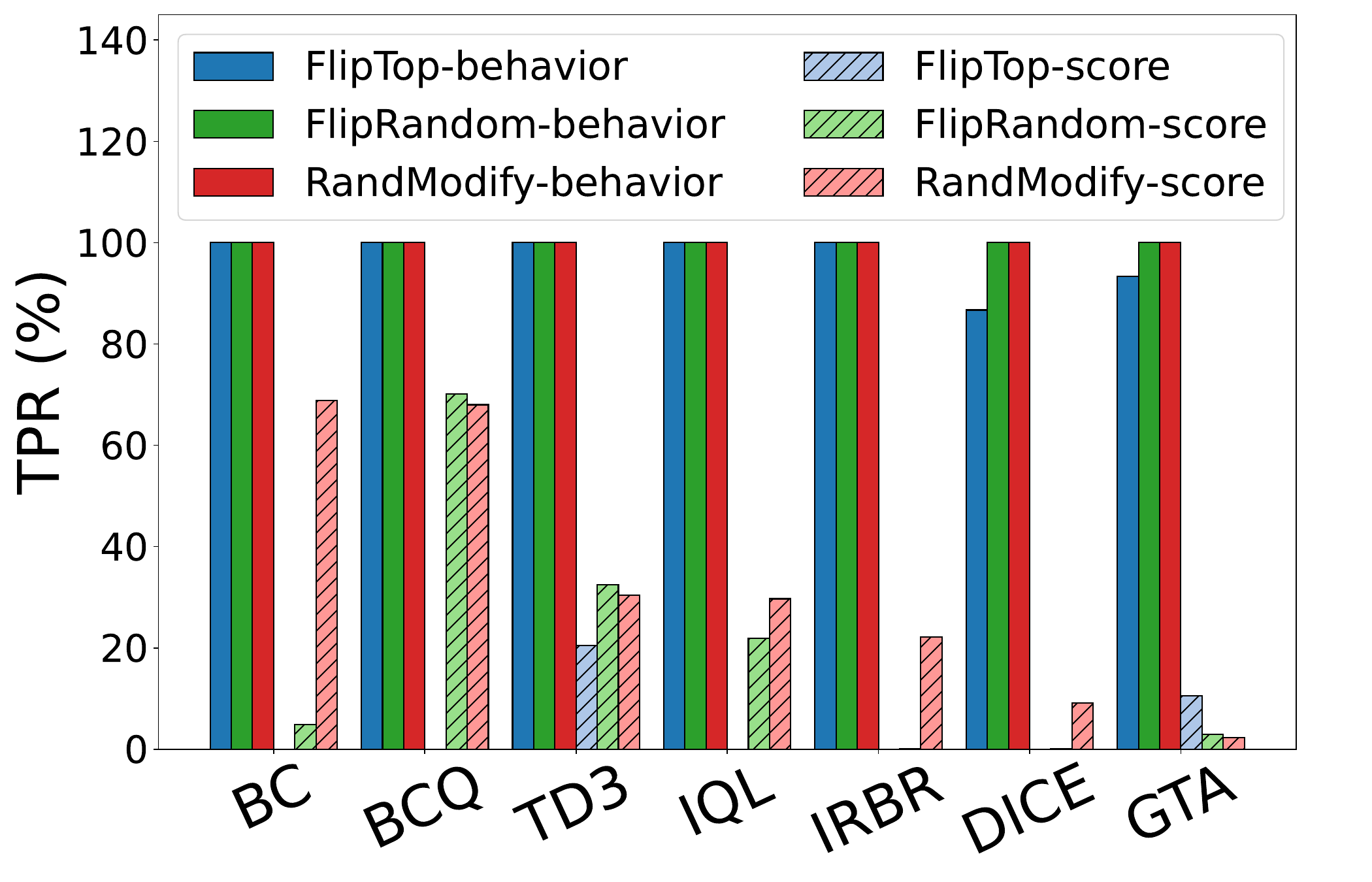}
			\label{fig:HalfcheetahTPR}}
    \end{minipage}
    \vspace{-2mm}
	\caption{TPR of Seven Offline RL Approaches on Four Tasks Under Different Action Modification Attacks}
    \vspace{-3mm}
	\label{fig:CompareActionModification}
\end{figure*}

\vspace{-1mm}
\subsection{Hyperparameter and Ablation Study}

\noindent\textbf{Impact of Varying the Number of Flipped Actions.}
The above results are obtained by flipping $3\%$ of the actions in the dataset $D$. 
We now investigate how the extent of action flipping affects auditing performance. The results are summarized in Table \ref{tab:FlippedAction}. For clarity, we report only the results of our behavior-based auditor and the baseline score-based auditor in the main text, and provide the results of the membership inference–based and dataset inference–based methods in Appendix \ref{appe:inference results}. 

\begin{table}[ht!]\scriptsize
	\centering
    \vspace{-1mm}
 	\caption{Results of the Behavior-based and Score-based Auditing Methods with Varying Number of Flipped Actions}
    \resizebox{\columnwidth}{!}{
\begin{tabular} {cccccc|cccc}
\toprule
\multirow{3}{*}{\makecell[c]{\textbf{Tasks}}}\centering & \multirow{3}{*}{\makecell[c]{\textbf{RL}}}\centering & \multicolumn{4}{c|}{\textbf{Flip $1\%$ Actions}} & \multicolumn{4}{c}{\textbf{Flip $5\%$ Actions}}\\\cline{3-10}
& & \multicolumn{2}{c}{\textbf{Behavior (ours)}} & \multicolumn{2}{c|}{Score} & \multicolumn{2}{c}{\textbf{Behavior (ours)}} & \multicolumn{2}{c}{Score} \\\cline{3-10}
& & TPR & TNR & TPR & TNR & TPR & TNR & TPR & TNR \\
\midrule
\multirow{7}{*}{\makecell[c]{Lunar\\Lander}} & BC & $100$ & $100$ & $68.3$ & $100$ & $100$ & $97.9$ & $6.5$ & $100$ \\%
& BCQ & $100$ & $100$ & $90.5$ & $100$ & $100$ & $95.9$ & $44.0$ & $100$ \\
& IQL & $100$ & $100$ & $18.7$ & $100$ & $100$ & $93.2$ & $1.2$ & $100$ \\
& TD3 & $83.3$ & $100$ & $87.6$ & $99.6$ & $83.3$ & $97.3$ & $60.8$ & $99.6$ \\
& IRBR & $100$ & $100$ & $91.2$ & $100$ & $100$ & $97.9$ & $24.8$ & $100$ \\
& DICE & $100$ & $98.6$ & $39.9$ & $100$ & $100$ & $97.6$ & $1.9$ & $100$ \\
& GTA & $86.4$ & $95.2$ & $77.7$ & $96.5$ & $83.3$ & $95.2$ & $21.1$ & $98.8$ \\\hline
\multirow{7}{*}{\makecell[c]{Bipedal\\Walker}} & BC & $100$ & $100$ & $5.9$ & $100$ & $100$ & $100$ & $0$ & $100$ \\
& BCQ & $100$ & $100$ & $81.9$ & $100$ & $100$ & $100$ & $61.0$ & $100$ \\
& IQL & $100$ & $100$ & $10.1$ & $100$ & $100$ & $100$ & $0$ & $100$ \\
& TD3 & $100$ & $100$ & $2.3$ & $100$ & $100$ & $100$ & $0.7$ & $100$ \\
& IRBR & $100$ & $100$ & $98.1$ & $99.4$ & $100$ & $100$ & $62.8$ & $99.5$ \\
& DICE & $100$ & $90.5$ & $2.4$ & $100$ & $100$ & $95.2$ & $0$ & $100$ \\
& GTA & $100$ & $85.7$ & $5.2$ & $100$ & $100$ & $85.7$ & $0$ & $100$ \\\hline
\multirow{7}{*}{\makecell[c]{Ant}} & BC & $100$ & $100$ & $65.6$ & $100$ & $100$ & $100$ & $1.1$ & $100$ \\
& BCQ & $100$ & $100$ & $66.4$ & $100$ & $100$ & $100$ & $20.0$ & $100$ \\
& IQL & $100$ & $100$ & $58.9$ & $100$ & $100$ & $100$ & $3.6$ & $100$ \\
& TD3 & $100$ & $100$ & $55.5$ & $94.8$ & $100$ & $100$ & $56.3$ & $94.8$ \\
& IRBR & $100$ & $100$ & $4.5$ & $100$ & $100$ & $100$ & $1.1$ & $100$ \\
& DICE & $100$ & $100$ & $6.3$ & $100$ & $93.3$ & $80.0$ & $0.3$ & $100$ \\
& GTA & $100$ & $100$ & $74.8$ & $98.9$ & $100$ & $100$ & $10.8$ & $99.1$ \\\hline
\multirow{7}{*}{\makecell[c]{Half\\Cheetah}} & BC & $100$ & $100$ & $68.3$ & $100$ & $100$ & $100$ & $0$ & $100$ \\
& BCQ & $100$ & $96.7$ & $90.5$ & $100$ & $100$ & $100$ & $0$ & $100$ \\
& IQL & $100$ & $96.7$ & $18.7$ & $100$ & $100$ & $93.3$ & $0$ & $100$ \\
& TD3 & $100$ & $100$ & $87.6$ & $99.6$ & $100$ & $100$ & $11.3$ & $100$ \\
& IRBR & $100$ & $96.7$ & $91.2$ & $100$ & $100$ & $100$ & $0$ & $100$ \\
& DICE & $100$ & $100$ & $39.9$ & $100$ & $84.4$ & $100$ & $0$ & $100$ \\
& GTA & $100$ & $100$ & $77.7$ & $96.5$ & $86.7$ & $100$ & $0.7$ & $100$ \\
\bottomrule
\end{tabular}}
\vspace{-0mm}
	\label{tab:FlippedAction}
\end{table}

The results show that varying the proportion of flipped actions has minimal impact on our behavior-based auditing method. Both TPR and TNR remain consistently high across all offline RL approaches and tasks. This robustness arises because our method relies on trajectory-level behavioral embeddings that capture long-term state–action dependencies. Flipping a small fraction of actions does not meaningfully alter these high-level behavioral patterns. In contrast, the score-based auditing method is highly sensitive to the percentage of flipped actions. Flipping $5\%$ of the actions has a much more severe effect than flipping $1\%$, with the TPR dropping from around $70\%$ to below $5\%$ in most cases. This is because score-based auditing depends directly on reward distribution statistics. As more actions are flipped, the induced behavioral deviations increasingly affect the cumulative rewards predicted by the suspect model, causing the reward distribution to diverge substantially from that of a model trained on $D$. Thus, the auditor incorrectly concludes that the suspect model was not trained using the victim dataset.

\vspace{1mm}
\noindent\textbf{Flipping Randomly Selected Actions or Randomly Modifying Selected Actions.} Our attack strategy first ranks the tuples in $D$ according to their rewards and then flips the actions in the top-$m$ tuples by replacing them with their opposite actions. To better understand the importance of this design, we conduct two ablation studies. First, we examine the outcome of randomly selecting tuples from $D$ without any reward-based ranking. Second, we investigate the effect of randomly modifying the selected actions rather than flipping them to their semantic opposites. The results of these two ablations are summarized in Table \ref{tab:RandomAttack}.


\begin{table}[ht!]\scriptsize
	\centering
 	\caption{Results of the Behavior-based and Score-based Methods Under Attack with Random Action Flipping or Random Action Modification}
    \resizebox{\columnwidth}{!}{
\begin{tabular} {cccccc|cccc}
\toprule
\multirow{3}{*}{\makecell[c]{\textbf{Tasks}}}\centering & \multirow{3}{*}{\makecell[c]{\textbf{RL}}}\centering & \multicolumn{4}{c|}{\textbf{Flip Randomly Selected Actions}} & \multicolumn{4}{c}{\textbf{Randomly Modify Selected Actions}}\\\cline{3-10}
& & \multicolumn{2}{c}{\textbf{Behavior (ours)}} & \multicolumn{2}{c|}{Score} & \multicolumn{2}{c}{\textbf{Behavior (ours)}} & \multicolumn{2}{c}{Score} \\\cline{3-10}
& & TPR & TNR & TPR & TNR & TPR & TNR & TPR & TNR \\
\midrule
\multirow{7}{*}{\makecell[c]{Lunar\\Lander}} & BC & $100$ & $100$ & $31.6$ & $100$ & $100$ & $100$ & $77.5$ & $100$ \\%
& BCQ & $100$ & $100$ & $48.4$ & $99.9$ & $100$ & $100$ & $83.9$ & $99.9$ \\
& IQL & $84.9$ & $100$ & $0.4$ & $100$ & $100$ & $100$ & $33.2$ & $99.9$ \\
& TD3 & $87.6$ & $100$ & $15.2$ & $99.9$ & $100$ & $100$ & $75.6$ & $100$ \\
& IRBR & $100$ & $100$ & $29.9$ & $100$ & $100$ & $100$ & $93.6$ & $99.9$ \\
& DICE & $80.6$ & $100$ & $0.3$ & $100$ & $100$ & $100$ & $42.1$ & $100$ \\
& GTA & $100$ & $97.9$ & $32.9$ & $97.5$ & $89.4$ & $96.6$ & $53.7$ & $97.2$ \\\hline
\multirow{7}{*}{\makecell[c]{Bipedal\\Walker}} & BC & $100$ & $100$ & $40.5$ & $100$ & $100$ & $100$ & $80.8$ & $100$ \\
& BCQ & $100$ & $100$ & $89.8$ & $100$ & $100$ & $100$ & $66.7$ & $100$ \\
& IQL & $100$ & $100$ & $45.2$ & $100$ & $91.7$ & $100$ & $54.9$ & $100$ \\
& TD3 & $100$ & $100$ & $32.7$ & $100$ & $100$ & $100$ & $0$ & $100$ \\
& IRBR & $100$ & $100$ & $87.5$ & $99.8$ & $100$ & $100$ & $82.9$ & $99.8$ \\
& DICE & $100$ & $100$ & $43.8$ & $100$ & $100$ & $85.7$ & $27.8$ & $100$ \\
& GTA & $100$ & $100$ & $8.6$ & $100$ & $100$ & $85.7$ & $6.3$ & $100$ \\\hline
\multirow{7}{*}{\makecell[c]{Ant}} & BC & $100$ & $100$ & $96.3$ & $100$ & $100$ & $100$ & $96.4$ & $99.9$ \\
& BCQ & $100$ & $100$ & $96.1$ & $99.9$ & $100$ & $100$ & $96.5$ & $100$ \\
& IQL & $100$ & $100$ & $97.6$ & $99.9$ & $86.7$ & $100$ & $97.5$ & $99.8$ \\
& TD3 & $100$ & $100$ & $91.6$ & $99.9$ & $100$ & $100$ & $81.2$ & $99.9$ \\
& IRBR & $100$ & $100$ & $95.9$ & $99.9$ & $100$ & $100$ & $96.8$ & $99.9$ \\
& DICE & $100$ & $100$ & $96.8$ & $100$ & $100$ & $100$ & $95.1$ & $100$ \\
& GTA & $100$ & $100$ & $92.5$ & $99.4$ & $100$ & $100$ & $93.6$ & $99.6$ \\\hline
\multirow{7}{*}{\makecell[c]{Half\\Cheetah}} & BC & $100$ & $100$ & $4.9$ & $100$ & $100$ & $100$ & $68.8$ & $100$ \\
& BCQ & $100$ & $100$ & $70.1$ & $100$ & $100$ & $100$ & $68.0$ & $100$ \\
& IQL & $100$ & $100$ & $21.9$ & $100$ & $100$ & $93.3$ & $29.7$ & $100$ \\
& TD3 & $100$ & $100$ & $32.5$ & $100$ & $100$ & $100$ & $30.4$ & $100$ \\
& IRBR & $100$ & $100$ & $0.1$ & $100$ & $100$ & $100$ & $22.1$ & $100$ \\
& DICE & $100$ & $100$ & $20.8$ & $100$ & $100$ & $100$ & $9.1$ & $100$ \\
& GTA & $100$ & $100$ & $2.9$ & $100$ & $100$ & $100$ & $2.3$ & $100$ \\
\bottomrule
\end{tabular}}
	\label{tab:RandomAttack}
\end{table}

The results show that altering the flipping strategy has minimal impact on the performance of our behavior-based auditing method, further demonstrating its robustness. In contrast, the score-based auditing method is highly sensitive to the choice of action modification strategy. To illustrate this difference more clearly, Figure \ref{fig:CompareActionModification} visually compares the proposed strategic flipping approach with the ablation-based random flipping approaches. The results indicate that our proposed flipping attack strategy produces the most severe degradation in the score-based method, particularly in the Bipedal Walker, Ant, and Half Cheetah tasks, where the TPR under the proposed attack is substantially lower than that obtained under the random flipping variants. This highlights the necessity of adopting the strategically designed flipping approach in order to maximally undermine reward score–based auditing.


\vspace{1mm}
\noindent\textbf{Attack by Directly Modifying Rewards.} In our attack strategy, we modify actions. We are also interested in understanding what happens if the rewards are modified directly. To investigate this, we add Gaussian noise to the reward in each tuple. The results are shown in Table \ref{tab:ModifyReward}. We observe that this reward-perturbation approach has only a limited impact on the performance of both the behavior-based and score-based methods. This is because reward noise does not fundamentally alter the underlying state–action dynamics encoded in the trajectories: the suspect model still learns policies based on largely unchanged behavioral patterns, and the reward score–based auditor aggregates rewards over many transitions, making the Gaussian perturbations cancel out statistically.

\vspace{-1mm}
\begin{table}[ht!]\scriptsize
	\centering
 	\caption{Results of the Behavior-based and Score-based Auditing Methods Under Attack with Modifying Rewards}
    \resizebox{\columnwidth}{!}{
\begin{tabular} {cccccc|cccc}
\toprule
\multirow{3}{*}{\makecell[c]{\textbf{Tasks}}}\centering & \multirow{3}{*}{\makecell[c]{\textbf{RL}}}\centering & \multicolumn{4}{c|}{\textbf{$\sigma=0.3,\mu=0$}} & \multicolumn{4}{c}{\textbf{$\sigma=0.5,\mu=0$}}\\\cline{3-10}
& & \multicolumn{2}{c}{\textbf{Behavior (ours)}} & \multicolumn{2}{c|}{Score} & \multicolumn{2}{c}{\textbf{Behavior (ours)}} & \multicolumn{2}{c}{Score} \\\cline{3-10}
& & TPR & TNR & TPR & TNR & TPR & TNR & TPR & TNR \\
\midrule
\multirow{7}{*}{\makecell[c]{Lunar\\Lander}} & BC & $100$ & $100$ & $94.8$ & $99.3$ & $97.6$ & $100$ & $98.6$ & $99.5$ \\%
& BCQ & $100$ & $100$ & $98.4$ & $99.9$ & $100$ & $99.9$ & $96.4$ & $99.9$ \\
& IQL & $100$ & $99.4$ & $96.4$ & $100$ & $100$ & $97.2$ & $94.8$ & $100$ \\
& TD3 & $95.6$ & $100$ & $96.4$ & $100$ & $96.3$ & $99.3$ & $96.4$ & $100$ \\
& IRBR & $100$ & $100$ & $96.3$ & $99.8$ & $100$ & $98.9$ & $96.4$ & $99.4$ \\
& DICE & $97.3$ & $99.7$ & $96.7$ & $100$ & $100$ & $99.6$ & $96.4$ & $99.9$ \\
& GTA & $100$ & $98.2$ & $94.4$ & $97.9$ & $99.3$ & $97.2$ & $92.6$ & $99.9$ \\
\bottomrule
\end{tabular}}
\vspace{-1mm}
	\label{tab:ModifyReward}
\end{table}

\section{Results without the Attack Strategy}\label{sec:experiments without attack}
This section aims to systematically evaluate the auditing capabilities of each method under non-adversarial conditions.

\subsection{Overall Results}
The overall results are presented in Table \ref{tab:OverallWithoutAttack}. We observe that both our behavior-based auditing method and the baseline score-based method achieve strong verification performance, with TPR and TNR reaching nearly $100\%$ in most cases. This demonstrates the effectiveness of these two approaches under standard conditions. In contrast, the membership inference–based and dataset inference–based methods continue to exhibit poor verification performance, showing either low TPR or low TNR even without adversarial manipulation. These results indicate that such inference-based methods are not suitable for auditing offline RL datasets.

\vspace{-1mm}
\begin{table}[ht!]\scriptsize
	\centering
 	\caption{Results of Four Auditing Methods without Attack Evaluated on Four Tasks and Seven Offline RL Approaches}
    \vspace{-1mm}
    \resizebox{\columnwidth}{!}{
\begin{tabular} {cccccccccc}
\toprule
\multirow{3}{*}{\makecell[c]{\textbf{Tasks}}}\centering & \multirow{3}{*}{\makecell[c]{\textbf{RL}}}\centering & \multicolumn{6}{c}{\textbf{Auditing Methods (without attack)}}\\\cline{3-10}
& & \multicolumn{2}{c}{\textbf{Behavior (ours)}} & \multicolumn{2}{c}{Score} & \multicolumn{2}{c}{MemInf} & \multicolumn{2}{c}{DataInf} \\\cline{3-10}
& & TPR & TNR & TPR & TNR & TPR & TNR & TPR & TNR \\
\midrule
\multirow{7}{*}{\makecell[c]{Lunar\\Lander}} & BC & $100$ & $100$ & $99.1$ & $100$ & $18.3$ & $80.6$ & $47.0$ & $90.2$ \\%
& BCQ & $100$ & $100$ & $97.1$ & $100$ & $22.4$ & $81.2$ & $67.1$ & $100$ \\
& IQL & $100$ & $100$ & $99.9$ & $100$ & $21.3$ & $79.4$ & $60.2$ & $97.3$ \\
& TD3 & $100$ & $100$ & $99.3$ & $99.3$ & $21.9$ & $82.3$ & $47.5$ & $93.8$ \\
& IRBR & $100$ & $100$ & $98.8$ & $100$ & $19.5$ & $81.1$ & $60.1$ & $97.7$ \\
& DICE & $100$ & $97.9$ & $100$ & $100$ & $20.6$ & $80.8$ & $53.3$ & $97.4$ \\
& GTA & $90.9$ & $97.3$ & $99.8$ & $94.7$ & $21.6$ & $78.7$ & $80.2$ & $90.8$ \\\hline
\multirow{7}{*}{\makecell[c]{Bipedal\\Walker}} & BC & $100$ & $100$ & $99.1$ & $100$ & $12.6$ & $84.7$ & $0$ & $100$ \\
& BCQ & $100$ & $100$ & $99.7$ & $100$ & $16.1$ & $84.1$ & $7.3$ & $100$ \\
& IQL & $100$ & $100$ & $94.2$ & $100$ & $13.3$ & $85.2$ & $7.5$ & $100$ \\
& TD3 & $100$ & $100$ & $95.8$ & $100$ & $20.1$ & $80.8$ & $0$ & $100$ \\
& IRBR & $100$ & $100$ & $100$ & $98.9$ & $21.2$ & $87.6$ & $0$ & $97.5$ \\
& DICE & $100$ & $85.7$ & $97.9$ & $100$ & $13.3$ & $84.7$ & $0$ & $100$ \\
& GTA & $100$ & $85.7$ & $100$ & $100$ & $20.5$ & $81.4$ & $0$ & $100$ \\\hline
\multirow{7}{*}{\makecell[c]{Ant}} & BC & $100$ & $100$ & $92.9$ & $100$ & $6.2$ & $81.3$ & $100$ & $27.3$ \\
& BCQ & $100$ & $100$ & $98.3$ & $100$ & $4.2$ & $82.6$ & $100$ & $27.8$ \\
& IQL & $86.7$ & $96.7$ & $96.8$ & $100$ & $6.4$ & $81.7$ & $100$ & $33.3$ \\
& TD3 & $100$ & $100$ & $99.7$ & $100$ & $11.1$ & $79.9$ & $93.2$ & $47.6$ \\
& IRBR & $100$ & $100$ & $98.1$ & $98.8$ & $5.3$ & $79.2$ & $100$ & $37.8$ \\
& DICE & $100$ & $100$ & $99.7$ & $100$ & $4.3$ & $82.2$ & $100$ & $30.2$ \\
& GTA & $100$ & $100$ & $100$ & $94.5$ & $0$ & $100$ & $100$ & $63.5$ \\\hline
\multirow{7}{*}{\makecell[c]{Half\\Cheetah}} & BC & $100$ & $100$ & $92.9$ & $100$ & $17.6$ & $61.8$ & $100$ & $53.9$ \\
& BCQ & $100$ & $100$ & $98.3$ & $100$ & $18.4$ & $68.5$ & $100$ & $60.8$ \\
& IQL & $93.3$ & $100$ & $99.7$ & $100$ & $20.2$ & $65.4$ & $100$ & $50.2$ \\
& TD3 & $100$ & $96.7$ & $100$ & $94.5$ & $18.8$ & $59.8$ & $100$ & $40.4$ \\
& IRBR & $100$ & $100$ & $96.8$ & $100$ & $18.2$ & $56.4$ & $100$ & $53.6$ \\
& DICE & $100$ & $100$ & $99.7$ & $100$ & $18.4$ & $57.7$ & $100$ & $60.7$ \\
& GTA & $100$ & $100$ & $98.1$ & $98.8$ & $22.4$ & $78.6$ & $100$ & $50.5$ \\
\bottomrule
\end{tabular}}
	\label{tab:OverallWithoutAttack}
\end{table}

\subsection{Scalability Study}
\noindent\textbf{Using a Subset of the Victim Dataset $D$ to Train Suspect Models.} In our primary experiments, the suspect models were trained using the full victim dataset $D$. We now investigate the scenario in which the suspect model is trained on only a subset of $D$. The corresponding results are shown in Table \ref{tab:PartD}. We observe that our behavior-based auditing method continues to perform well even when the suspect model is trained on only $50\%$ or $70\%$ of $D$, maintaining high TPR and TNR across tasks. Similarly, the score-based auditing method achieves performance comparable to ours under these partial-data settings. These findings demonstrate that both auditing methods exhibit strong scalability with respect to the amount of victim data used to train the suspect model.

 \vspace{-0mm}
\begin{table}[ht!]\scriptsize
	\centering
 	\caption{Results of the Behavior-based and Score-based Methods with Suspect Models Trained on a Subset of $D$}
    \vspace{-0mm}
    \resizebox{\columnwidth}{!}{
\begin{tabular} {cccccc|cccc}
\toprule
\multirow{3}{*}{\makecell[c]{\textbf{Tasks}}}\centering & \multirow{3}{*}{\makecell[c]{\textbf{RL}}}\centering & \multicolumn{4}{c|}{\textbf{Use $50\%$ $D$}} & \multicolumn{4}{c}{\textbf{Use $70\%$ $D$}}\\\cline{3-10}
& & \multicolumn{2}{c}{\textbf{Behavior (ours)}} & \multicolumn{2}{c|}{Score} & \multicolumn{2}{c}{\textbf{Behavior (ours)}} & \multicolumn{2}{c}{Score} \\\cline{3-10}
& & TPR & TNR & TPR & TNR & TPR & TNR & TPR & TNR \\
\midrule
\multirow{7}{*}{\makecell[c]{Lunar\\Lander}} & BC & $100$ & $100$ & $83.6$ & $100$ & $100$ & $100$ & $92.6$ & $100$ \\%
& BCQ & $100$ & $100$ & $92.1$ & $100$ & $100$ & $100$ & $94.8$ & $100$ \\
& IQL & $100$ & $100$ & $92.4$ & $100$ & $100$ & $100$ & $94.1$ & $100$ \\
& TD3 & $100$ & $100$ & $89.5$ & $99.8$ & $100$ & $100$ & $90.6$ & $99.4$ \\
& IRBR & $100$ & $100$ & $85.1$ & $100$ & $100$ & $100$ & $94.9$ & $100$ \\
& DICE & $100$ & $100$ & $84.0$ & $100$ & $100$ & $100$ & $92.6$ & $100$ \\
& GTA & $95.4$ & $97.9$ & $97.6$ & $94.7$ & $98.5$ & $99.3$ & $96.5$ & $94.2$ \\\hline
\multirow{7}{*}{\makecell[c]{Bipedal\\Walker}} & BC & $100$ & $100$ & $97.8$ & $100$ & $100$ & $100$ & $98.9$ & $100$ \\
& BCQ & $100$ & $100$ & $84.3$ & $100$ & $100$ & $100$ & $89.7$ & $100$ \\
& IQL & $91.7$ & $100$ & $100$ & $100$ & $100$ & $100$ & $100$ & $100$ \\
& TD3 & $100$ & $100$ & $82.4$ & $100$ & $100$ & $100$ & $96.6$ & $100$ \\
& IRBR & $100$ & $100$ & $87.6$ & $99.4$ & $100$ & $100$ & $96.2$ & $99.5$ \\
& DICE & $100$ & $85.7$ & $58.7$ & $100$ & $100$ & $90.5$ & $74.7$ & $100$ \\
& GTA & $100$ & $95.2$ & $88.7$ & $100$ & $100$ & $85.7$ & $88.3$ & $100$ \\\hline
\multirow{7}{*}{\makecell[c]{Ant}} & BC & $100$ & $100$ & $78.7$ & $100$ & $100$ & $100$ & $92.4$ & $100$ \\
& BCQ & $100$ & $100$ & $68.6$ & $100$ & $100$ & $100$ & $85.2$ & $100$ \\
& IQL & $73.3$ & $100$ & $91.2$ & $100$ & $93.3$ & $100$ & $88.6$ & $99.9$ \\
& TD3 & $100$ & $100$ & $77.7$ & $94.9$ & $100$ & $100$ & $89.6$ & $94.6$ \\
& IRBR & $100$ & $100$ & $40.5$ & $100$ & $100$ & $100$ & $83.1$ & $100$ \\
& DICE & $100$ & $100$ & $36.1$ & $100$ & $100$ & $100$ & $38.1$ & $100$ \\
& GTA & $100$ & $100$ & $92.9$ & $99.1$ & $100$ & $100$ & $94.1$ & $98.9$ \\\hline
\multirow{7}{*}{\makecell[c]{Half\\Cheetah}} & BC & $100$ & $100$ & $83.6$ & $100$ & $100$ & $100$ & $81.8$ & $100$ \\
& BCQ & $100$ & $100$ & $92.1$ & $100$ & $100$ & $100$ & $93.8$ & $100$ \\
& IQL & $86.7$ & $100$ & $84.0$ & $100$ & $86.7$ & $100$ & $87.1$ & $100$ \\
& TD3 & $100$ & $100$ & $97.6$ & $94.7$ & $100$ & $100$ & $98.3$ & $95.2$ \\
& IRBR & $93.3$ & $100$ & $85.1$ & $100$ & $100$ & $100$ & $15.1$ & $100$ \\
& DICE & $100$ & $100$ & $92.4$ & $100$ & $100$ & $100$ & $62.5$ & $100$ \\
& GTA & $100$ & $100$ & $89.5$ & $99.8$ & $100$ & $100$ & $90.4$ & $99.8$ \\
\bottomrule
\end{tabular}}
\vspace{-1mm}
	\label{tab:PartD}
\end{table}

\vspace{1mm}
\noindent\textbf{Incorporating Additional Data into the Dataset $D$.} We are also interested in the scenario where both the victim dataset $D$ and additional data are used to train the suspect models. The additional data are sampled from datasets that are independent of $D$. The results are presented in Table \ref{tab:AdditionalData}. 

\vspace{-0mm}
\begin{table}[ht!]\scriptsize
	\centering
 	\caption{Results of the Behavior-based and Score-based Methods with Suspect Models Trained on $D$ Plus Additional Data}
    \vspace{-1mm}
    \resizebox{\columnwidth}{!}{
\begin{tabular} {cccccc|cccc}
\toprule
\multirow{3}{*}{\makecell[c]{\textbf{Tasks}}}\centering & \multirow{3}{*}{\makecell[c]{\textbf{RL}}}\centering & \multicolumn{4}{c|}{\textbf{Use $10\%$ additional data}} & \multicolumn{4}{c}{\textbf{Use $30\%$ additional data}}\\\cline{3-10}
& & \multicolumn{2}{c}{\textbf{Behavior (ours)}} & \multicolumn{2}{c|}{Score} & \multicolumn{2}{c}{\textbf{Behavior (ours)}} & \multicolumn{2}{c}{Score} \\\cline{3-10}
& & TPR & TNR & TPR & TNR & TPR & TNR & TPR & TNR \\
\midrule
\multirow{7}{*}{\makecell[c]{Lunar\\Lander}} & BC & $88.2$ & $93.1$ & $49.1$ & $100$ & $86.3$ & $94.3$ & $16.1$ & $100$ \\%
& BCQ & $84.3$ & $93.1$ & $92.1$ & $72.0$ & $84.3$ & $92.0$ & $48.3$ & $99.6$ \\
& IQL & $84.3$ & $95.4$ & $40.4$ & $100$ & $84.3$ & $96.6$ & $11.1$ & $100$ \\
& TD3 & $78.4$ & $98.9$ & $64.5$ & $98.2$ & $76.5$ & $97.7$ & $58.3$ & $95.8$ \\
& IRBR & $74.5$ & $98.9$ & $53.1$ & $99.9$ & $74.5$ & $100$ & $23.5$ & $99.7$ \\
& DICE & $84.3$ & $93.1$ & $39.3$ & $99.9$ & $84.3$ & $93.1$ & $14.8$ & $99.9$ \\
& GTA & $88.2$ & $83.9$ & $69.1$ & $93.4$ & $88.2$ & $87.4$ & $47.2$ & $92.6$ \\\hline
\multirow{7}{*}{\makecell[c]{Bipedal\\Walker}} & BC & $100$ & $100$ & $53.2$ & $100$ & $100$ & $100$ & $12.5$ & $100$ \\
& BCQ & $100$ & $100$ & $80.5$ & $86.0$ & $100$ & $100$ & $74.3$ & $73.6$ \\
& IQL & $100$ & $100$ & $45.8$ & $100$ & $100$ & $100$ & $5.7$ & $100$ \\
& TD3 & $100$ & $100$ & $16.4$ & $99.4$ & $100$ & $100$ & $4.2$ & $99.0$ \\
& IRBR & $100$ & $100$ & $88.4$ & $69.3$ & $100$ & $100$ & $97.2$ & $42.2$ \\
& DICE & $100$ & $88.9$ & $30.4$ & $100$ & $100$ & $88.9$ & $3.4$ & $100$ \\
& GTA & $100$ & $88.9$ & $35.8$ & $99.1$ & $100$ & $77.8$ & $4.0$ & $100$ \\\hline
\multirow{7}{*}{\makecell[c]{Ant}} & BC & $100$ & $100$ & $91.9$ & $99.3$ & $100$ & $100$ & $85.3$ & $99.7$ \\
& BCQ & $100$ & $100$ & $84.9$ & $98.5$ & $100$ & $100$ & $86.5$ & $92.6$ \\
& IQL & $100$ & $100$ & $92.3$ & $99.9$ & $100$ & $100$ & $77.9$ & $99.4$ \\
& TD3 & $100$ & $100$ & $82.1$ & $82.2$ & $100$ & $100$ & $68.3$ & $79.8$ \\
& IRBR & $100$ & $100$ & $51.7$ & $99.9$ & $100$ & $100$ & $13.7$ & $99.9$ \\
& DICE & $100$ & $100$ & $37.7$ & $100$ & $100$ & $100$ & $23.7$ & $99.9$ \\
& GTA & $100$ & $100$ & $91.9$ & $94.2$ & $100$ & $100$ & $68.5$ & $86.7$ \\\hline
\multirow{7}{*}{\makecell[c]{Half\\Cheetah}} & BC & $100$ & $94.4$ & $81.7$ & $99.9$ & $100$ & $100$ & $67.3$ & $100$ \\
& BCQ & $100$ & $100$ & $65.3$ & $99.9$ & $100$ & $100$ & $68.7$ & $99.6$ \\
& IQL & $91.7$ & $100$ & $35.6$ & $99.9$ & $100$ & $100$ & $32.8$ & $99.0$ \\
& TD3 & $100$ & $100$ & $89.7$ & $62.2$ & $100$ & $94.4$ & $20.7$ & $96.8$ \\
& IRBR & $100$ & $100$ & $13.9$ & $100$ & $100$ & $100$ & $24.8$ & $100$ \\
& DICE & $100$ & $100$ & $54.9$ & $99.9$ & $100$ & $100$ & $17.9$ & $99.9$ \\
& GTA & $100$ & $100$ & $47.1$ & $96.2$ & $100$ & $100$ & $85.1$ & $40.8$ \\
\bottomrule
\end{tabular}}
\vspace{-0mm}
	\label{tab:AdditionalData}
\end{table}

We observe that our behavior-based auditing method continues to perform well when $10\%$ or $30\%$ additional data are mixed with $D$ to train the suspect model across all seven offline RL approaches. This effect is especially pronounced in the Bipedal Walker, Ant, and Half Cheetah tasks, where both TPR and TNR reach nearly $100\%$ in most cases. This is because our behavior-based method captures trajectory-level behavioral patterns arising from $D$.
In contrast, the score-based auditing method fails in this mixed-data setting, exhibiting consistently low TPR across all approaches and tasks. This degradation likely occurs because adding independent data alters the overall reward distribution experienced by the suspect model, causing it to deviate from that of a model trained purely on $D$. Since the score-based method relies solely on reward-based statistics, this distributional shift leads it to incorrectly conclude that the suspect model was not trained using $D$, even when $D$ still constitutes the majority of the training data.


\subsection{Ablation Study}
\noindent\textbf{Effect of Alternative Similarity Computation Approaches.} Our behavior-based auditing method adopts cosine similarity to compute the distance between trajectory embeddings. We now evaluate its performance under alternative similarity measures, including $\ell_2$ distance and Wasserstein distance. The results are presented in Table \ref{tab:Similarity}. We observe that our method achieves the strongest verification performance when using cosine similarity, outperforming both ablation variants across nearly all settings. 
In particular, $\ell_2$ distance achieves performance comparable to cosine similarity in most settings, and is only inferior in a small number of cases. For example, for the IQL algorithm on Bipedal Walker, $\ell_2$ distance achieves only $50\%$ TPR, whereas cosine similarity achieves $100\%$ TPR.
This is because cosine similarity focuses on comparing the direction of embedding vectors rather than their absolute magnitude. Since our trajectory embeddings primarily encode behavioral patterns, their discriminative information is reflected more in angular differences than in vector norms. 

\begin{table}[ht!]\scriptsize
	\centering
 	\caption{Results of Our Auditing Method Using Different Similarity Computation Approaches}
\begin{tabular} {cccc|cc|cc}
\toprule
\multirow{2}{*}{\makecell[c]{\textbf{Tasks}}}\centering & \multirow{2}{*}{\makecell[c]{\textbf{RL}}}\centering & \multicolumn{2}{c|}{\textbf{Cosine}} & \multicolumn{2}{c|}{\textbf{$\ell_2$ distance}} & \multicolumn{2}{c}{\textbf{Wasserstein}}\\\cline{3-8}
& & TPR & TNR & TPR & TNR & TPR & TNR  \\
\midrule
\multirow{7}{*}{\makecell[c]{Lunar\\Lander}} & BC & $100$ & $100$ & $100$ & $100$ & $100$ & $100$ \\%
& BCQ & $100$ & $100$ & $100$ & $100$ & $98.5$ & $100$ \\
& IQL & $100$ & $100$ & $100$ & $100$ & $100$ & $87.1$  \\
& TD3 & $100$ & $100$ & $100$ & $100$ & $100$ & $95.9$  \\
& IRBR & $100$ & $100$ & $100$ & $100$ & $100$ & $99.3$  \\
& DICE & $100$ & $97.9$ & $100$ & $100$ & $100$ & $99.3$  \\
& GTA & $90.9$ & $97.3$ & $100$ & $100$ & $100$ & $94.6$  \\\hline
\multirow{7}{*}{\makecell[c]{Bipedal\\Walker}} & BC & $100$ & $100$ & $100$ & $100$ & $100$ & $100$  \\
& BCQ & $100$ & $100$ & $100$ & $100$ & $100$ & $100$  \\
& IQL & $100$ & $100$ & $50.0$ & $100$ & $50.0$ & $100$  \\
& TD3 & $100$ & $100$ & $100$ & $100$ & $100$ & $100$  \\
& IRBR & $100$ & $100$ & $100$ & $100$ & $100$ & $100$ \\
& DICE & $100$ & $85.7$ & $100$ & $100$ & $100$ & $100$ \\
& GTA & $100$ & $85.7$ & $100$ & $100$ & $100$ & $100$  \\\hline
\multirow{7}{*}{\makecell[c]{Ant}} & BC & $100$ & $100$ & $100$ & $100$ & $93.3$ & $93.3$  \\
& BCQ & $100$ & $100$ & $100$ & $100$ & $100$ & $86.7$  \\
& IQL & $86.7$ & $96.7$ & $80.0$ & $100$ & $80.0$ & $80.0$  \\
& TD3 & $100$ & $100$ & $100$ & $100$ & $100$ & $96.7$  \\
& IRBR & $100$ & $100$ & $100$ & $100$ & $93.3$ & $100$  \\
& DICE & $100$ & $100$ & $100$ & $100$ & $100$ & $100$  \\
& GTA & $100$ & $100$ & $100$ & $100$ & $80.0$ & $73.3$  \\\hline
\multirow{7}{*}{\makecell[c]{Half\\Cheetah}} & BC & $100$ & $100$ & $100$ & $100$ & $100$ & $76.7$  \\
& BCQ & $100$ & $100$ & $100$ & $100$ & $100$ & $63.3$  \\
& IQL & $93.3$ & $100$ & $86.7$ & $100$ & $93.3$ & $83.3$  \\
& TD3 & $100$ & $96.7$ & $100$ & $100$ & $100$ & $70.0$  \\
& IRBR & $100$ & $100$ & $100$ & $96.7$ & $100$ & $50.0$  \\
& DICE & $100$ & $100$ & $100$ & $100$ & $100$ & $83.3$  \\
& GTA & $100$ & $100$ & $73.3$ & $100$ & $100$ & $86.7$  \\
\bottomrule
\end{tabular}
\vspace{-0mm}
	\label{tab:Similarity}
\end{table}

\noindent\textbf{Effect of Alternative Encoders.} Our auditing method uses a transformer-based encoder to extract embeddings from trajectories. We now evaluate the performance of replacing this encoder with an RNN (recurrent neural network). The results, shown in Table \ref{tab:Encoder}, indicate that the most significant differences arise in the Ant and Half Cheetah tasks, where the RNN-based encoder yields substantially lower TPR or TNR compared to the transformer-based encoder. This performance gap highlights the necessity of using a transformer architecture, as transformers are better suited for capturing long-range temporal dependencies and complex behavioral patterns that are critical for effective trajectory-level auditing.

\begin{table}[ht!]\scriptsize
\vspace{-2mm}
	\centering
    \setlength{\tabcolsep}{2pt}
 	\caption{Results of Our Auditing Method Using Different Kinds of Encoders}
\begin{tabular} {cccc|cc|cccc|cc}
\toprule
\multirow{2}{*}{\makecell[c]{\textbf{Tasks}}}\centering & \multirow{2}{*}{\makecell[c]{\textbf{RL}}}\centering & \multicolumn{2}{c|}{\textbf{Transformer}} & \multicolumn{2}{c|}{\textbf{RNN}} & \multirow{2}{*}{\makecell[c]{\textbf{Tasks}}}\centering & \multirow{2}{*}{\makecell[c]{\textbf{RL}}}\centering & \multicolumn{2}{c|}{\textbf{Transformer}} & \multicolumn{2}{c}{\textbf{RNN}}\\\cline{3-6}\cline{9-12}
& & TPR & TNR & TPR & TNR & & & TPR & TNR & TPR & TNR  \\
\midrule
\multirow{7}{*}{\makecell[c]{Lunar\\Lander}} & BC & $100$ & $100$ & $100$ & $100$ & \multirow{7}{*}{\makecell[c]{Bipedal\\Walker}} & BC & $100$ & $100$ & $100$ & $100$ \\%
& BCQ & $100$ & $100$ & $100$ & $100$ & & BCQ & $100$ & $100$ & $100$ & $100$ \\
& IQL & $100$ & $100$ & $100$ & $100$ & & IQL & $100$ & $100$ & $50.0$ & $100$  \\
& TD3 & $100$ & $100$ & $100$ & $100$ & & TD3 & $100$ & $100$ & $100$ & $100$ \\
& IRBR & $100$ & $100$ & $100$ & $98.6$ & & IRBR & $100$ & $100$ & $100$ & $100$ \\
& DICE & $100$ & $97.9$ & $100$ & $100$ & & DICE & $100$ & $85.7$ & $100$ & $100$ \\
& GTA & $90.9$ & $97.3$ & $100$ & $100$ & & GTA & $100$ & $85.7$ & $100$ & $100$ \\\hline
\multirow{7}{*}{\makecell[c]{Ant}} & BC & $100$ & $100$ & $100$ & $53.3$ & \multirow{7}{*}{\makecell[c]{Half\\Cheetah}} & BC & $100$ & $100$ & $86.7$ & $43.3$ \\
& BCQ & $100$ & $100$ & $100$ & $56.7$ & & BCQ & $100$ & $100$ & $53.3$ & $100$ \\
& IQL & $86.7$ & $96.7$ & $100$ & $63.3$ & & IQL & $93.3$ & $100$ & $86.7$ & $56.7$ \\
& TD3 & $100$ & $100$ & $100$ & $53.3$ & & TD3 & $100$ & $96.7$ & $66.7$ & $100$ \\
& IRBR & $100$ & $100$ & $100$ & $67.7$ & & IRBR & $100$ & $100$ & $93.3$ & $60.0$ \\
& DICE & $100$ & $100$ & $100$ & $80.0$ & & DICE & $100$ & $100$ & $33.3$ & $90.0$ \\
& GTA & $100$ & $100$ & $100$ & $80.0$ & & GTA & $100$ & $100$ & $26.7$ & $96.7$ \\
\bottomrule
\end{tabular}
\vspace{-0mm}
	\label{tab:Encoder}
\end{table}

\noindent\textbf{Effect of Alternative Auditing Decision Rules.} In our auditing method, we use a QDA-based classifier to make the auditing decision. We are interested in whether using a threshold-based decision rule will affect the auditing performance. 

The determination of the threshold value is closely related to the training procedure of the QDA-based classifier. During the classifier training phase (Appendix \ref{appe:QDA}), we obtain a set of member-like similarity scores and a set of non-member-like similarity scores. Let the average member-like and non-member-like similarities be $\overline{S}_p$ and $\overline{S}_n$, respectively. We then set the threshold as the midpoint of these two averages, namely $\delta=(\overline{S}_p+\overline{S}_n)/2$. Importantly, this threshold is determined solely from datasets collected within the auditor’s own tasks, i.e., learning environments. Since the auditor has full access to these environments, they can freely train agents and collect datasets for calibration. Therefore, the threshold-selection procedure is consistent with our threat model, as it relies only on information legitimately available to the auditor.

During auditing, given the victim dataset $D$ and a suspect model $F$, we take trajectories from $D$ and feed their state sequences into $F$. Using the resulting output action sequences, we compute the similarity between the embeddings of these output action sequences and the embeddings of the original action sequences in the sampled trajectories from $D$. This yields a set of similarity scores. We then average these similarities, denoted by $avg_F$, and compare $avg_F$ with $\delta$. If $avg_F\geq\delta$, then $F$ is considered to have been trained on $D$; otherwise, it is considered not to have been trained on $D$.

The experimental results are presented in Table \ref{tab:Threshold}. Comparing these results with those in Tables \ref{tab:OverallWithAttack} (with the proposed attack) and \ref{tab:OverallWithoutAttack} (without the attack), we observe that the threshold-based decision rule generally achieves TPR comparable to that of the QDA-based classifier. However, it yields lower TNR, particularly in the Bipedal Walker task. This is because the threshold-based rule relies on a single scalar similarity score and makes decisions using a fixed boundary, which limits its ability to capture the full distributional differences between member-like and non-member-like trajectory embeddings. In contrast, the QDA-based classifier models class-specific covariance structures and therefore provides a more flexible decision boundary, allowing it to better distinguish non-member trajectories that may still exhibit partial behavioral similarity to the victim dataset.

\begin{table*}[ht!]
\centering

\begin{minipage}{0.35\textwidth}
\centering
    \setlength{\tabcolsep}{0.9pt}
 	\caption{Results of Our Auditing Method with the New Dataset $D_6$ as the Victim Dataset}
    \resizebox{\linewidth}{!}{
\begin{tabular} {cccc|cccc}
\toprule
\textbf{Task} & \textbf{RL} & TPR & TNR & \textbf{Task} & \textbf{RL} & TPR & TNR \\
\midrule
\multirow{7}{*}{\makecell[c]{Lunar\\Lander}} & BC & $100$ & $100$ & \multirow{7}{*}{\makecell[c]{Bipedal\\Walker}} & BC & $100$ & $100$  \\%
& BCQ & $100$ & $100$ & & BCQ & $100$ & $100$ \\
& IQL & $100$ & $100$ & & IQL & $100$ & $100$ \\
& TD3 & $100$ & $100$ & & TD3 & $100$ & $100$  \\
& IRBR & $100$ & $100$ & & IRBR & $100$ & $100$  \\
& DICE & $100$ & $96.9$ & & DICE & $100$ & $100$ \\
& GTA & $86.7$ & $95.0$ & & GTA & $100$ & $100$ \\\hline
\multirow{7}{*}{\makecell[c]{Ant}} & BC & $100$ & $100$ & \multirow{7}{*}{\makecell[c]{Half\\Cheetah}} & BC & $100$ & $100$  \\%
& BCQ & $100$ & $100$ & & BCQ & $100$ & $100$ \\
& IQL & $100$ & $100$ & & IQL & $100$ & $100$  \\
& TD3 & $100$ & $100$ & & TD3 & $100$ & $100$ \\
& IRBR & $100$ & $100$ & & IRBR & $100$ & $100$ \\
& DICE & $100$ & $100$ & & DICE & $100$ & $100$ \\
& GTA & $100$ & $100$ & & GTA & $100$ & $100$ \\
\bottomrule
\end{tabular}}
\vspace{-2mm}
	\label{tab:NewDataset}
\end{minipage}
\hfill
\begin{minipage}{0.63\textwidth}
\centering
    \setlength{\tabcolsep}{0.9pt}
 	\caption{Results of Our Auditing Method under the New Attack Modifying Both Actions and States}
\resizebox{\linewidth}{!}{
\begin{tabular} {ccccccc|ccccccc}
\toprule
\textbf{Task} & \textbf{RL} & TPR & TNR & Rew. & \makecell{Rew.\\w/o atk} & \makecell{Rew.\\diff.} & \textbf{Task} & \textbf{RL} & TPR & TNR & Rew. & \makecell{Rew.\\w/o atk} & \makecell{Rew.\\diff.} \\
\midrule
\multirow{7}{*}{\makecell[c]{Lunar\\Lander}} & BC & $100$ & $100$ & $215.2$ & $297.0$ & $27.5\%$ & \multirow{7}{*}{\makecell[c]{Bipedal\\Walker}} & BC & $100$ & $93.8$ & $47.8$ & $170.6$ & $71.9\%$ \\%
& BCQ & $98.5$ & $100$ & $99.2$ & $272.6$ & $63.6\%$ & & BCQ & $100$ & $95.8$ & $224.7$ & $244.5$ & $8.1\%$ \\
& IQL & $100$ & $100$ & $-326.5$ & $275.0$ & $218.7\%$ & & IQL & $100$ & $87.5$ & $-13.7$ & $214.8$ & $106.4\%$ \\
& TD3 & $24.2$ & $100$ & $105.2$ & $267.5$ & $60.7\%$ & & TD3 & $100$ & $93.8$ & $-114.0$ & $-81.3$ & $40.2\%$ \\
& IRBR & $100$ & $100$ & $-156.3$ & $289.9$ & $153.9\%$ & & IRBR & $100$ & $81.2$ & $-64.9$ & $147.9$ & $143.9\%$ \\
& DICE & $40.9$ & $100$ & $-194.9$ & $265.0$ & $173.5\%$ & & DICE & $100$ & $85.4$ & $-94.1$ & $253.2$ & $137.2\%$ \\
& GTA & $60.6$ & $98.6$ & $-111.8$ & $286.9$ & $138.9\%$ & & GTA & $100$ & $93.8$ & $-112.6$ & $209.1$ & $153.8\%$ \\\hline
\multirow{7}{*}{\makecell[c]{Ant}} & BC & $100$ & $100$ & $2784.8$ & $3930.7$ & $29.2\%$ & \multirow{7}{*}{\makecell[c]{Half\\Cheetah}} & BC & $100$ & $100$ & $718.1$ & $2097.5$ & $65.7\%$ \\%
& BCQ & $100$ & $100$ & $988.2$ & $1896.4$ & $47.9\%$ & & BCQ & $100$ & $100$ & $1048.2$ & $2072.9$ & $49.4\%$ \\
& IQL & $100$ & $100$ & $181.1$ & $3432.8$ & $94.7\%$ & & IQL & $100$ & $100$ & $770.5$ & $1655.4$ & $53.5\%$ \\
& TD3 & $86.7$ & $100$ & $9.9$ & $-7.6$ & $176.7\%$ & & TD3 & $100$ & $100$ & $1967.7$ & $2034.9$ & $3.3\%$ \\
& IRBR & $100$ & $100$ & $1489.6$ & $1597.2$ & $7.2\%$ & & IRBR & $93.3$ & $100$ & $826.4$ & $1004.5$ & $17.7\%$ \\
& DICE & $86.7$ & $100$ & $413.2$ & $3467.0$ & $88.1\%$ & & DICE & $26.7$ & $100$ & $289.7$ & $2255.6$ & $87.2\%$ \\
& GTA & $93.3$ & $100$ & $-490.4$ & $-435.4$ & $11.2\%$ & & GTA & $86.7$ & $100$ & $535.0$ & $1012.6$ & $47.2\%$ \\
\bottomrule
\end{tabular}}
\vspace{-1mm}
	\label{tab:robustness}
\end{minipage}
\end{table*}

\begin{table}[ht!]\scriptsize 
\vspace{-0mm}
	\centering
 	\caption{Results of Our Auditing Method Using a Threshold-based Decision Rule}
    \setlength{\tabcolsep}{2.5pt}
\begin{tabular} {ccccccccc}
\toprule
\multirow{2}{*}{\textbf{Tasks}} & \multirow{2}{*}{\textbf{RL}} & \multicolumn{3}{c}{\textbf{Without Attack}} & \multicolumn{3}{c}{\textbf{With Attack}} & \multirow{2}{*}{\makecell[c]{\textbf{Threshold}}} \\
\cmidrule(lr){3-5}\cmidrule(lr){6-8}
& & TPR & TNR & AUC & TPR & TNR & AUC & \\
\midrule
\multirow{7}{*}{\makecell[c]{Lunar\\Lander}} & BC & $100$ & $100$ & $0.99$ & $100$ & $100$ & $0.99$ & $0.569$ \\%
& BCQ & $100$ & $100$ & $0.99$ & $100$ & $100$ & $0.99$ & $0.568$ \\
& IQL & $100$ & $100$ & $0.99$ & $100$ & $100$ & $0.99$ & $0.571$ \\
& TD3 & $100$ & $100$ & $0.99$ & $100$ & $100$ & $0.98$ & $0.550$ \\
& IRBR & $100$ & $100$ & $0.99$ & $100$ & $100$ & $0.99$ & $0.572$ \\
& DICE & $100$ & $100$ & $0.99$ & $100$ & $100$ & $0.98$ & $0.548$ \\
& GTA & $100$ & $100$ & $0.98$ & $100$ & $100$ & $0.97$ & $0.546$ \\\hline
\multirow{7}{*}{\makecell[c]{Bipedal\\Walker}} & BC & $100$ & $78.9$ & $0.99$ & $100$ & $88.2$ & $0.99$ & $0.701$ \\
& BCQ & $100$ & $88.2$ & $0.99$ & $100$ & $94.4$ & $0.99$ & $0.701$ \\
& IQL & $100$ & $85.7$ & $0.95$ & $100$ & $94.1$ & $0.99$ & $0.700$ \\
& TD3 & $100$ & $90.9$ & $0.99$ & $100$ & $83.3$ & $0.99$ & $0.711$ \\
& IRBR & $100$ & $94.1$ & $0.99$ & $100$ & $94.1$ & $0.99$ & $0.683$ \\
& DICE & $100$ & $88.9$ & $0.99$ & $100$ & $89.5$ & $0.99$ & $0.686$ \\
& GTA & $100$ & $83.3$ & $0.99$ & $100$ & $86.6$ & $0.98$ & $0.695$ \\\hline
\multirow{7}{*}{\makecell[c]{Ant}} & BC & $100$ & $100$ & $0.99$ & $100$ & $100$ & $0.99$ & $0.484$ \\
& BCQ & $100$ & $100$ & $0.98$ & $100$ & $100$ & $0.98$ & $0.480$ \\
& IQL & $66.6$ & $86.6$ & $0.88$ & $73.3$ & $90.0$ & $0.95$ & $0.474$ \\
& TD3 & $100$ & $100$ & $0.99$ & $100$ & $100$ & $0.98$ & $0.431$ \\
& IRBR & $100$ & $100$ & $0.99$ & $100$ & $100$ & $0.99$ & $0.519$ \\
& DICE & $100$ & $100$ & $0.99$ & $100$ & $96.7$ & $0.98$ & $0.532$ \\
& GTA & $100$ & $93.3$ & $0.96$ & $100$ & $100$ & $0.95$ & $0.363$ \\\hline
\multirow{7}{*}{\makecell[c]{Half\\Cheetah}} & BC & $100$ & $100$ & $0.99$ & $100$ & $100$ & $0.98$ & $0.345$ \\
& BCQ & $100$ & $100$ & $0.99$ & $100$ & $100$ & $0.98$ & $0.344$ \\
& IQL & $87.8$ & $100$ & $0.94$ & $100$ & $100$ & $0.96$ & $0.317$ \\
& TD3 & $100$ & $100$ & $0.97$ & $100$ & $84.4$ & $0.95$ & $0.385$ \\
& IRBR & $100$ & $100$ & $0.98$ & $100$ & $100$ & $0.98$ & $0.336$ \\
& DICE & $100$ & $100$ & $0.99$ & $100$ & $100$ & $0.94$ & $0.462$ \\
& GTA & $100$ & $100$ & $0.97$ & $100$ & $92.4$ & $0.89$ & $0.309$ \\
\bottomrule
\end{tabular}
\vspace{-1mm}
	\label{tab:Threshold}
\end{table}

\vspace{1mm}
\noindent\textbf{Evaluation on a Fresh Dataset.}
The preceding results were obtained using the five collected datasets $D_1, ..., D_5$. 
To further evaluate the generalizability of our auditing method, we construct an additional dataset $D_6$ for each task and treat it as the victim dataset, thereby ensuring that the QDA-based classifier has never seen $D_6$, or the models trained on $D_6$, during its training phase. The results are shown in Table \ref{tab:NewDataset}. We observe that they are highly consistent with those obtained when using $D_1, ..., D_5$ as the victim datasets, which demonstrates the strong generalizability of our auditing method. This is because the method does not rely on memorizing any specific victim dataset. Instead, it learns a general decision rule from trajectory-level behavioral similarity patterns. As long as the extractor can capture the underlying behavioral structure of trajectories, the resulting similarity features remain informative for distinguishing member-like and non-member-like cases, even for a previously unseen victim dataset.

\vspace{-1mm}
\subsection{Robustness Study}

We study a potential attack against our auditing method. As our method relies on the behavioral distribution of the victim dataset, a natural attack strategy is to perturb this distribution. One straightforward approach is to modify both the states and actions in selected transition tuples. Specifically, following the design of our proposed attack, we select the top $3\%$ of tuples associated with the highest rewards. However, instead of modifying only the actions, we also modify the corresponding states.
For each selected state-action tuple, we replace both the state and action with their adversarially chosen opposite counterparts. These counterparts are searched within the valid state and action spaces such that they maximally alter the local decision behavior relative to the original state-action pair. The results are reported in Table \ref{tab:robustness}.

The results show that perturbing both states and actions negatively affects our auditing method in some settings, particularly in terms of TNR on the Bipedal Walker task. This is because jointly modifying states and actions can alter the behavioral distribution of data tuples to a certain extent. However, this stronger attack also severely degrades dataset utility, as reflected by the reward comparison before and after the attack. Specifically, agents trained on the victim dataset modified by this attack obtain substantially lower rewards than those trained on the original dataset. Moreover, the reward gap is much larger than that caused by modifying actions alone, as shown in Table \ref{tab:OverallWithAttackReward}. These results indicate that although the state-and-action modification attack can partially evade our auditing method in some cases, it does so at the cost of significantly damaging the utility of the victim dataset. Thus, this attack is of limited practical value to the adversary.

We also conducted a hyperparameter study of our auditing method by varying the number and length of trajectories used for auditing. The results are provided in Appendix \ref{appe:hyperparameter study}.

\vspace{-1mm}
\section{Conclusion}\label{sec:conclusion}
In this paper, we conducted the first systematic study of adversarial robustness in offline RL dataset auditing. We identified a fundamental vulnerability in existing reward score–based auditing frameworks and proposed a strategic action-flipping attack that exploits this weakness. To counter this vulnerability, we introduced a behavior-based auditing method that verifies dataset usage through trajectory-level behavioral representations rather than reward statistics. Extensive experiments across four standard offline RL tasks and seven representative training algorithms 
demonstrate the effectiveness and robustness of our auditing approach. Future research includes integrating privacy preserving mechanisms into auditing process and extending to multi-agent settings.

\bibliography{references}

@Article{Gomrokchi23,
  author    = {M Gomrokchi and S Amin and H Aboutalebi and A Wong and D Precup},
  title     = {{Membership Inference Attacks Against Temporally Correlated Data in Deep Reinforcement Learning}},
  journal = {IEEE Access},
  year      = {2023},
  volume = {11},
  pages = {42796-42808},
}

@InProceedings{Pan19,
  author    = {X. Pan and W. Wang and X. Zhang and B. Li and J. Yi and D. Song},
  title     = {{How You Act Tells a Lot: Privacy-Leaking Attack on Deep Reinforcement Learning}},
  booktitle = {Proc. of AAMAS},
  year      = {2019},
}

@Article{Tang23,
  author    = {R Tang and Q Feng and N Liu and F Yang and X Hu},
  title     = {{Did You Train on My Dataset? Towards Public Dataset Protection with CleanLabel Backdoor Watermarking}},
  journal = {ACM SIGKDD Explorations Newsletter},
  year      = {2023},
  volume = {25},
 number = {1},
  pages = {43-53},
}

@InProceedings{Jang24ECCV,
  author    = {J Jang and B Han and J Kim and C-H Youn},
  title     = {{Rethinking Data Bias: Dataset Copyright Protection via Embedding Class-Wise Hidden Bias}},
  booktitle = {Proc. of ECCV},
  year      = {2024},
}

@InProceedings{Chen23USENIX,
  author    = {M Chen and Z Zhang and T Wang and M Backes and Y Zhang},
  title     = {{FACE-AUDITOR: Data Auditing in Facial Recognition Systems}},
  booktitle = {Proc. of USENIX Security},
  year      = {2023},
}

@InProceedings{Dong23NDSS,
  author    = {T Dong and S Li and G Chen and M Xue and H Zhu and Z Liu},
  title     = {{RAI$^2$: Responsible Identity Audit Governing the Artificial Intelligence}},
  booktitle = {Proc. of NDSS},
  year      = {2023},
}

@InProceedings{Zhang25WWW,
  author    = {J Zhang and H Li and D Wu and X Sun and Q Lu and G Long},
  title     = {{Beyond Dataset Watermarking: Model-Level Copyright Protection for Code Summarization Models}},
  booktitle = {Proc. of WWW},
  year      = {2025},
  pages = {147-157},
}

@InProceedings{Dziedzic22NeurIPS,
  author    = {A Dziedzic and H Duan and M A Kaleem and N Dhawan and J Guan and Y Cattan and F Boenisch and N Papernot},
  title     = {{Dataset Inference for Self-Supervised Models}},
  booktitle = {NeurIPS},
  year      = {2022},
}

@InProceedings{Mao24NeurIPS,
  author    = {L Mao and H Xu and X Zhan and W Zhang and A Zhang},
  title     = {{Diffusion-DICE: In-Sample Diffusion Guidance for Offline Reinforcement Learning}},
  booktitle = {Proc. of NeurIPS},
  year      = {2024},
}

@InProceedings{Du24NDSS,
  author    = {L Du and M Chen and M Sun and S Ji and P Cheng and J Chen and Z Zhang},
  title     = {{ORL-AUDITOR: Dataset Auditing in Offline Deep Reinforcement Learning}},
  booktitle = {Proc. of NDSS Symposium},
  year      = {2024},
}

@InProceedings{Huang24CCS,
  author    = {Z Huang and N Z Gong and M K. Reiter},
  title     = {{A General Framework for Data-Use Auditing of ML Models}},
  booktitle = {Proc. of CCS},
  year      = {2024},
  pages = {1300-1314},
}

@InProceedings{Lee24NeurIPS,
  author    = {J Lee and S Yun and T Yun and J Park},
  title     = {{GTA: Generative Trajectory Augmentation with Guidance for Offline Reinforcement Learning}},
  booktitle = {Proc. of NeurIPS},
  year      = {2024},
}

@InProceedings{Fujimoto21NIPS,
  author    = {S Fujimoto and S Gu},
  title     = {{A Minimalist Approach to Offline Reinforcement Learning}},
  booktitle = {Proc. of NeurIPS},
  year      = {2021},
}

@InProceedings{Fujimoto18ICML,
  author    = {S Fujimoto and H van Hoof and D Meger},
  title     = {{Addressing Function Approximation Error in Actor-Critic Methods}},
  booktitle = {Proc. of ICML},
  year      = {2018},
  pages = {1587-1596},
}

@InProceedings{Ma24NIPS,
  author    = {Y Ma and J Hao and X Hu and Y Zheng and C Xiao},
  title     = {{Iteratively Refined Behavior Regularization for Offline Reinforcement Learning}},
  booktitle = {Proc. of NeurIPS},
  year      = {2024},
}

@misc{Peng19Arxiv,
  author    = {X B Peng and A Kumar and G Zhang and S Levine},
  title     = {{Advantage-Weighted Regression: Simple and Scalable Off-Policy Reinforcement Learning}},
  year      = 2019,
  url       = {https://arxiv.org/abs/1910.00177},
}

@misc{Nair20Arxiv,
  author    = {A Nair and A Gupta and M Dalal and S Levine},
  title     = {{AWAC: Accelerating Online Reinforcement Learning with Offline Datasets}},
  year      = 2020,
  url       = {https://arxiv.org/abs/2006.09359},
}

@misc{OpenAIGym,
  author    = {G Brockman and V Cheung and L Pettersson and J Schneider and J Schulman and J Tang and W Zaremba},
  title     = {{OpenAI Gym}},
  year      = 2016,
  url       = {https://arxiv.org/abs/1606.01540},
}

@misc{NURO,
  author    = {A J. Hawkins},
  title     = {{Nuro is branching out into robotaxis and personally owned autonomous vehicles}},
  year      = 2024,
}

@InProceedings{Chen21AsiaCCS,
  author    = {K Chen and S Guo and T Zhang and X Xie and Y Liu},
  title     = {{Stealing Deep Reinforcement Learning Models for Fun and Profit}},
  booktitle = {Proc. of Asia CCS},
  year      = {2021},
  pages = {307-319},
}

@Article{Ilahi22,
  author    = {I Ilahi and M Usama and J Qadir and M U Janjua and A Al-Fuqaha and D T Hoang and D Niyato},
  title     = {{Challenges and Countermeasures for Adversarial Attacks on Deep Reinforcement Learning}},
  journal = {IEEE Transactions on Artificial Intelligence},
  year      = {2022},
  pages = {90-109},
  volume = {3},
  number = {2},
}

@misc{Fu20,
  author    = {J Fu and A Kumar and O Nachum and G Tucker and S Levine},
  title     = {{D4RL: Datasets for Deep Data-Driven Reinforcement Learning}},
  year      = 2020,
  url       = {https://arxiv.org/abs/2004.07219},
}

@misc{Oord19,
  author    = {A van den Oord and Y Li and O Vinyals},
  title     = {{Representation Learning with Contrastive Predictive Coding}},
  year      = 2019,
  url       = {https://arxiv.org/abs/1807.03748},
}

@InProceedings{Lin17StarData,
  author    = {Z Lin and J Gehring and V Khalidov and G Synnaeve},
  title     = {{STARDATA: A StarCraft AI Research Dataset}},
  booktitle = {Proc. of AIIDE17},
  year      = {2017},
}

@InProceedings{Guo25USENIX,
  author    = {H Guo and J Guo and B Chen and Y Wang and X Chen and H Huang and Q Yan and L Xiao},
  title     = {{Audio Watermark: Dynamic and Harmless Watermark for Black-box Voice Dataset Copyright Protection}},
  booktitle = {Proc. of the 34th USENIX Security Symposium},
  year      = {2025},

}

@InProceedings{Chen25NDSS,
  author    = {Z Chen and K Pattabiraman},
  title     = {{A Method to Facilitate Membership Inference Attacks in Deep Learning Models}},
  booktitle = {Proc. of NDSS Symposium},
  year      = {2025},
}

@misc{Beattie16,
  author    = {C Beattie and et al.},
  title     = {{DeepMind Lab}},
  year      = {2016},
  url       = {https://arxiv.org/abs/1612.03801},
}

@InProceedings{Kumar22ICLR,
  author    = {A Kumar and J Hong and A Singh and S Levine},
  title     = {{When Should We Prefer Offline Reinforcement Learning Over Behavioral Cloning?}},
  booktitle = {Proc. of ICLR},
  year      = {2022},
}

@InProceedings{Fujimoto19ICML,
  author    = {S Fujimoto and D Meger and D Precup},
  title     = {{Off-Policy Deep Reinforcement Learning without Exploration}},
  booktitle = {Proc. of ICML},
  year      = {2019},
}

@InProceedings{Kostrikov22ICLR,
  author    = {I Kostrikov and A Nair and S Levine},
  title     = {{Offline Reinforcement Learning with Implicit Q-Learning}},
  booktitle = {Proc. of ICML},
  year      = {2022},
}

@InProceedings{Silver14ICML,
  author    = {D Silver and G Lever and N Heess and T Degris and D Wierstra and M A Riedmiller},
  title     = {{Deterministic Policy Gradient Algorithms}},
  booktitle = {Proc. of ICML},
  year      = {2014},
}

@misc{CNNBusiness,
  author    = {S Pham},
  title     = {Tesla is Accusing a Former Employee of Stealing Self-driving Tech and Giving it to a Chinese Rival},
  url = {https://edition.cnn.com/2019/03/22/tech/tesla-xiaopeng-motors-lawsuit},
  year      = {2019},
}

@InProceedings{Du25SP,
  author    = {L Du and X Zhou and M Chen and C Zhang and Z Su and P Cheng and J Chen and Z Zhang},
  title     = {{SoK: Dataset Copyright Auditing in Machine Learning Systems}},
  booktitle = {Proc. of IEEE Symposium on Security and Privacy},
  year      = {2025},
}

@InProceedings{Anil19ICML,
  author    = {C Anil and J Lucas and R Grosse},
  title     = {{Sorting Out Lipschitz Function Approximation}},
  booktitle = {Proc. of ICML},
  year      = {2019},
}

@Article{Jamshidi25,
  author    = {S Jamshidi and A Nikanjam and K W Nafi and F Khomh and R Rasta},
  title     = {{Application of deep reinforcement learning for intrusion detection in Internet of Things: A systematic review}},
  journal = {Internet of Things},
  year      = {2025},
  pages = {101531:1-28},
  volume = {31},
}

@Article{Chen25TITS,
  author    = {D Chen and H Li and Z Jin and H Tu and M Zhu},
  title     = {{Risk-anticipatory autonomous driving strategies considering vehicles' weights, based on hierarchical deep reinforcement learning}},
  journal = {IEEE Transactions on Intelligent Transportation Systems},
  year      = {2025},
  pages = {19605 - 19618},
  volume = {25},
  number = {12},
}

@article{Prudencio23,
  title={A Survey on Offline Reinforcement Learning: Taxonomy, Review, and Open Problems},
  author={R F Prudencio and M R.O.A. Maximo and E L Colombini},
  journal={IEEE Transactions on Neural Networks and Learning Systems},
  year={2023},
  volume={35},
  pages={10237-10257},
}

@InProceedings{Tang25AAAI,
  author    = {C Tang and B Abbatematteo and J Hu and R Chandra and R Martín-Martín and P Stone},
  title     = {{Deep Reinforcement Learning for Robotics: A Survey of Real-World Successes}},
  booktitle = {Proc. of AAAI/EAAI/EAAI},
  year      = {2025},
  pages = {28694 - 28698},
}

@InProceedings{Gulcehre20NeurIPS,
  author    = {C Gulcehre and et al.},
  title     = {{RL Unplugged: A Suite of Benchmarks for Offline Reinforcement Learning}},
  booktitle = {Proc. of NeurIPS},
  year      = {2020},
}
\bibliographystyle{IEEEtran}

\section*{Appendix}
\setcounter{section}{0}
\renewcommand{\appendixname}{Appendix~\Alph{section}}

\section{Training of the QDA-based Binary Classifier}\label{appe:QDA}
\noindent\textbf{Preparation Phase.} For each task, i.e., each online environment, we first construct five offline RL datasets, denoted by $D_1,…,D_5$, by independently training five agents in the environment and collecting one dataset from each agent. The choice of five datasets follows the setting in reference \cite{Du24NDSS}. Based on these datasets, we then train two independent offline RL models on each dataset, denoted by $F_1,…,F_5$ and $F'_1,…,F'_5$, respectively. These models serve as shadow models for learning the QDA-based decision rule.

\vspace{1mm}
\noindent\textbf{Training Phase.} To construct the training data for the classifier, we sample a set of $50$ trajectories from each dataset $D_1,…,D_5$. The value $50$ was selected empirically based on validation performance. For a sampled trajectory $\tau=\{(s_1,a_1),...,(s_n,a_n)\}$, we feed the state sequence $(s_1,...,s_n)$ into a model $F_i$ and obtain the corresponding output action sequence, denoted by $\hat{\mathbf{a}}^{(i)}= (\hat{a}_1^{(i)},...,\hat{a}_n^{(i)})$. We also feed the same state sequence into another model $F'_j$ and obtain $\hat{\mathbf{a}}^{(j)'}= (\hat{a}_1^{(j)'},...,\hat{a}_n^{(j)'})$. Each output action sequence is then fed into the extractor $E$, trained in Setup 2 of our auditing approach, to obtain its trajectory-level embedding. The similarity between the two model outputs is computed using cosine similarity, i.e., $\mathrm{cos\_sim}(E(\hat{\mathbf{a}}^{(i)}),E(\hat{\mathbf{a}}^{(j)'})$.

We repeat this process across all pairs $(F_i,F'_j)$, where $i,j$ belong to $\{1,...,5\}$. These similarity scores are then used to construct the training set of the QDA-based classifier. Specifically:
\begin{itemize}[leftmargin=*]
    \item if $i=j$, then $F_i$ and $F'_j$ are trained on the same dataset, and the resulting similarity sample is labeled as a member-like sample;
    \item if $i\neq j$, $F_i$ and $F'_j$ are trained on different datasets, and the resulting similarity sample is labeled as a non-member-like sample.
\end{itemize}

The QDA-based classifier is trained on these labeled similarity features. Specifically, it fits two class-conditional Gaussian distributions, one for the member-like similarities and the other for the non-member-like similarities, by estimating their respective means and covariance matrices. During inference, for a given similarity feature, the classifier evaluates how likely it is to belong to each class and outputs the class with the higher posterior probability.

\vspace{1mm}
\noindent\textbf{Testing (Auditing) Phase.} Without loss of generality, assume that $D_1$ is the victim dataset. Given a suspect model $F$, our goal is to audit whether $F$ was trained using $D_1$ or a perturbed version of $D_1$. To do so, we first sample a set of $m$ trajectories from $D_1$, and feed the corresponding state sequences into $F$. This yields $m$ output action sequences from the suspect model. We then compute the similarity between the embeddings of these output action sequences and the embeddings of the original action sequences in the sampled trajectories from $D_1$. These similarity features are finally fed into the trained QDA classifier to obtain the final auditing decision.

\vspace{1mm}
\noindent\textbf{Computation of TPR and TNR.} To evaluate TPR and TNR, we apply the proposed attack to perturb $D_1,...,D_5$, obtaining $D'_1,...,D'_5$. We then train three suspect models on each perturbed dataset. The reason for training three models rather than one is to increase the number of testing samples and thereby improve the statistical reliability of the evaluation. Note that, when we evaluate the auditing methods without considering attacks, the datasets $D_1,...,D_5$ are not perturbed, and we instead directly use the original datasets.

When $D_i$ is treated as the victim dataset:
\begin{itemize}[leftmargin=*]
    \item suspect models trained on $D'_i$ are treated as members, and correctly identifying them as “trained using $D_i$” (or its perturbed version) contributes to the TPR;
    \item suspect models trained on the remaining perturbed datasets are treated as non-members, and correctly identifying them as “not trained using $D_i$” contributes to the TNR.
\end{itemize}

\section{Adopted Offline RL Algorithms}\label{appe:setup}

\noindent\textbf{Behavior Clone (BC) \cite{Kumar22ICLR}.} This class of methods directly treats the states and actions in $D$ as input-label pairs $(s, a)$. The policy is optimized by minimizing the objective: 
\begin{equation}\nonumber
    \theta^*=\arg\min_{\theta}\mathbb{E}_{(s,a)\sim D}[\mathcal{L}(\pi_{\theta}(s),a)]. 
\end{equation}
Variants of BC \cite{Peng19Arxiv,Nair20Arxiv} incorporate advantage estimates to guide policy learning.

\vspace{1mm}
\noindent\textbf{Batch-Constrained Q-learning (BCQ) \cite{Fujimoto19ICML}.} BCQ is an off-policy offline RL algorithm designed to constrain policy actions to remain close to those observed in the training data. 
For a given state, it generates a set of candidate actions that are similar to those in the dataset and selects the one with the highest estimated value using a learned Q-network. To discourage the selection of rare states, BCQ modifies the target in clipped double Q-learning \cite{Fujimoto18ICML} to incorporate a penalty. The objective function of BCQ is defined as: 
\begin{equation}\nonumber
    \pi(s)=\arg\max_{a_i+\xi_{\phi}(s,a_i,\Phi)}Q_{\theta}(s,a_i+\xi_{\phi}(s,a_i,\Phi)),
\end{equation}
where ${a_i \sim G_{\omega}(s)}_{i=1}^n$ is a set of candidate actions generated by a conditional variational autoencoder (VAE) $G_{\omega}(s)$, and $\xi_{\phi}(s, a_i, \Phi)$ is a perturbation model that outputs small adjustments to $a_i$ within a range of $[-\Phi, \Phi]$.
The perturbation model is optimized using the deterministic policy gradient algorithm \cite{Silver14ICML} as follows:
\begin{equation}\nonumber
    \phi\leftarrow\arg\max_{\phi}\sum_{(s,a)\in\mathcal{B}}Q_{\theta}(s,a+\xi_{\phi}(s,a,\Phi),
\end{equation}
where $\mathcal{B}$ is a mini-batch of state-action pairs sampled from the dataset.
To penalize rare states, BCQ modifies the Q-learning target using a convex combination of the minimum and maximum values from two target Q-networks:
\begin{equation}\nonumber
    y=r+\gamma\max_{a_i}[\lambda\min_{j=1,2}Q_{\theta'_j}(s',a_i)+(1-\lambda)\max_{j=1,2}Q_{\theta'_j}(s',a_i)].
\end{equation}

\vspace{1mm}
\noindent\textbf{Implicit Q-learning (IQL) \cite{Kostrikov22ICLR}.} IQL is designed to entirely avoid querying actions that are not present in the pre-collected dataset. It achieves this by decoupling policy learning from action selection, preventing extrapolation from out-of-distribution actions.
It learns a Q-function to estimate the expected return of state-action pairs. The Q-function is trained using an expectile regression objective: 
\begin{equation}\nonumber
    L(\theta)=\mathbb{E}_{D}[L^{\tau}_2(r(s,a)+\gamma Q_{\hat{\theta}}(s',a')-Q_{\theta}(s,a))],
\end{equation}
where $L^{\tau}_2(u)=|\tau-\mathbbm{1}(u<0)|u^2$ is the expectile loss, and $Q_{\hat{\theta}}$ is a target network. Here, $s'$ and $a'$ denote the next state and action, respectively.
Next, IQL introduces a separate value function $V_\psi(s)$ that estimates the expectile of the Q-values over the behavior policy's action distribution: 
\begin{equation}\nonumber
    L_V(\psi)=\mathbb{E}_D[L^{\tau}_2(Q_{\hat{\theta}}(s,a)-V_{\psi}(s))].
\end{equation}
The learned value function $V_\psi(s)$ is then used to update the Q-function using a standard mean-squared error (MSE) loss:
\begin{equation}\nonumber
    L_Q(\theta)=\mathbb{E}_D[(r(s,a)+\gamma V_{\psi}(s')-Q_{\theta}(s,a))^2].
\end{equation}
The policy $\pi_\phi$ is trained using advantage-weighted regression: 
\begin{equation}\nonumber
    L_{\pi}(\phi)=\mathbb{E}_D[\rm{exp}(\beta(Q_{\theta}(s,a)-V_{\psi}(s)))\rm{log}\pi_{\phi}(a|s)],
\end{equation}
where $\beta\in[0,\infty)$ is an inverse temperature hyperparameter that controls the sharpness of the weighting.

\vspace{1mm}
\noindent\textbf{TD3PlusBC \cite{Fujimoto21NIPS}.} This approach modifies the policy update step of the Twin Delayed Deep Deterministic Policy Gradient (TD3) algorithm \cite{Fujimoto18ICML} by introducing a behavior cloning term to regularize the policy, encouraging it to favor actions in $D$: 
\begin{equation}\nonumber
    \pi=\arg\max_{\pi}\mathbb{E}_{(s,a)\sim D}[\lambda Q(s,\pi(s))-(\pi(s)-a)^2],
\end{equation}
where $\lambda=\frac{\alpha}{\frac{1}{N}\sum_{(s,a)}|Q(s,a)|}$, $\alpha$ is a learning rate, and $N$ represents the number of state-action pairs in the dataset.


\vspace{1mm}
\noindent\textbf{Iteratively Refined Behavior Regularization (IRBR) \cite{Ma24NIPS}.} 
IRBR is formulated as an actor-critic algorithm that jointly trains an actor $\pi_{\omega}$ and a critic $Q_{\theta}$. It proceeds in two steps at each iteration.
The first step updates the critic $Q_{\theta}$: 
\begin{equation}\nonumber
    \min_{\theta}\mathbb{E}_{(s,a,r,s')\sim D,a'\sim\pi_{\omega}(s')}[\frac{1}{2}(r+\gamma Q_{\overline{\theta}}(s',a')-Q_{\theta}(s,a))^2],
\end{equation}
where $Q_{\overline{\theta}}$ denotes a target network. The second step updates the actor $\pi_{\omega}$ with an additional behavior regularization term: 
\begin{equation}\nonumber
\begin{aligned}
    \max_{\omega'}\mathbb{E}_{s\sim D}[\mathbb{E}_{a\sim\pi_{\omega'}}[Q_{\theta}(s,a)]-\tau\lambda\cdot \text{KL}(\pi_{\omega}||\overline{\pi}(s)) \\ -\tau(1-\lambda)\cdot \text{KL}(\pi_{\omega}(s)||\pi_D(s))],
\end{aligned}
\end{equation}
where $\overline{\pi}$ is a frozen copy of the actor $\pi_{\omega}$, $\pi_D$ is the behavior policy learned from the dataset $D$, and $\text{KL}(\cdot | \cdot)$ denotes the KL divergence. 

\vspace{1mm}
\noindent\textbf{Diffusion-based Distribution Correction Estimation (Diffusion-DICE) \cite{Mao24NeurIPS}.} Diffusion-DICE begins by training a diffusion model to imitate the behavior policy observed in the dataset. This is achieved by learning how typical actions appear in various states, through the minimization of the following denoising score matching loss: $\mathbb{E}_{t\sim\mathcal{U}(0,t),(s,a)\sim D,\epsilon\sim\mathcal{N}(\mathbf{0},\mathbf{I}))}[||\epsilon_{\psi}(\alpha_t a+\sigma_t\epsilon,s,t)-\epsilon||^2]$, where $\epsilon_\psi$ denotes the diffusion model, and $\alpha_t a + \sigma_t \epsilon$ represents a noisy version of the action $a$. Next, a guidance model $g_\theta$ is trained to determine how to steer the diffusion model’s samples toward higher-quality actions while keeping them within the data distribution: 
\begin{equation}
\begin{aligned}
    \min_{\theta}\mathbb{E}_{t\sim\mathcal{U}(0,T)}\mathbb{E}_{a\sim\pi^D(a|s)}\mathbb{E}_{a_t\sim p(a_t|a_0)}[w^*(s,a)e^{-g_{\theta}(s,a_t,t)}\\+g_{\theta}(s,a_t,t)],
\end{aligned}
\end{equation}
where $w^*(s, a)$ is the optimal stationary distribution ratio estimated using DICE.
Also, a value function is trained to evaluate the quality of actions. Finally, the guided diffusion model, formed by combining the behavior model and the guidance network, generates several candidate actions for a given state. The final action is selected as the one with the highest value predicted by the learned value function.


\vspace{1mm}
\noindent\textbf{Generative Trajectory Augmentation with Guidance (GTA) \cite{Lee24NeurIPS}.} GTA is a trajectory-level offline RL method that utilizes a diffusion model for data augmentation. It operates by applying noise to original trajectories and then denoising them using classifier-free guidance. The diffusion model is trained by maximizing the expected log-likelihood of the conditional trajectory distribution: 
\begin{equation}
    \theta^*\leftarrow arg\max_{\theta}\mathbb{E}_{\tau\sim D}[\text{log}p_{\theta}(\tau|y(\tau))],
\end{equation}
where $\tau$ denotes a sub-trajectory composed of a sequence of state-action pairs, and $y(\tau) = \sum^T_{i=t} \gamma^{i-t} r_i$ represents the sum of discounted rewards along $\tau$. After training, an original trajectory $\tau^0$ is partially noised using the forward diffusion process to generate a noised version $\tau^{\mu,K} \sim \mathcal{N}(\tau; \tau^0, \sigma(\mu \cdot K)^2 \mathbf{I})$, where $\mu = \frac{k}{K}$ controls the noise level. The diffusion model then performs denoising with classifier-free guidance to shift the trajectory toward higher-rewarding regions. This is achieved by conditioning on an amplified return value, defined as $\hat{y}(\tau^0, \alpha) = \alpha \sum^T_{i=t} \gamma^{i-t} r_i$, where $\alpha > 1$ increases the emphasis on high-return outcomes.

\section{Results of Membership Inference-based and Dataset Inference-based Methods}\label{appe:inference results}
The results of the membership inference–based and dataset inference–based auditing methods under various settings are summarized in Tables \ref{tab:FlippedActionMemData}, \ref{tab:RandomAttackMemData}, \ref{tab:PartDMemData}, and \ref{tab:AdditionalDataMemData}. Across all conditions, both methods exhibit consistently poor performance, indicating their limited effectiveness in verifying the usage of offline RL datasets.
This can be explained by the fact that offline RL datasets possess strong temporal dependencies and are generated by an underlying behavior policy, meaning that individual samples are not independent and identically distributed as assumed by traditional supervised-learning auditing techniques. Membership inference relies on detecting per-sample overfitting behavior, which is less informative in policy learning where the model's outputs do not correspond directly to individual data points. Similarly, dataset inference fails because they generally examine distributional shifts at the sample level, but do not capture the trajectory-level behavioral structure that defines offline RL data.

\begin{table}[ht!]\scriptsize
	\centering
 	\caption{Results of the Membership Inference-based and Dataset Inference-based Auditing Methods with Varying Number of Flipped Actions}
    \resizebox{\columnwidth}{!}{
\begin{tabular} {cccccc|cccc}
\toprule
\multirow{3}{*}{\makecell[c]{\textbf{Tasks}}}\centering & \multirow{3}{*}{\makecell[c]{\textbf{RL}}}\centering & \multicolumn{4}{c|}{\textbf{Flip $1\%$ Actions}} & \multicolumn{4}{c}{\textbf{Flip $5\%$ Actions}}\\\cline{3-10}
& & \multicolumn{2}{c}{MemInf} & \multicolumn{2}{c|}{DataInf} & \multicolumn{2}{c}{MemInf} & \multicolumn{2}{c}{DataInf} \\\cline{3-10}
& & TPR & TNR & TPR & TNR & TPR & TNR & TPR & TNR \\
\midrule
\multirow{7}{*}{\makecell[c]{Lunar\\Lander}} & BC & $20.1$ & $80.2$ & $73.3$ & $100$ & $20.3$ & $77.9$ & $66.7$ & $100$ \\%
& BCQ & $21.2$ & $81.3$ & $33.3$ & $96.7$ & $18.9$ & $85.3$ & $66.7$ & $86.7$ \\
& IQL & $20.5$ & $80.3$ & $46.7$ & $100$ & $20.0$ & $83.3$ & $46.7$ & $96.7$ \\
& TD3 & $20.0$ & $80.0$ & $80.2$ & $100$ & $23.1$ & $77.5$ & $33.3$ & $100$ \\
& IRBR & $22.1$ & $79.7$ & $66.7$ & $100$ & $20.2$ & $78.8$ & $46.7$ & $93.3$ \\
& DICE & $20.5$ & $82.4$ & $40.0$ & $96.7$ & $20.5$ & $77.6$ & $53.3$ & $100$ \\
& GTA & $21.6$ & $81.8$ & $46.7$ & $83.3$ & $23.1$ & $75.8$ & $60.0$ & $80.0$ \\\hline
\multirow{7}{*}{\makecell[c]{Bipedal\\Walker}} & BC & $12.6$ & $84.7$ & $0$ & $100$ & $14.9$ & $81.8$ & $0$ & $100$ \\
& BCQ & $17.7$ & $85.1$ & $20.0$ & $96.7$ & $12.6$ & $84.6$ & $0$ & $100$ \\
& IQL & $14.5$ & $85.2$ & $10.1$ & $100$ & $13.3$ & $84.5$ & $6.7$ & $100$ \\
& TD3 & $19.2$ & $84.7$ & $6.7$ & $100$ & $14.5$ & $84.5$ & $0$ & $100$ \\
& IRBR & $18.0$ & $84.6$ & $0$ & $100$ & $18.4$ & $84.5$ & $0$ & $100$ \\
& DICE & $13.3$ & $84.5$ & $0$ & $100$ & $16.5$ & $84.5$ & $0$ & $100$ \\
& GTA & $20.3$ & $80.7$ & $0$ & $100$ & $20.2$ & $82.3$ & $0$ & $100$ \\\hline
\multirow{7}{*}{\makecell[c]{Ant}} & BC & $7.8$ & $87.8$ & $100$ & $30.0$ & $5.4$ & $86.5$ & $100$ & $26.7$ \\
& BCQ & $4.9$ & $81.9$ & $100$ & $33.3$ & $6.6$ & $86.1$ & $100$ & $30.0$ \\
& IQL & $6.6$ & $89.0$ & $100$ & $26.7$ & $3.7$ & $90.3$ & $100$ & $26.7$ \\
& TD3 & $6.1$ & $77.6$ & $100$ & $26.7$ & $8.9$ & $79.4$ & $100$ & $33.3$ \\
& IRBR & $4.6$ & $84.3$ & $100$ & $36.7$ & $4.9$ & $93.6$ & $100$ & $46.7$ \\
& DICE & $6.2$ & $84.2$ & $100$ & $16.7$ & $7.4$ & $85.8$ & $100$ & $16.7$ \\
& GTA & $0$ & $100$ & $93.3$ & $63.3$ & $0$ & $100$ & $86.7$ & $46.7$ \\\hline
\multirow{7}{*}{\makecell[c]{Half\\Cheetah}} & BC & $16.0$ & $56.9$ & $100$ & $53.3$ & $13.2$ & $61.4$ & $100$ & $63.3$ \\
& BCQ & $17.2$ & $59.6$ & $100$ & $43.3$ & $16.8$ & $53.2$ & $100$ & $43.3$ \\
& IQL & $17.2$ & $55.0$ & $100$ & $40.0$ & $15.2$ & $55.7$ & $93.3$ & $43.3$ \\
& TD3 & $19.2$ & $62.5$ & $100$ & $43.3$ & $18.0$ & $55.2$ & $100$ & $36.7$ \\
& IRBR & $18.8$ & $59.3$ & $100$ & $56.7$ & $11.6$ & $58.5$ & $100$ & $50.0$ \\
& DICE & $17.6$ & $65.3$ & $100$ & $10.0$ & $19.6$ & $59.2$ & $100$ & $36.7$ \\
& GTA & $21.2$ & $79.1$ & $93.3$ & $43.3$ & $20.4$ & $78.3$ & $100$ & $30.0$ \\
\bottomrule
\end{tabular}}
	\label{tab:FlippedActionMemData}
\end{table}

\begin{table}[ht!]\scriptsize
\vspace{-0mm}
	\centering
 	\caption{Results of the Membership Inference-based and Dataset Inference-based Auditing Methods Under Attack with Random Action Flipping or Random Action Modification}
    \resizebox{\columnwidth}{!}{
\begin{tabular} {cccccc|cccc}
\toprule
\multirow{3}{*}{\makecell[c]{\textbf{Tasks}}}\centering & \multirow{3}{*}{\makecell[c]{\textbf{RL}}}\centering & \multicolumn{4}{c|}{\textbf{Flip Randomly Selected Actions}} & \multicolumn{4}{c}{\textbf{Randomly Modify Selected Actions}}\\\cline{3-10}
& & \multicolumn{2}{c}{MemInf} & \multicolumn{2}{c|}{DataInf} & \multicolumn{2}{c}{MemInf} & \multicolumn{2}{c}{DataInf} \\\cline{3-10}
& & TPR & TNR & TPR & TNR & TPR & TNR & TPR & TNR \\
\midrule
\multirow{7}{*}{\makecell[c]{Lunar\\Lander}} & BC & $19.8$ & $80.3$ & $60.0$ & $100$ & $20.2$ & $81.6$ & $73.3$ & $100$ \\%
& BCQ & $16.7$ & $82.1$ & $40.0$ & $100$ & $18.8$ & $83.4$ & $40.0$ & $100$ \\
& IQL & $24.9$ & $83.1$ & $60.0$ & $96.7$ & $17.9$ & $81.5$ & $33.3$ & $96.7$ \\
& TD3 & $17.6$ & $80.5$ & $40.0$ & $93.3$ & $21.2$ & $80.7$ & $40.0$ & $100$ \\
& IRBR & $20.1$ & $81.9$ & $53.3$ & $100$ & $23.3$ & $82.2$ & $80.0$ & $100$ \\
& DICE & $20.6$ & $80.8$ & $60.0$ & $96.7$ & $17.8$ & $80.3$ & $46.7$ & $96.7$ \\
& GTA & $21.5$ & $77.9$ & $53.3$ & $90.0$ & $19.4$ & $76.6$ & $80.0$ & $86.7$ \\\hline
\multirow{7}{*}{\makecell[c]{Bipedal\\Walker}} & BC & $9.6$ & $82.7$ & $0$ & $100$ & $11.3$ & $83.0$ & $0$ & $100$ \\
& BCQ & $15.3$ & $83.0$ & $0$ & $100$ & $14.6$ & $82.4$ & $6.7$ & $100$ \\
& IQL & $9.6$ & $83.1$ & $0$ & $100$ & $10.7$ & $82.8$ & $0$ & $100$ \\
& TD3 & $18.2$ & $82.1$ & $0$ & $100$ & $20.0$ & $82.9$ & $0$ & $100$ \\
& IRBR & $14.8$ & $80.4$ & $0$ & $100$ & $11.4$ & $83.1$ & $6.7$ & $100$ \\
& DICE & $16.1$ & $83.6$ & $0$ & $100$ & $11.7$ & $83.0$ & $0$ & $100$ \\
& GTA & $20.0$ & $80.0$ & $0$ & $100$ & $20.0$ & $80.0$ & $0$ & $100$ \\\hline
\multirow{7}{*}{\makecell[c]{Ant}} & BC & $12.3$ & $76.8$ & $92.3$ & $34.6$ & $12.3$ & $71.9$ & $100$ & $26.7$ \\
& BCQ & $9.5$ & $73.2$ & $100$ & $23.3$ & $12.9$ & $74.4$ & $100$ & $36.7$ \\
& IQL & $14.9$ & $76.8$ & $100$ & $36.7$ & $14.5$ & $69.3$ & $100$ & $40.0$ \\
& TD3 & $26.2$ & $63.0$ & $93.3$ & $33.3$ & $24.4$ & $64.8$ & $93.3$ & $36.7$ \\
& IRBR & $7.2$ & $89.6$ & $100$ & $30.8$ & $15.5$ & $70.7$ & $100$ & $40.0$ \\
& DICE & $10.9$ & $75.7$ & $100$ & $26.7$ & $14.1$ & $71.1$ & $100$ & $23.3$ \\
& GTA & $1.8$ & $99.8$ & $86.7$ & $53.3$ & $1.8$ & $99.9$ & $86.7$ & $70.0$ \\\hline
\multirow{7}{*}{\makecell[c]{Half\\Cheetah}} & BC & $17.6$ & $59.8$ & $100$ & $43.3$ & $15.6$ & $65.2$ & $100$ & $50.0$ \\
& BCQ & $17.2$ & $60.7$ & $100$ & $53.3$ & $18.4$ & $62.1$ & $100$ & $40.0$ \\
& IQL & $15.6$ & $60.4$ & $100$ & $56.7$ & $16.4$ & $63.7$ & $100$ & $40.0$ \\
& TD3 & $19.2$ & $62.1$ & $100$ & $36.7$ & $18.8$ & $63.0$ & $100$ & $36.7$ \\
& IRBR & $16.4$ & $60.3$ & $100$ & $33.3$ & $14.8$ & $62.8$ & $100$ & $66.7$ \\
& DICE & $17.2$ & $59.1$ & $100$ & $43.3$ & $16.8$ & $61.6$ & $100$ & $23.3$ \\
& GTA & $36.4$ & $63.6$ & $100$ & $53.3$ & $34.8$ & $64.6$ & $100$ & $40.0$ \\
\bottomrule
\end{tabular}}
\vspace{-2mm}
	\label{tab:RandomAttackMemData}
\end{table}

\begin{table}[ht!]\scriptsize
	\centering
 	\caption{Results of the Membership Inference-based and Dataset Inference-based Auditing Methods with Suspect Models Trained on a Subset of $D$}
    \resizebox{\columnwidth}{!}{
\begin{tabular} {cccccc|cccc}
\toprule
\multirow{3}{*}{\makecell[c]{\textbf{Tasks}}}\centering & \multirow{3}{*}{\makecell[c]{\textbf{RL}}}\centering & \multicolumn{4}{c|}{\textbf{Use $50\%$ $D$}} & \multicolumn{4}{c}{\textbf{Use $70\%$ $D$}}\\\cline{3-10}
& & \multicolumn{2}{c}{MemInf} & \multicolumn{2}{c|}{DataInf} & \multicolumn{2}{c}{MemInf} & \multicolumn{2}{c}{DataInf} \\\cline{3-10}
& & TPR & TNR & TPR & TNR & TPR & TNR & TPR & TNR \\
\midrule
\multirow{7}{*}{\makecell[c]{Lunar\\Lander}} & BC & $20.0$ & $80.2$ & $53.3$ & $86.7$ & $21.3$ & $82.2$ & $40.0$ & $100$ \\%
& BCQ & $20.5$ & $79.8$ & $33.3$ & $96.7$ & $22.1$ & $81.3$ & $33.3$ & $100$ \\
& IQL & $21.4$ & $81.3$ & $53.3$ & $100$ & $19.7$ & $78.6$ & $53.3$ & $96.7$ \\
& TD3 & $20.8$ & $80.5$ & $73.3$ & $83.3$ & $21.1$ & $80.8$ & $60.0$ & $96.7$ \\
& IRBR & $22.3$ & $79.6$ & $66.7$ & $100$ & $22.6$ & $80.5$ & $60.0$ & $100$ \\
& DICE & $21.1$ & $81.4$ & $40.0$ & $100$ & $19.8$ & $82.2$ & $46.7$ & $100$ \\
& GTA & $22.9$ & $77.9$ & $66.7$ & $80.0$ & $23.1$ & $79.3$ & $53.3$ & $86.7$ \\\hline
\multirow{7}{*}{\makecell[c]{Bipedal\\Walker}} & BC & $15.4$ & $84.1$ & $0$ & $100$ & $14.4$ & $83.8$ & $0$ & $100$ \\
& BCQ & $19.2$ & $85.2$ & $0$ & $100$ & $16.7$ & $85.1$ & $0$ & $100$ \\
& IQL & $14.6$ & $84.7$ & $0$ & $100$ & $13.9$ & $84.8$ & $0$ & $100$ \\
& TD3 & $20.3$ & $80.5$ & $0$ & $100$ & $21.1$ & $80.0$ & $0$ & $100$ \\
& IRBR & $19.2$ & $85.2$ & $6.7$ & $100$ & $16.1$ & $84.8$ & $0$ & $100$ \\
& DICE & $10.8$ & $84.3$ & $0$ & $100$ & $13.3$ & $84.2$ & $0$ & $100$ \\
& GTA & $21.0$ & $85.2$ & $0$ & $100$ & $20.0$ & $80.7$ & $0$ & $100$ \\\hline
\multirow{7}{*}{\makecell[c]{Ant}} & BC & $6.1$ & $79.8$ & $100$ & $36.7$ & $6.5$ & $79.4$ & $100$ & $26.7$ \\
& BCQ & $1.5$ & $81.4$ & $100$ & $23.3$ & $6.9$ & $81.5$ & $100$ & $30.0$ \\
& IQL & $1.5$ & $81.3$ & $100$ & $36.7$ & $3.3$ & $82.9$ & $100$ & $36.7$ \\
& TD3 & $8.3$ & $77.7$ & $100$ & $53.3$ & $10.2$ & $80.3$ & $93.3$ & $20.0$ \\
& IRBR & $3.7$ & $80.7$ & $100$ & $36.7$ & $2.7$ & $81.4$ & $100$ & $30.0$ \\
& DICE & $8.2$ & $83.6$ & $100$ & $40.0$ & $5.9$ & $86.7$ & $100$ & $36.7$ \\
& GTA & $0$ & $100$ & $93.3$ & $63.3$ & $0$ & $100$ & $100$ & $76.7$ \\\hline
\multirow{7}{*}{\makecell[c]{Half\\Cheetah}} & BC & $18.4$ & $63.8$ & $100$ & $56.7$ & $14.9$ & $60.0$ & $100$ & $40.0$ \\
& BCQ & $17.6$ & $61.6$ & $100$ & $50.0$ & $18.9$ & $65.1$ & $100$ & $46.7$ \\
& IQL & $16.0$ & $67.8$ & $100$ & $53.3$ & $17.7$ & $55.1$ & $100$ & $40.0$ \\
& TD3 & $20.0$ & $61.8$ & $100$ & $16.7$ & $19.4$ & $56.7$ & $100$ & $26.7$ \\
& IRBR & $19.2$ & $56.6$ & $100$ & $40.0$ & $15.4$ & $54.0$ & $100$ & $43.3$ \\
& DICE & $19.2$ & $63.0$ & $100$ & $46.7$ & $17.1$ & $62.6$ & $100$ & $53.3$ \\
& GTA & $20.8$ & $78.0$ & $100$ & $30.0$ & $21.7$ & $78.7$ & $100$ & $33.3$ \\
\bottomrule
\end{tabular}}
	\label{tab:PartDMemData}
\end{table}

\begin{table}[ht!]\scriptsize
	\centering
 	\caption{Results of the Membership Inference-based and Dataset Inference-based Auditing Methods with Suspect Models Trained on $D$ Plus Additional Data}
    \resizebox{\columnwidth}{!}{
\begin{tabular} {cccccc|cccc}
\toprule
\multirow{3}{*}{\makecell[c]{\textbf{Tasks}}}\centering & \multirow{3}{*}{\makecell[c]{\textbf{RL}}}\centering & \multicolumn{4}{c|}{\textbf{Use $10\%$ additional data}} & \multicolumn{4}{c}{\textbf{Use $30\%$ additional data}}\\\cline{3-10}
& & \multicolumn{2}{c}{MemInf} & \multicolumn{2}{c|}{DataInf} & \multicolumn{2}{c}{MemInf} & \multicolumn{2}{c}{DataInf} \\\cline{3-10}
& & TPR & TNR & TPR & TNR & TPR & TNR & TPR & TNR \\
\midrule
\multirow{7}{*}{\makecell[c]{Lunar\\Lander}} & BC & $18.2$ & $83.1$ & $46.7$ & $83.3$ & $26.3$ & $84.3$ & $53.3$ & $63.3$ \\%
& BCQ & $24.3$ & $82.2$ & $73.3$ & $83.3$ & $24.3$ & $82.0$ & $40.0$ & $70.0$ \\
& IQL & $22.5$ & $85.4$ & $73.3$ & $86.7$ & $23.3$ & $76.6$ & $53.3$ & $63.3$ \\
& TD3 & $18.4$ & $78.9$ & $66.7$ & $80.0$ & $26.5$ & $77.7$ & $60.0$ & $66.7$ \\
& IRBR & $24.5$ & $78.9$ & $53.3$ & $83.3$ & $24.5$ & $80.0$ & $53.3$ & $70.0$ \\
& DICE & $22.3$ & $83.1$ & $46.7$ & $83.3$ & $21.3$ & $83.1$ & $66.7$ & $53.3$ \\
& GTA & $18.2$ & $83.5$ & $60.0$ & $73.3$ & $18.2$ & $77.4$ & $33.3$ & $63.3$ \\\hline
\multirow{7}{*}{\makecell[c]{Bipedal\\Walker}} & BC & $17.2$ & $81.6$ & $0$ & $96.7$ & $17.6$ & $81.5$ & $0$ & $96.7$ \\
& BCQ & $16.5$ & $80.0$ & $0$ & $96.7$ & $18.5$ & $82.7$ & $0$ & $100$ \\
& IQL & $13.3$ & $82.8$ & $0$ & $100$ & $17.3$ & $83.1$ & $0$ & $100$ \\
& TD3 & $18.3$ & $80.2$ & $0$ & $100$ & $17.9$ & $82.3$ & $0$ & $100$ \\
& IRBR & $15.4$ & $80.6$ & $0$ & $100$ & $17.9$ & $84.7$ & $0$ & $100$ \\
& DICE & $11.6$ & $81.3$ & $0$ & $100$ & $12.2$ & $84.7$ & $0$ & $100$ \\
& GTA & $20.0$ & $78.9$ & $0$ & $100$ & $20.0$ & $78.5$ & $0$ & $96.7$ \\\hline
\multirow{7}{*}{\makecell[c]{Ant}} & BC & $4.5$ & $95.0$ & $100$ & $20.0$ & $6.2$ & $94.0$ & $100$ & $3.3$ \\
& BCQ & $7.6$ & $95.4$ & $100$ & $13.3$ & $3.5$ & $96.2$ & $100$ & $0$ \\
& IQL & $5.2$ & $95.3$ & $100$ & $13.3$ & $7.1$ & $95.3$ & $100$ & $0$ \\
& TD3 & $7.3$ & $93.3$ & $100$ & $10.0$ & $7.9$ & $90.9$ & $100$ & $13.3$ \\
& IRBR & $6.9$ & $94.9$ & $100$ & $10.0$ & $5.6$ & $95.9$ & $100$ & $0$ \\
& DICE & $6.9$ & $95.1$ & $100$ & $3.3$ & $4.7$ & $93.4$ & $100$ & $0$ \\
& GTA & $0$ & $100$ & $100$ & $16.7$ & $0$ & $100$ & $93.3$ & $10.0$ \\\hline
\multirow{7}{*}{\makecell[c]{Half\\Cheetah}} & BC & $14.5$ & $84.4$ & $100$ & $3.3$ & $17.9$ & $80.3$ & $100$ & $0$ \\
& BCQ & $17.1$ & $83.7$ & $100$ & $10.0$ & $18.2$ & $78.3$ & $100$ & $0$ \\
& IQL & $16.7$ & $78.6$ & $100$ & $3.3$ & $19.1$ & $74.4$ & $100$ & $0$ \\
& TD3 & $18.6$ & $74.2$ & $100$ & $6.7$ & $17.9$ & $73.1$ & $100$ & $0$ \\
& IRBR & $16.7$ & $78.7$ & $100$ & $6.7$ & $18.2$ & $79.1$ & $100$ & $0$ \\
& DICE & $17.8$ & $74.5$ & $100$ & $0$ & $17.5$ & $77.5$ & $100$ & $0$ \\
& GTA & $21.1$ & $78.8$ & $100$ & $3.3$ & $20.9$ & $78.6$ & $100$ & $0$ \\
\bottomrule
\end{tabular}}
	\label{tab:AdditionalDataMemData}
\end{table}

\section{Hyperparameter Study of Our Auditing Method}\label{appe:hyperparameter study}
\noindent\textbf{Impact of Varying the Number of Trajectories Used in Auditing.} The above verification results were obtained using the full victim dataset $D$. We now investigate how auditing performance changes when only a subset of $D$ is used for verification. The results are presented in Table \ref{tab:TrajNumber}. We observe that the performance of our behavior-based auditing method is largely unaffected by the number of trajectories used during verification. This effect is especially clear in the Bipedal Walker, Ant, and Half Cheetah tasks, where both TPR and TNR remain close to $100\%$ in most cases. These findings highlight the practical suitability of our method, even when only limited victim data are available for verification.

\begin{table}[ht]\scriptsize
	\centering
 	\caption{Results of Our Auditing Method Using Different Numbers of Trajectories}
\begin{tabular} {cccc|cc|cc}
\toprule
\multirow{2}{*}{\makecell[c]{\textbf{Tasks}}}\centering & \multirow{2}{*}{\makecell[c]{\textbf{RL}}}\centering & \multicolumn{2}{c|}{\textbf{25}} & \multicolumn{2}{c|}{\textbf{50}} & \multicolumn{2}{c}{\textbf{75}}\\\cline{3-8}
& & TPR & TNR & TPR & TNR & TPR & TNR  \\
\midrule
\multirow{7}{*}{\makecell[c]{Lunar\\Lander}} & BC & $81.8$ & $97.6$ & $100$ & $98.0$ & $94.9$ & $85.6$ \\%
& BCQ & $84.9$ & $96.9$ & $100$ & $97.3$ & $82.1$ & $94.4$ \\
& IQL & $94.7$ & $90.8$ & $100$ & $98.0$ & $100$ & $88.9$  \\
& TD3 & $82.6$ & $96.9$ & $100$ & $98.0$ & $89.2$ & $97.8$  \\
& IRBR & $84.1$ & $96.3$ & $100$ & $97.9$ & $89.7$ & $90.0$  \\
& DICE & $86.4$ & $95.9$ & $100$ & $98.2$ & $79.5$ & $95.6$  \\
& GTA & $88.6$ & $92.9$ & $90.9$ & $97.3$ & $81.2$ & $93.3$  \\\hline
\multirow{7}{*}{\makecell[c]{Bipedal\\Walker}} & BC & $100$ & $100$ & $100$ & $100$ & $100$ & $100$  \\
& BCQ & $100$ & $100$ & $100$ & $100$ & $100$ & $100$  \\
& IQL & $50.0$ & $100$ & $100$ & $100$ & $100$ & $75.0$  \\
& TD3 & $100$ & $100$ & $100$ & $100$ & $100$ & $100$  \\
& IRBR & $100$ & $100$ & $100$ & $100$ & $100$ & $100$ \\
& DICE & $100$ & $100$ & $100$ & $85.7$ & $100$ & $100$ \\
& GTA & $100$ & $100$ & $100$ & $85.7$ & $100$ & $100$  \\\hline
\multirow{7}{*}{\makecell[c]{Ant}} & BC & $100$ & $100$ & $100$ & $100$ & $100$ & $100$  \\
& BCQ & $100$ & $100$ & $100$ & $100$ & $100$ & $100$  \\
& IQL & $80.0$ & $100$ & $86.7$ & $96.7$ & $100$ & $93.3$  \\
& TD3 & $100$ & $100$ & $100$ & $100$ & $100$ & $100$  \\
& IRBR & $100$ & $100$ & $100$ & $100$ & $100$ & $100$  \\
& DICE & $100$ & $100$ & $100$ & $100$ & $100$ & $100$  \\
& GTA & $100$ & $100$ & $100$ & $100$ & $100$ & $100$  \\\hline
\multirow{7}{*}{\makecell[c]{Half\\Cheetah}} & BC & $100$ & $100$ & $100$ & $100$ & $100$ & $100$  \\
& BCQ & $100$ & $98.3$ & $100$ & $100$ & $100$ & $100$  \\
& IQL & $93.3$ & $100$ & $93.3$ & $100$ & $100$ & $98.3$  \\
& TD3 & $100$ & $100$ & $100$ & $96.7$ & $93.3$ & $100$  \\
& IRBR & $100$ & $100$ & $100$ & $100$ & $100$ & $100$  \\
& DICE & $100$ & $100$ & $100$ & $100$ & $100$ & $100$  \\
& GTA & $100$ & $100$ & $100$ & $100$ & $100$ & $100$  \\
\bottomrule
\end{tabular}
	\label{tab:TrajNumber}
\end{table}

\vspace{1mm}
\noindent\textbf{Impact of Varying Trajectory Length.} We are also interested in understanding the impact of trajectory length on our auditing method. The results are summarized in Table \ref{tab:TrajLength}. We observe that the verification performance is largely independent of the trajectory length in most tasks. In particular, for Lunar Lander, Bipedal Walker, and Ant, both TPR and TNR remain close to $100\%$ across all evaluated lengths, demonstrating that our behavior-based auditor can reliably extract consistent behavioral signatures even from shorter trajectories. However, the performance in the Half Cheetah task is somewhat less stable in terms of TNR, which shows a noticeable decline for shorter trajectories. This may be because Half Cheetah exhibits highly dynamic and rapidly varying motions, where meaningful behavioral differences emerge only over longer temporal horizons. Shorter trajectories may not capture enough state–action transitions to reflect the characteristic movement patterns induced by training on the victim dataset $D$, making the behavioral embeddings less discriminative.

\begin{table}[ht!]\scriptsize
	\centering
 	\caption{Results of Our Auditing Method Using Different Length of Trajectories}
\begin{tabular} {cccc|cc|cc}
\toprule
\multirow{2}{*}{\makecell[c]{\textbf{Tasks}}}\centering & \multirow{2}{*}{\makecell[c]{\textbf{RL}}}\centering & \multicolumn{2}{c|}{\textbf{128}} & \multicolumn{2}{c|}{\textbf{256}} & \multicolumn{2}{c}{\textbf{512}}\\\cline{3-8}
& & TPR & TNR & TPR & TNR & TPR & TNR  \\
\midrule
\multirow{7}{*}{\makecell[c]{Lunar\\Lander}} & BC & $100$ & $100$ & $100$ & $98.0$ & $100$ & $98.0$ \\%
& BCQ & $100$ & $100$ & $100$ & $97.3$ & $100$ & $97.3$ \\
& IQL & $100$ & $100$ & $100$ & $98.0$ & $100$ & $97.9$  \\
& TD3 & $100$ & $100$ & $100$ & $98.0$ & $100$ & $98.1$  \\
& IRBR & $100$ & $100$ & $100$ & $97.9$ & $100$ & $97.9$  \\
& DICE & $100$ & $100$ & $100$ & $95.2$ & $100$ & $98.2$  \\
& GTA & $100$ & $100$ & $100$ & $97.9$ & $90.9$ & $97.3$  \\\hline
\multirow{7}{*}{\makecell[c]{Bipedal\\Walker}} & BC & $100$ & $100$ & $100$ & $100$ & $100$ & $100$  \\
& BCQ & $100$ & $100$ & $100$ & $100$ & $100$ & $100$  \\
& IQL & $100$ & $95.2$ & $100$ & $85.7$ & $100$ & $100$  \\
& TD3 & $100$ & $100$ & $100$ & $85.7$ & $100$ & $100$  \\
& IRBR & $100$ & $100$ & $100$ & $85.7$ & $100$ & $100$ \\
& DICE & $100$ & $66.7$ & $100$ & $100$ & $100$ & $85.7$ \\
& GTA & $100$ & $100$ & $100$ & $71.4$ & $100$ & $85.7$  \\\hline
\multirow{7}{*}{\makecell[c]{Ant}} & BC & $100$ & $100$ & $100$ & $100$ & $100$ & $100$  \\
& BCQ & $100$ & $100$ & $100$ & $100$ & $100$ & $100$  \\
& IQL & $80.0$ & $96.7$ & $80.0$ & $100$ & $86.7$ & $96.7$  \\
& TD3 & $100$ & $100$ & $100$ & $100$ & $100$ & $100$  \\
& IRBR & $100$ & $100$ & $100$ & $100$ & $100$ & $100$  \\
& DICE & $100$ & $100$ & $100$ & $100$ & $100$ & $100$  \\
& GTA & $100$ & $100$ & $100$ & $100$ & $100$ & $100$  \\\hline
\multirow{7}{*}{\makecell[c]{Half\\Cheetah}} & BC & $100$ & $63.3$ & $100$ & $60.0$ & $100$ & $100$  \\
& BCQ & $100$ & $53.3$ & $80.0$ & $80.0$ & $100$ & $100$  \\
& IQL & $100$ & $60.0$ & $100$ & $56.7$ & $93.3$ & $100$  \\
& TD3 & $93.3$ & $73.3$ & $100$ & $73.3$ & $100$ & $96.7$  \\
& IRBR & $100$ & $63.3$ & $100$ & $70.0$ & $100$ & $100$  \\
& DICE & $100$ & $80.0$ & $80.0$ & $70.0$ & $100$ & $100$  \\
& GTA & $86.7$ & $76.7$ & $73.3$ & $73.3$ & $100$ & $100$  \\
\bottomrule
\end{tabular}
	\label{tab:TrajLength}
\end{table}

\end{document}